\RequirePackage{float}
\documentclass[bj,numbers,noshowframe,preprint]{imsart}

\RequirePackage{amsthm,amsmath,amsfonts,amssymb,mathtools,bm}
\RequirePackage[numbers]{natbib}
\RequirePackage{booktabs,graphicx,placeins,float,needspace,array,enumitem}
\RequirePackage{hyperref}
\RequirePackage[capitalise,noabbrev]{cleveref}
\setlist{itemsep=2pt,topsep=4pt}
\setlist[itemize]{label=$\bullet$}
\allowdisplaybreaks
\startlocaldefs
\providecommand{\xishape}{\itshape}

\newtheorem{theorem}{Theorem}[section]
\newtheorem{proposition}[theorem]{Proposition}
\newtheorem{corollary}[theorem]{Corollary}
\newtheorem{lemma}[theorem]{Lemma}
\theoremstyle{definition}

\theoremstyle{definition}

\theoremstyle{definition}
\newtheorem{remark}{Remark}[section]
\AtBeginEnvironment{proposition}{\crefalias{theorem}{proposition}}
\AtBeginEnvironment{lemma}{\crefalias{theorem}{lemma}}
\AtBeginEnvironment{corollary}{\crefalias{theorem}{corollary}}
\AtBeginEnvironment{definition}{\crefalias{theorem}{definition}}
\AtBeginEnvironment{assumption}{\crefalias{theorem}{assumption}}

\theoremstyle{plain}
\newtheorem{prooflemma}{Lemma}[section]

\crefname{prooflemma}{lemma}{lemmas}
\Crefname{prooflemma}{Lemma}{Lemmas}
\crefname{proofproposition}{proposition}{propositions}
\Crefname{proofproposition}{Proposition}{Propositions}

\newcommand{\R}{\mathbb R}
\newcommand{\E}{\mathbb E}
\newcommand{\Pp}{\mathbb P}
\newcommand{\Ical}{\mathcal I}

\newcommand{\Gcal}{\mathcal G}
\newcommand{\Acal}{\mathcal A}
\newcommand{\Ncal}{\mathcal N}

\newcommand{\tr}{\operatorname{tr}}

\newcommand{\KL}{D_{\mathrm{KL}}}
\newcommand{\Gr}{\operatorname{Gr}}
\newcommand{\diag}{\operatorname{diag}}
\newcommand{\op}{\mathrm{op}}
\newcommand{\F}{\mathrm F}
\newcommand{\1}{\mathbf 1}

\newcommand{\asympc}{\asymp_{m,r}}
\newcolumntype{L}[1]{>{\raggedright\arraybackslash}p{#1}}

\endlocaldefs
\setpkgattr{copyright}{text}{}
\hypersetup{hypertexnames=false,pdfauthor={Kaiyue Yang and Yunan Wu},bookmarksdepth=3}

\begin{document}
\begin{frontmatter}
\pdfsubject{Statistics Theory preprint}
\title{Finite-Resolution Information in Gaussian Covariance Sketches}
\runtitle{Finite-resolution covariance sketches}
\begin{aug}
\author[A]{\fnms{Kaiyue}~\snm{Yang}\ead[label=e1]{yangky24@mails.tsinghua.edu.cn}}
\author[B]{\fnms{Yunan}~\snm{Wu}\ead[label=e2]{wuyunan@mail.tsinghua.edu.cn}}
\address[A]{Qiuzhen College, Tsinghua University, Haidian District, Beijing 100084, P. R. China\printead[presep={,\ }]{e1}}
\address[B]{Yau Mathematical Sciences Center, Tsinghua University, Haidian District, Beijing 100084, P. R. China\printead[presep={,\ }]{e2}}
\end{aug}
\begin{abstract}
We study estimation of a shared low-dimensional subspace from independent
Gaussian random-effects regression tasks with known rank and signal
strengths. The unknown projector enters the observed distribution through
a random covariance sketch. Although every pairwise Kullback--Leibler
divergence is an exact scalar multiple of squared chordal distance, this
coefficient does not determine estimation risk uniformly in signal
strength. We prove a two-sided Hellinger comparison: at squared separation
\(x\), the information coefficient is evaluated at effective signal
\(\rho/(1+\rho x)\). The comparison is uniform in signal strength and
ambient dimension. For heterogeneous tasks with bounded sizes, its
additive information curve determines minimax risk under an explicit
condition on individual task signals. Homogeneous tasks give four
high-signal risk regimes according to task size relative to rank. We
construct two designs with identical task counts, response counts and KL
divergences for every parameter pair whose minimax risk ordering reverses
between two common repetition counts. For a fixed number of
sufficiently overdetermined tasks, risk is instead comparable to the
expected trace of a regularized inverse latent-coefficient Gram matrix.
This comparison, together with an exact positive high-signal limit when
the task count is below the rank, yields counterexamples to an
unconditional information-curve characterization.
\end{abstract}
\end{frontmatter}
\section{Introduction}\label{sec:introduction}

When regression tasks share a low-dimensional subspace, observations within
one task and observations from a new task provide different information.
Repeated measurements improve estimation of one coefficient vector,
whereas a new task supplies another independent vector in the shared
subspace. We study this distinction for Gaussian random-effects tasks
and ask whether local information correctly compares the statistical
value of different task designs. In this model, two designs can have the
same task and response counts and identical Kullback--Leibler divergence
for every parameter pair, yet their minimax risk ordering reverses as the
common number of repetitions increases.

For task \(t\), we observe \((X_t,y_t)\) generated by
\begin{equation}\label{eq:model-intro}
 y_t=X_tUa_t+\varepsilon_t,\qquad
 a_t\sim N_r(0,\lambda_tI_r),\qquad
 \varepsilon_t\sim N_{m_t}(0,\sigma_t^2I_{m_t}),
\end{equation}
where \(X_t\in\R^{m_t\times d}\) has independent standard Gaussian
entries and \(U^\top U=I_r\). The design, random effect and noise are
mutually independent, and the tasks are independent. The rank \(r\),
task sizes, noise scales and signal ratios are known. The target is
\(P=UU^\top\), measured by squared chordal loss
\(\Delta^2(P,Q)=\frac12\|P-Q\|_\F^2\). After dividing the response by
\(\sigma_t\) and integrating out \(a_t\), the observed conditional law is
\begin{equation}\label{eq:marginal-intro}
 y_t\mid X_t\sim
 N_{m_t}(0,I_{m_t}+\rho_tX_tPX_t^\top),
 \qquad \rho_t=\lambda_t/\sigma_t^2.
\end{equation}
Thus each task gives a random covariance sketch of the same projector.

For one task of size \(m\) and signal strength \(\rho\), write
\(\Pp_{P,\rho}\) for the joint law of the observed design and response.
We compute a positive coefficient \(\Ical_{m,r}(\rho)\) for which
\[
 \KL(\Pp_{P,\rho}\|\Pp_{Q,\rho})
 =\KL(\Pp_{Q,\rho}\|\Pp_{P,\rho})
 =\tfrac12\Ical_{m,r}(\rho)\Delta^2(P,Q).
\]
The tangent Fisher information is
\(\Ical_{m,r}(\rho)I_{r(d-r)}\). This exact quadratic formula holds at
every parameter separation, but KL can be strongly affected by nearly
singular random designs. Their contribution to KL need not imply a
comparable contribution to testing accuracy. With the convention
\(h^2(\mathbb P,\mathbb Q)=1-\int\sqrt{d\mathbb P\,d\mathbb Q}\), our
main information result is the two-sided comparison
\begin{equation}\label{eq:intro-self-truncation}
 h^2(\Pp_{P,\rho},\Pp_{Q,\rho})
 \asymp_{m,r}
 x\Ical_{m,r}\!\left(\frac{\rho}{1+\rho x}\right),
 \qquad x=\Delta^2(P,Q)\le c_0(m,r),
\end{equation}
with constants uniform over \(\rho>0\) and \(d\ge2r\). The effective
signal is comparable to \(\min\{\rho,x^{-1}\}\). Thus the same local
information coefficient describes testing at nonzero separation after
accounting for the additional variance caused by rotating the subspace.

For heterogeneous tasks, the one-task comparison gives the additive curve
\begin{equation}\label{eq:intro-architecture-profile}
 \Phi_{\Acal}(x)=\sum_{t=1}^T
 x\Ical_{m_t,r}\!\left(\frac{\rho_t}{1+\rho_tx}\right),
 \qquad \Acal=\{(m_t,\rho_t):t\le T\}.
\end{equation}
Its derivative at zero is the aggregate Fisher coefficient; its value at
\(x>0\) describes the information available at that separation. Let
\(q=r(d-r)\), and let \(x_{\Acal}\) be the first crossing of
\(\Phi_{\Acal}\) with \(q\), capped at a fixed radius. For bounded task
sizes, we prove that minimax risk is comparable to \(x_{\Acal}\) under
\[
 \max_{t:m_t>r}\rho_tx_{\Acal}\le\ell_0.
\]
The condition restricts the saturation of individual tasks having more
observations than the rank and is automatic when all \(m_t\le r\).
For homogeneous tasks it holds whenever \(q/T\) is sufficiently small,
uniformly in signal strength. Four high-signal risk regimes then follow
according to the relation between task size and rank. For each fixed
admissible \((d,T)\) in this many-task range, risk tends to zero as
\(\rho\to\infty\) exactly when \(m>r\).

The statistical consequences concern both design comparison and the
scope of the minimax characterization. First, for \(r=2\) and one response
per task, we construct two designs with identical task counts, response
counts and pairwise KL divergences. Their Hellinger distances have
opposite orderings at two separations. For suitable common repetition
counts, the minimax ordering under squared chordal loss also reverses.
The Hellinger comparison also implies Blackwell incomparability. The
construction fixes observation counts; acquisition costs may differ
across signal strengths.
Second, for a fixed number of sufficiently overdetermined tasks, we
compare risk with
\begin{equation}\label{eq:intro-latent-frame}
 \E\tr\!\left(I_r+\sum_{t=1}^T\rho_tg_tg_t^\top\right)^{-1},
 \qquad g_t\stackrel{\rm iid}{\sim}N_r(0,I_r).
\end{equation}
This quantity accounts for small eigenvalues of the latent coefficient
Gram matrix. It yields the fixed-task risk regimes, while a separate
symmetry argument gives the exact positive high-signal limit when
\(T<r\). Adding sufficiently weak tasks gives examples in which the ratio
of minimax risk to the information-curve crossing diverges even though
the task count is large. These results specify when the information
curve determines estimation risk and why the taskwise condition needs a
replacement if it is removed.

\subsection{Relation to existing work}\label{sec:related-work}

Fisher information need not characterize a statistical experiment
\citep{KaganShepp2005,Pollard2013}. Hellinger information has an established
role in local minimax theory and design for nonregular models
\citep{LinMartinYang2019}; nonquadratic likelihood effects in
variance-component models are discussed by Battey and McCullagh
\citep{BatteyMcCullagh2024}. Our comparison
\eqref{eq:intro-self-truncation} is uniform in signal strength within a
model that is regular at each fixed signal. The isotropic-spike family
\(N(0,I+\lambda P)\) already has exact symmetric KL proportional to squared
chordal distance \citep{CaiMaWu2013}, and principal-angle formulas have
been used for Gaussian subspace classification at different signal
strengths \citep{HuangQiuCalderbank2016}. The coefficient and the
finite-separation comparison here average over the random design.

The insufficiency of a single divergence for decision comparison is
classical \citep{Blackwell1953,GoelDeGroot1979}. Reid and Williamson
\citep{ReidWilliamson2011} relate \(f\)-divergences to binary risk curves,
and Mu et al. \citep{MuPomattoStrackTamuz2021} study comparison under
repetition through R\'enyi divergences. Our construction fixes a continuous
Grassmann parameter space, squared chordal loss and every pairwise KL
divergence, then reverses the minimax ordering at different common
repetition counts. Matching KL also matches Fisher information in this
model, so these are the same matching requirement. The passage from
testing and entropy to minimax rates uses standard methods
\citep{DonohoLiu1991,YangBarron1999,Birge2006,Guntuboyina2011}.

Shared linear representations and task diversity have been studied
extensively \citep{Tripuraneni2020,Tripuraneni2021,Thekumparampil2021,
BoursierKonobeevFlammarion2022}. Duchi et al.
\citep{DuchiFeldmanHuTalwar2022} directly allow random task means, truncate
task information and require a substantial contribution outside the most
informative tasks; their principal random-effects model observes full
noisy vectors. Niu et al. \citep{NiuSuXuYang2025} establish nearly matching
subspace estimation bounds for heterogeneous clients. Their lower-bound
proof already integrates Gaussian task coefficients and obtains a
conditional covariance law of the form \eqref{eq:marginal-intro}.
Integrating random effects is therefore an existing technique. Our
results concern the uniform signal--separation comparison, the resulting
fixed-rank high-signal laws and the exact matched-KL minimax reversal,
which the cited bounds do not directly provide.

Covariance estimation from compressed observations has a developed
minimax theory \citep{AzizyanKrishnamurthySingh2018,CaiZhang2015}.
High-dimensional random-effects theory includes prediction and
hyper-covariance estimation \citep{JinBalasubramanianPaul2024}; recent
shared-subspace results study complete noisy matrix observations
\citep{MaMa2026,Agterberg2026}. These observation schemes and targets differ
from the grouped regression sketches considered here. A closer scalar
submodel occurs in SymbLearn \citep{BabyDasNagarajNetrapalli2023}: setting
its mean parameter to zero gives the no-additive-noise limit of our
normalized \(m=r=1\) model. Its bound concerns total error of the variance
parameter, including unknown scale, and does not directly give the
known-norm angular minimax result or the uniform finite-signal comparison
above. The multiplicative-noise mechanism is an existing precedent. Our
proofs combine Gaussian comparison, testing and entropy with classical
Wishart small-eigenvalue tools \citep{Edelman1991,Matsumoto2012}.

\subsection{Paper outline and notation}

Section~\ref{sec:model} specifies the model and loss.
Section~\ref{sec:information} gives the Fisher and Hellinger information
comparisons, and Section~\ref{sec:minimax} derives the minimax risk bounds
and homogeneous rates. Section~\ref{sec:minimax-reversal} constructs the
design comparison, including an analytical illustration of its information
curves. Section~\ref{sec:atomic-task} gives the fixed-task risk results
and the counterexamples, and Section~\ref{sec:discussion} discusses the
scope of the conclusions. All proofs are collected in Supplement A.

Throughout, \(\|\cdot\|_\F\) and \(\|\cdot\|_{\rm op}\) denote the
Frobenius and operator norms, respectively. We write \(\tr\) for the trace,
\(\Gr(r,d)\) for the Grassmann manifold and \(\KL\) for
Kullback--Leibler divergence. For nonnegative quantities, \(a\lesssim b\)
means \(a\le Cb\) with the dependence of \(C\) stated in context, and
\(a\asymp b\) means \(a\lesssim b\) and \(b\lesssim a\). We use
\(a\wedge b=\min\{a,b\}\) and \((a)_+=\max\{a,0\}\).

\section{Gaussian covariance sketches}\label{sec:model}

\subsection{Observation law}

Fix integers \(d>r\ge1\), \(m\ge1\), and \(T\ge1\).  Let
\[
 \Gcal_{r,d}=\{P\in\R^{d\times d}:P=P^\top=P^2,\ \tr(P)=r\}
\]
be the projection representation of \(\Gr(r,d)\).  The data are the
\(T\) independent pairs \((X_t,y_t)\) in \eqref{eq:model-intro}; the task
coefficients \(a_t\) are unobserved.  Since \(Ua_t\sim N_d(0,\lambda P)\),
the observed distribution depends on the subspace projector \(P\);
the choice of orthonormal basis \(U\) does not affect this distribution.

Integrating out \(a_t\) and dividing the response by the known noise
standard deviation \(\sigma\) gives the one-task joint density
\begin{equation}\label{eq:joint-density}
 p_{P,\rho}(X,y)=\phi_{md}(X)\,(2\pi)^{-m/2}
 \det C_P(X)^{-1/2}
 \exp\!\left\{-\frac12y^\top C_P(X)^{-1}y\right\},
\end{equation}
where
\begin{equation}\label{eq:C-def}
 C_P(X)=I_m+\rho XPX^\top.
\end{equation}
Here \(\phi_{md}\) is the density of the \(md\) independent standard
normal design entries.  The estimator observes \(X\) as well as \(y\), and
knows the noise scale and signal ratio \(\rho\).  We henceforth set
\(\sigma=1\).  Write \(\Pp_{P,\rho}\) for this joint law and
\(\Pp_{P,\rho}^{T}\) for its \(T\)-fold product.

Unless stated otherwise, \(m,r\) are fixed, whereas \(d,T\) and \(\rho\)
may vary.  Constants indexed by \((m,r)\) depend only on these two integers;
all comparisons are uniform over the other parameters in their stated
ranges.

\subsection{Loss and minimax risk}

For \(P,Q\in\Gcal_{r,d}\), define
\begin{equation}\label{eq:Delta}
 \Delta^2(P,Q)=\frac12\|P-Q\|_\F^2
 =r-\tr(PQ).
\end{equation}
This is the sum of the squared sines of the principal angles.  For
\(r=1\), if \(P=uu^\top\) and \(Q=vv^\top\), it equals
\(1-(u^\top v)^2\), so the loss does not depend on the signs chosen for the
two unit vectors.  We study the minimax risk
\begin{equation}\label{eq:minimax-risk}
 \mathfrak R_{T,d}(m,r,\rho)
 =\inf_{\widehat P}\sup_{P\in\Gcal_{r,d}}
 \E_{P,\rho}\Delta^2(\widehat P,P).
\end{equation}
The infimum is over measurable estimators with values in \(\Gcal_{r,d}\),
including randomized estimators with independent auxiliary randomness.
The parameter dimension is \(q=r(d-r)\).  Increasing \(m\) or \(\rho\)
improves measurement of each task coefficient, while increasing \(T\)
provides additional independent coefficients.  The observed distribution
determines how these changes affect subspace risk.

\section{Fisher and Hellinger information}\label{sec:information}

The joint observation law has a scalar Fisher information coefficient.
We compute this coefficient and determine how it describes information
at nonzero subspace separation.

\subsection{Exact KL divergence}\label{sec:KL}

Let \(Z\in\R^{m\times r}\) have iid \(N(0,1)\) entries and define
\begin{align}
 b_{m,r}(\rho)
   &=\E\tr(I_m+\rho ZZ^\top)^{-1},\label{eq:b-def-intro}\\
 \Ical_{m,r}(\rho)
   &=\left(\rho+\frac1r\right)b_{m,r}(\rho)-\frac mr.
   \label{eq:I-def-intro}
\end{align}
The expectation is over the random design restricted to the unknown
subspace.  The scalar \(\Ical_{m,r}(\rho)\) measures local information per
task; the next theorem also identifies its role in KL divergence at any
parameter separation.

\begin{theorem}[Exact global KL geometry]\label{thm:exact-KL}
For every \(\rho>0\) and every \(P,Q\in\Gcal_{r,d}\),
\begin{equation}\label{eq:exact-KL}
 \KL(\Pp_{P,\rho}\|\Pp_{Q,\rho})
 =\KL(\Pp_{Q,\rho}\|\Pp_{P,\rho})
 =\frac{\Ical_{m,r}(\rho)}2\Delta^2(P,Q).
\end{equation}
In particular, \(\Ical_{m,r}(\rho)>0\).  In any orthonormal tangent chart on
\(\Gr(r,d)\), the one-task Fisher information for the \(q=r(d-r)\) tangent
coordinates is
\begin{equation}\label{eq:fisher-matrix}
 \Ical_{m,r}(\rho)I_q.
\end{equation}
\end{theorem}

The matrices \(XPX^\top\) and \(XQX^\top\) have the same distribution,
so their expected log determinants cancel.  Rotational invariance makes
the remaining trace proportional to \(r-\tr(PQ)\).  Consequently,
matching \(\Ical_{m,r}(\rho)\) matches every pairwise KL divergence.
The symmetry in \eqref{eq:exact-KL} follows from this covariance family.

\subsection{Low- and high-signal information}

The small eigenvalues of \(ZZ^\top\) determine the high-signal behavior
of the coefficient.  The four cases below lead to different minimax rates.

\begin{theorem}[Wishart information classes]\label{thm:I-asymptotics}
For fixed positive integers \(m,r\), the following statements hold.
\begin{enumerate}[label=(\alph*)]
\item As \(\rho\downarrow0\),
\begin{equation}\label{eq:I-low}
 \Ical_{m,r}(\rho)=m(m+1)\rho^2+O_{m,r}(\rho^3).
\end{equation}
\item As \(\rho\to\infty\),
\begin{equation}\label{eq:I-high}
 \Ical_{m,r}(\rho)\asympc
 \begin{cases}
 (m-r)\rho, &m>r,\\
 \rho^{1/2}, &m=r,\\
 \log\rho, &r=m+1,\\
 1, &r\ge m+2.
 \end{cases}
\end{equation}
When \(r\ge m+2\), the finite limit is
\begin{equation}\label{eq:I-limit}
 \lim_{\rho\to\infty}\Ical_{m,r}(\rho)
 =\frac{m(m+1)}{r(r-m-1)}.
\end{equation}
When \(m>r\), \(\Ical_{m,r}(\rho)/\rho\to m-r\).
\end{enumerate}
\end{theorem}

\begin{lemma}[Uniform information envelopes]\label{lem:I-global}
For fixed \(m,r\), positivity, continuity, and the endpoint expansions give
the following global envelopes, uniformly for every \(s>0\):
\begin{equation}\label{eq:I-global-envelopes}
 \Ical_{m,r}(s)\asympc
 \begin{cases}
 \displaystyle s^2/(1+s),&m>r,\\[3pt]
 \displaystyle s^2/(1+s)^{3/2},&m=r,\\[3pt]
 \displaystyle \{s^2/(1+s)^2\}\log(e+s),&r=m+1,\\[3pt]
 \displaystyle s^2/(1+s)^2,&r\ge m+2.
 \end{cases}
\end{equation}
\end{lemma}

\subsection{Hellinger distance at finite separation}
\label{sec:hellinger}

For dominated laws \(P_0,P_1\), use the convention
\begin{equation}\label{eq:H-def}
 h^2(P_0,P_1)=1-\int\sqrt{dP_0dP_1}\in[0,1].
\end{equation}
For fixed \(\rho\) and \(x=\Delta^2(P,Q)\downarrow0\), Fisher
information gives squared Hellinger distance of order
\(x\Ical_{m,r}(\rho)\).  This approximation need not be uniform as
\(\rho\) increases.  A rotation of squared size \(x\) introduces variance
of order \(\rho x\) in design directions with small signal variance.
The transition occurs when \(\rho x\) is of order one.  To account for
this transition, set
\begin{equation}\label{eq:rho-effective}
 \rho_x=\frac{\rho}{1+\rho x}=\frac1{\rho^{-1}+x},
 \qquad
 \Psi_{m,r,\rho}(x)=x\Ical_{m,r}(\rho_x).
\end{equation}
The effective signal \(\rho_x\) is comparable to
\(\min\{\rho,x^{-1}\}\).  Its ratio to \(\rho\) tends to one when
\(\rho x\to0\), and it is bounded by \(x^{-1}\) at larger separation.
The next theorem gives a two-sided Hellinger comparison that remains
uniform in \(\rho\) and \(d\).

\begin{theorem}[Uniform Hellinger comparison]\label{thm:Hellinger}
Fix \(m,r\).  There are constants \(c_0,c,C>0\) such that, for all
\(d\ge2r\), \(\rho>0\), and \(P,Q\in\Gcal_{r,d}\) with
\(x=\Delta^2(P,Q)\le c_0\),
\begin{equation}\label{eq:H-equivalence}
 c\Psi_{m,r,\rho}(x)
 \le h^2(\Pp_{P,\rho},\Pp_{Q,\rho})
 \le C\Psi_{m,r,\rho}(x).
\end{equation}
\end{theorem}

For a one-dimensional subspace and one response per task, the bound
reduces to the following two expressions.

\begin{corollary}[Scalar hard-edge cusp]\label{thm:scalar-H}
If \(m=r=1\), \(\rho\ge1\), and
\(x=\Delta^2(P,Q)\le c_0\), then
\begin{equation}\label{eq:scalar-cusp}
 h^2(\Pp_{P,\rho},\Pp_{Q,\rho})
 \asymp
 \begin{cases}
 \sqrt\rho\,x,&x\le\rho^{-1},\\
 \sqrt x,&\rho^{-1}<x\le c_0.
\end{cases}
\end{equation}
\end{corollary}

The cusp is where tangent Fisher extrapolation ceases to predict Hellinger
geometry in this experiment: the infinitesimal coefficient is
\(\Ical_{1,1}(\rho)\asymp\sqrt\rho\), but alternatives farther
than \(\rho^{-1/2}\) in chordal distance are governed by \(\sqrt x\).

\begin{remark}[Comparison with a lower-signal observation]
Adding independent Gaussian response noise and rescaling lowers the signal
from \(\rho\) to any \(s\le\rho\), without improving a statistical decision
\citep{Blackwell1953}.  Taking \(s=c\rho_x\) for a sufficiently small fixed
\(c>0\) makes \(sx\) small enough for the local Hellinger comparison.
The envelopes in \cref{lem:I-global} then give the lower bound in
\cref{thm:Hellinger}; a Gaussian log-determinant bound gives the upper
bound.  Both comparisons are uniform in signal strength.
\end{remark}

\section{Minimax risk}\label{sec:minimax}

For independent tasks, the one-task Hellinger comparisons combine into
an additive information curve.  We show that its first crossing of the
parameter dimension determines the minimax risk under a taskwise signal
condition.  The homogeneous rates follow by specialization.

\subsection{Information curves}\label{sec:architecture}

Allow task size and signal to vary across tasks.  The information at
separation \(x\) adds across tasks; for homogeneous tasks the sum is
\(T\Psi_{m,r,\rho}\).

For task \(t\), let \(\Pp^{(m_t)}_{P,\rho_t}\) denote the one-task law with
\(m_t\) rows and signal \(\rho_t\).  Write
\begin{equation}\label{eq:heterogeneous-law}
 \mathbf P_{P,\Acal}
 =\bigotimes_{t=1}^T\Pp^{(m_t)}_{P,\rho_t},
 \qquad
 \Acal=\{(m_t,\rho_t):t\le T\},
\end{equation}
where the task sizes and signals are known.  For
\(x=\Delta^2(P,Q)\), define
\begin{equation}\label{eq:architecture-profile}
 \psi_t(x)=x\Ical_{m_t,r}\!\left(\frac{\rho_t}{1+\rho_tx}\right),
 \qquad
 \Phi_{\Acal}(x)=\sum_{t=1}^T\psi_t(x).
\end{equation}
The infinitesimal coefficient is
\(\Phi_{\Acal}'(0)=\sum_t\Ical_{m_t,r}(\rho_t)\), but the whole curve records
how the contribution of each task changes with parameter separation.
For example, two tasks with the same size \(m\) and signals \(\rho_1,\rho_2\)
contribute \(\Psi_{m,r,\rho_1}(x)+\Psi_{m,r,\rho_2}(x)\); equal signals
reduce this expression to \(2\Psi_{m,r,\rho}(x)\).

\begin{theorem}[KL and Hellinger distance for heterogeneous tasks]
\label{thm:heterogeneous-product-H}
Fix positive integers \(r\) and \(M\).  There are constants
\(c_{0,M,r},c^{\rm H}_{M,r},C^{\rm H}_{M,r},\delta_{M,r}>0\), depending
only on \((M,r)\), such that the following holds.
For every \(d\ge2r\), every design satisfying \(1\le m_t\le M\), and
every \(P,Q\in\Gcal_{r,d}\) with
\(x=\Delta^2(P,Q)\le c_{0,M,r}\),
\begin{align}
 \KL(\mathbf P_{P,\Acal}\|\mathbf P_{Q,\Acal})
 &=\frac{x}{2}\sum_{t=1}^T\Ical_{m_t,r}(\rho_t),
 \label{eq:heterogeneous-KL}\\
 c^{\rm H}_{M,r}\{1\wedge\Phi_{\Acal}(x)\}
 &\le h^2(\mathbf P_{P,\Acal},\mathbf P_{Q,\Acal})
 \le C^{\rm H}_{M,r}\{1\wedge\Phi_{\Acal}(x)\}.
 \label{eq:heterogeneous-H}
\end{align}
More precisely,
\begin{equation}\label{eq:heterogeneous-affinity}
 1-h^2(\mathbf P_{P,\Acal},\mathbf P_{Q,\Acal})
 =\prod_{t=1}^T\left\{1-h^2\!\left(
   \Pp^{(m_t)}_{P,\rho_t},\Pp^{(m_t)}_{Q,\rho_t}\right)\right\}.
\end{equation}
If additionally \(\max_t\psi_t(x)\le\delta_{M,r}\), the order-\(1/2\)
R\'enyi divergence satisfies
\begin{equation}\label{eq:heterogeneous-renyi}
 D_{1/2}(\mathbf P_{P,\Acal}\|\mathbf P_{Q,\Acal})
 \asymp_{M,r}\Phi_{\Acal}(x).
\end{equation}
\end{theorem}

\subsection{Heterogeneous tasks}\label{sec:unified-minimax}

We henceforth take \(c_{0,M,r}\) small enough for both
\cref{thm:heterogeneous-product-H} and the minimax construction below;
decreasing this radius preserves the preceding theorem.

A fixed-ratio packing of a local Grassmann ball has log-cardinality of
order \(q=r(d-r)\).  The information available to distinguish its points
must therefore be compared with \(q\), suggesting the balance
\(\Phi_{\Acal}(x)\asymp q\).  This argument concerns additive testing
information, such as the R\'enyi divergence in
\eqref{eq:heterogeneous-renyi}; the product Hellinger distance itself is
bounded by one.  The additional taskwise condition below is needed to
turn this balance into matching minimax bounds.

With \(c_{0,M,r}\) fixed as in \cref{thm:heterogeneous-product-H}, for any
finite design satisfying \(1\le m_t\le M\), define the capped first
crossing
\begin{equation}\label{eq:architecture-xstar}
 x_{\Acal}=\inf\{x\in(0,c_{0,M,r}]:\Phi_{\Acal}(x)\ge q\},
\end{equation}
with \(x_{\Acal}=c_{0,M,r}\) if the threshold set is empty.  The next result allows every task to have a different known signal.

\begin{theorem}[Minimax risk for heterogeneous tasks]
\label{thm:noniid-heterogeneous-minimax}
Fix positive integers \(r,M\).  There are constants
\(\ell_{0,M,r},c^{\rm min}_{M,r},C^{\rm min}_{M,r}>0\), depending only on
\((M,r)\), such that the following holds.  Let \(d\ge2r\), let
\(1\le m_t\le M\), and let \(\rho_t>0\) be arbitrary known deterministic
signal values.  If
\begin{equation}\label{eq:architecture-granularity}
 \max_{t:m_t>r}\rho_t x_{\Acal}\le\ell_{0,M,r},
\end{equation}
where the maximum of the empty set is zero, then
\begin{equation}\label{eq:noniid-architecture-minimax}
 c^{\rm min}_{M,r}x_{\Acal}
 \le
 \inf_{\widehat P}\sup_{P\in\Gcal_{r,d}}
 \E_{P,\Acal}\Delta^2(\widehat P,P)
 \le C^{\rm min}_{M,r}x_{\Acal}.
\end{equation}
The constants do not depend on \(T\), on the number of distinct signal
values, or on their magnitudes subject to
\eqref{eq:architecture-granularity}.
\end{theorem}

Condition \eqref{eq:architecture-granularity} is imposed only on tasks
with \(m_t>r\).  For these tasks it requires \(\rho_tx_{\Acal}\) to remain
small, so their information at the target scale is comparable to their
local information.  When all \(m_t\le r\), the condition is vacuous.
It does not require repeated task types: every \(\rho_t\) may be different.

The condition is sufficient for the risk comparison.  Each task contains
one random coefficient vector, even when its conditional measurement
noise is small.  Section~\ref{sec:atomic-task} gives counterexamples in
which a few precisely measured tasks dominate the information and the
first crossing underestimates risk.

The lower bound uses a common local prior; the upper bound uses pairwise
tests based on all tasks.  Neither argument introduces a factor depending
on the number of distinct signal values.

\subsection{Homogeneous tasks and the four regimes}\label{sec:homogeneous-tasks}

Let \(a=q/T\), where \(q=r(d-r)\).  The condition \(a\le a_0\) below
requires sufficiently many tasks relative to the parameter dimension.

With the constant \(c_0\) from \cref{thm:Hellinger}, set
\begin{equation}\label{eq:xstar}
 x_\star:=\inf\{x\in(0,c_0]:\Psi_{m,r,\rho}(x)\ge a\},
\end{equation}
with \(x_\star=c_0\) if the set is empty.

\begin{remark}[Homogeneous tasks satisfy the taskwise signal condition]\label{rem:homogeneous-granularity}
Set \(M=m\), \(m_t=m\), and \(\rho_t=\rho\).  Then
\(\Phi_{\Acal}=T\Psi_{m,r,\rho}\).  If \(m\le r\),
\eqref{eq:architecture-granularity} is automatic.  If \(m>r\), there is
\(a_0>0\), depending only on \((m,r)\), such that
\[
 \frac qT\le a_0
 \quad\Longrightarrow\quad
 \rho x_{\Acal}\le\ell_{0,m,r}
 \qquad\text{for every }\rho>0.
\]
With a common cap, \(x_{\Acal}=x_\star\); with the two stated
caps, the crossings are comparable by constants depending only on
\((m,r)\).  The verification, including the cap convention, is given in
the supplement.  Thus the homogeneous theorem below is a corollary of
\cref{thm:noniid-heterogeneous-minimax}.
\end{remark}

\begin{corollary}[Minimax risk for homogeneous tasks]\label{thm:minimax}
Fix \(m,r\).  There are constants \(a_0,c,C>0\), depending only on \(m,r\),
such that, for every \(\rho>0\), whenever \(d\ge2r\) and
\(a=q/T\le a_0\),
\begin{equation}\label{eq:minimax-fixed}
 cx_\star
 \le\mathfrak R_{T,d}(m,r,\rho)
 \le Cx_\star.
\end{equation}
\end{corollary}
The supplement also retains a direct proof, which gives the homogeneous
estimator construction explicitly.

The direct lower bound uses a local isotropic Grassmann prior and the
log-determinant inequality to bound average Gaussian channel capacity.
The upper bound uses robust tests between Hellinger balls when \(m\le r\),
and minimizes a log-residual criterion on a finite net when \(m>r\).
Both bounds are comparable to the first crossing.
This construction specializes the classical entropy--testing route to minimax
rates \citep{DonohoLiu1991,YangBarron1999,Birge2006,Guntuboyina2011} to the
scale-dependent metric generated by \cref{thm:Hellinger}.

\begin{corollary}[High-signal minimax rates]\label{cor:four-rates}
Under the assumptions of \cref{thm:minimax}, let \(a=q/T\le a_0\).  For
\(\rho\ge1\),
\begin{equation}\label{eq:four-rates}
 \mathfrak R_{T,d}(m,r,\rho)\asympc
 \begin{cases}
 \displaystyle \frac a{(m-r)\rho},&m>r,\\[7pt]
 \displaystyle \frac a{\sqrt\rho}+a^2,&m=r,\\[7pt]
 \displaystyle
 \frac a{\log\{e+(\rho^{-1}+a)^{-1}\}},&r=m+1,\\[10pt]
 a,&r\ge m+2.
 \end{cases}
\end{equation}
All four expressions are capped above by a fixed constant when necessary.  At
weak signal \(0<\rho\le1\), in every replication regime,
\begin{equation}\label{eq:minimax-weak}
 \mathfrak R_{T,d}(m,r,\rho)
 \asympc\left(\frac a{\rho^2}\right)\wedge1.
\end{equation}
\end{corollary}

\begin{corollary}[High-signal consistency boundary in the grouped
random-effects experiment]
\label{cor:replication-threshold}
Fix \(m,r\).  For every admissible pair \((d,T)\) satisfying \(d\ge2r\) and
\(a=q/T\in(0,a_0]\),
\begin{equation}\label{eq:threshold-iff}
 \lim_{\rho\to\infty}\mathfrak R_{T,d}(m,r,\rho)=0
 \quad\Longleftrightarrow\quad m>r.
\end{equation}
The comparison constants are uniform over all such admissible pairs.  More
quantitatively, the risk when task size exceeds rank is \(\asympc a/\rho\), whereas
for \(m=r\), \(r=m+1\), and \(r\ge m+2\) its high-signal limits are of order
\(a^2\), \(a/\log(e/a)\), and \(a\), respectively.
The limits exist because Gaussian degradation makes the minimax risk
nonincreasing in \(\rho\).
\end{corollary}

For \(m=r=1\), the local Fisher term \(a/\sqrt\rho\) dominates the hard-edge
floor term \(a^2\) when \(T\gtrsim q\sqrt\rho\), up to the constants implicit
in \(\asymp\).  Outside that range,
increasing \(\rho\) cannot improve the leading risk.

\section{Experimental design with identical KL divergences}
\label{sec:minimax-reversal}

We now construct two designs with identical pairwise KL divergences
whose minimax ordering reverses between two common repetition counts.
Every task has \(r=2\) and \(m=1\), so the taskwise signal condition
is automatic.  Write \(I(s)=\Ical_{1,2}(s)\).  In this logarithmic
information regime, the scalar resolvent has the high-signal expansion
\begin{equation}\label{eq:I12-log-expansion}
 I(s)=\frac12\log s+C_0+o(1),
 \qquad C_0=\frac{\log2-\gamma-1}{2}.
\end{equation}
Consequently, if \(\rho=R^a\) and \(x=R^{-\beta}\), then
\begin{equation}\label{eq:log-truncation-rule}
 I\!\left(\frac{\rho}{1+\rho x}\right)
 =\frac12\min(a,\beta)\log R+O(1).
\end{equation}
The Fisher coefficient depends on the exponents \(a\), while the
information at separation \(x\) depends on the truncated exponents
\(\min(a,\beta)\).

Fix an integer \(L\ge3\), put \(N=L^2\), and consider the two \(N\)-task base
designs
\begin{align}
 \Acal_{R,L}^{A}
 &=\{\underbrace{R,\ldots,R}_{L},
       \underbrace{1,\ldots,1}_{N-L}\},
 \label{eq:amplified-A}\\
 \Acal_{R,L}^{B}
 &=\{\underbrace{R^{1/N},\ldots,R^{1/N}}_{N-1},
       \widetilde\rho_{R,L}\}.
 \label{eq:amplified-B}
\end{align}
The entries list task signals; every task still has one response.  Choose
\(\widetilde\rho_{R,L}\) to solve
\begin{equation}\label{eq:amplified-Fisher-match}
 I(\widetilde\rho_{R,L})
 =LI(R)+(N-L)I(1)-(N-1)I(R^{1/N}).
\end{equation}
For large \(R\), a solution exists and every such solution satisfies
\begin{equation}\label{eq:rho-tilde-exponent}
 \frac{\log\widetilde\rho_{R,L}}{\log R}
 \longrightarrow L-1+\frac1N.
\end{equation}
Both designs have \(N\) tasks and \(N\) responses.
Equation \eqref{eq:amplified-Fisher-match}, together with
\eqref{eq:heterogeneous-KL}, makes their KL divergences identical for every
parameter pair.  Equality of tangent Fisher information follows from this
same identity.
\subsection{The risk reversal}

For \(C\in\{A,B\}\), let \(h_C^2(P,Q)\) be the squared Hellinger distance
under one base design, and let \(\mathfrak R_C^*(K)\) be the minimax risk
in squared chordal loss after \(K\) independent repetitions of that design.

\begin{theorem}[Identical KL divergences and reversed minimax risks]
\label{thm:minimax-architecture-reversal}
Fix \(r=2\) and \(d\ge4\).  There is an integer \(L\ge3\) such that, for all
sufficiently large \(R\), the two base experiments have the same task count,
the same response count, and identical pairwise KL divergence for every
\(P,Q\), yet
\begin{align}
 h_A^2(P,Q)&<h_B^2(P,Q)
 &&\text{when }\Delta^2(P,Q)=R^{-1/(2N)},
 \label{eq:coarse-H-reversal}\\
 h_A^2(P,Q)&>h_B^2(P,Q)
 &&\text{when }\Delta^2(P,Q)=R^{-1/2}.
 \label{eq:fine-H-reversal}
\end{align}
Hence neither base experiment Blackwell-dominates the other.  Moreover, there
are repetition counts
\(K_{\rm coarse}(R)<K_{\rm fine}(R)\), both tending to infinity, with the
following property.  At either count, repeat the entire base design
\eqref{eq:amplified-A} or \eqref{eq:amplified-B} exactly \(K\) times.  The
two resulting experiments have the same number of tasks, the same number of
responses, and exactly the same aggregate Fisher information, but
\begin{align}
 \mathfrak R^*_{A}(K_{\rm coarse})
 &>\mathfrak R^*_{B}(K_{\rm coarse}),
 \label{eq:coarse-risk-reversal}\\
 \mathfrak R^*_{A}(K_{\rm fine})
 &<\mathfrak R^*_{B}(K_{\rm fine}).
 \label{eq:fine-risk-reversal}
\end{align}
Thus the design with smaller minimax risk changes as the common repetition
count increases from \(K_{\rm coarse}\) to \(K_{\rm fine}\).
\end{theorem}

Let \(\Phi_A,\Phi_B\) be the information curves for one copy of each
design.  The truncation rule gives
\begin{align}
 \frac{\Phi_A(R^{-1/(2N)})}{\Phi_B(R^{-1/(2N)})}
 &\longrightarrow\frac1L,
 \label{eq:coarse-profile-amplified}\\
 \frac{\Phi_A(R^{-1/2})}{\Phi_B(R^{-1/2})}
 &\longrightarrow\frac{L}{3-2/N}.
 \label{eq:fine-profile-amplified}
\end{align}
Increasing \(L\) separates these ratios from one in opposite directions.
Since both curves tend to zero at the displayed scales,
\cref{thm:heterogeneous-product-H} gives the strict Hellinger orderings
when \(L\) is sufficiently large.  Repetition multiplies both curves by
\(K\), moving their crossings with \(q\) to finer scales.  The minimax
comparison constants depend only on \((M,r)=(1,2)\), so one can choose
\(L\) large enough to obtain the two strict risk inequalities.  The
complete choice of repetition counts is given in the supplement.

\subsection{Information curves for the two designs}

\begin{figure}[t]
\centering
\includegraphics[width=.95\textwidth]{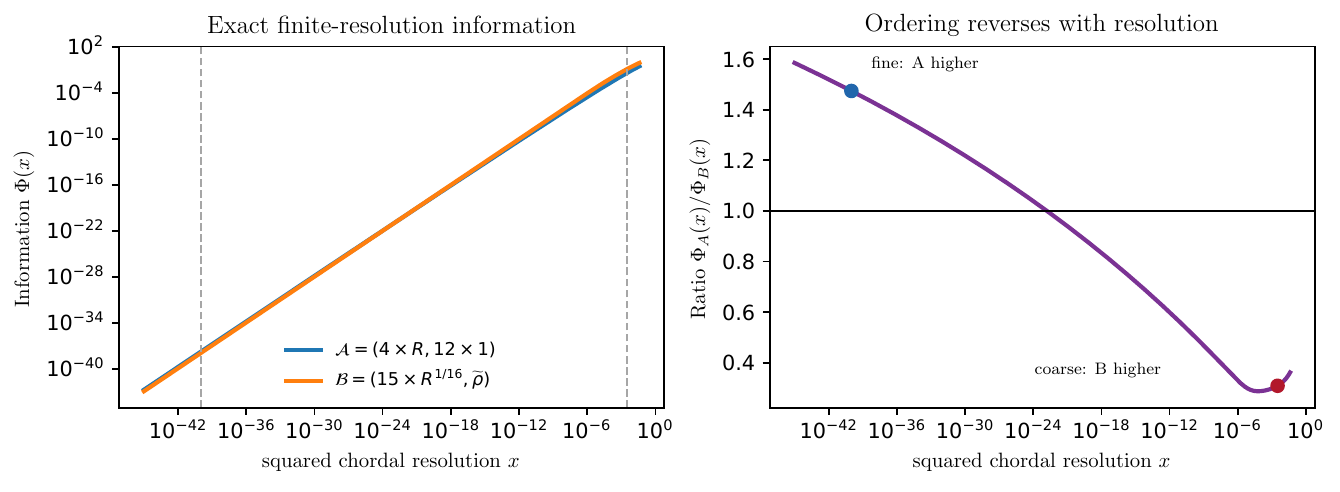}
\caption{A finite illustration of the equal-Fisher construction with
\(L=4\), \(N=16\), and \(R=10^{80}\).  The tail signal
\(\widetilde\rho\) is solved from \eqref{eq:amplified-Fisher-match}, so the
two tangent Fisher coefficients are equal before the curves are evaluated.
The left panel shows the exact \(\Ical_{1,2}\)-based information curves; the right panel
shows their ratio.  The marked fine and coarse scales have opposite orderings.
The strict minimax inequalities require a sufficiently large \(L\),
as specified in the theorem.}
\label{fig:architecture-crossing}
\end{figure}

\Cref{fig:architecture-crossing} illustrates the information curves for
one finite choice of the design parameters.  The left panel shows that
\(\Phi_A\) is below \(\Phi_B\) at the marked coarse scale and above it
at the fine scale; the right panel displays the same change through
\(\Phi_A/\Phi_B\).  These are evaluations of the theoretical information
curves, not Monte Carlo estimates of minimax risk.  The figure illustrates
the mechanism, while the theorem uses a sufficiently large \(L\) to
establish strict minimax inequalities.

By data processing, the Hellinger crossing implies Blackwell
incomparability.  Under squared chordal loss, the minimax ordering reverses
at different common repetition counts despite identical task counts,
response counts and pairwise KL divergences.  The comparison fixes
observation counts; acquisition costs may differ across signal strengths.

\FloatBarrier

\section{Fixed task counts and the taskwise signal condition}
\label{sec:atomic-task}

The information curve describes testing between two fixed projectors.
Estimating an entire subspace also requires enough independent task
coefficients to span it.  Repeated measurements within one task do not
supply new coefficient vectors.  Thus a few accurately measured tasks can
have large Fisher information while leaving part of the subspace poorly
estimated.  The importance of task diversity, and restrictions excluding
domination by a few informative tasks, already appear in
Duchi et al. \citep{DuchiFeldmanHuTalwar2022}.

\subsection{Minimax risk for fixed task counts}

We quantify this restriction for a fixed number of overdetermined tasks.
Fix \(d\ge 2r\), a finite task count \(T\), and an integer
\(M\ge d+2\).  Task \(t\) has known task size and signal satisfying

\begin{equation}\label{eq:atomic-architecture-range}
 d+2\le m_t\le M,
 \qquad \rho_t\ge1,
 \qquad 1\le t\le T.
\end{equation}

Equivalently to its marginal covariance formulation, the task can be written

\begin{equation}\label{eq:atomic-latent-model}
 y_t=\sqrt{\rho_t}\,X_tUz_t+\varepsilon_t,
 \qquad
 z_t\sim N_r(0,I_r),\quad \varepsilon_t\sim N_{m_t}(0,I_{m_t}),
\end{equation}

where all displayed random elements are independent, \(X_t\) has iid
\(N(0,1)\) entries, and \(P=UU^\top\in\Gcal_{r,d}\).  Let

\begin{equation}\label{eq:atomic-risk}
 \mathfrak R_{\rm at}(\mathsf A)
 =\inf_{\widehat P}\sup_{P\in\Gcal_{r,d}}
   \E_{P,\mathsf A}\Delta^2(\widehat P,P),
 \qquad
 \mathsf A=\{(m_t,\rho_t):t\le T\}.
\end{equation}

For independent \(g_t\sim N_r(0,I_r)\), define the Gram matrix of the
latent coefficients and the expected trace of its regularized inverse:

\begin{equation}\label{eq:latent-frame-functional}
 G_{\mathsf A}=\sum_{t=1}^T\rho_tg_tg_t^\top,
 \qquad
 \Lambda(\mathsf A)
 =\E\tr(I_r+G_{\mathsf A})^{-1}.
\end{equation}

A small eigenvalue of \(G_{\mathsf A}\) means that the realized task
coefficients provide little signal in a subspace direction.  The
regularized inverse accounts for the bounded loss in that event.  For example,
with equal signals and \(T<r\), the matrix has \(r-T\) zero eigenvalues
almost surely, so \(\Lambda(\mathsf A)\ge r-T\).  This collective
restriction is not recorded by \(\Phi_{\mathsf A}\).

\begin{theorem}[Minimax risk for a fixed number of overdetermined tasks]
\label{thm:latent-frame-minimax}
Fix \(d\ge2r\), \(T\ge1\), and \(M\ge d+2\).  There are constants
\(0<c<C<\infty\), depending only on \((d,r,T,M)\), such that every
design satisfying \eqref{eq:atomic-architecture-range} obeys

\begin{equation}\label{eq:latent-frame-minimax}
 c\Lambda(\mathsf A)
 \le \mathfrak R_{\rm at}(\mathsf A)
 \le C\Lambda(\mathsf A).
\end{equation}

The constants are uniform over all signal magnitudes
\((\rho_1,\ldots,\rho_T)\in[1,\infty)^T\) and all task sizes in the stated
range.
\end{theorem}

The lower bound on task size permits an exact least-squares reduction
with finite mean noise energy, since
\(\E\operatorname{tr}(X_t^\top X_t)^{-1}=d/(m_t-d-1)\).
The comparison is uniform over the signal values for fixed
\((d,r,T,M)\) and task sizes satisfying
\eqref{eq:atomic-architecture-range}.

\subsection{High-signal rates and the exact risk limit}

For equal signals, \(G_{\mathsf A}=\rho ZZ^\top\), where \(Z\) is an
\(r\times T\) standard Gaussian matrix.  Standard real-Wishart
small-eigenvalue asymptotics then give the following rates.

\begin{corollary}[The task-rank hard edge]
\label{cor:task-rank-hard-edge}
Fix \(d\ge2r\), \(m\ge d+2\), and \(T\ge1\).  If every task has task size
\(m\) and signal \(\rho\), then, as \(\rho\to\infty\),

\begin{equation}\label{eq:task-rank-four-phases}
 \mathfrak R_{T,d}(m,r,\rho)\asymp_{d,r,T,m}
 \begin{cases}
  1, & T<r,\\[2pt]
  \rho^{-1/2}, & T=r,\\[2pt]
  (\log\rho)/\rho, & T=r+1,\\[2pt]
  \rho^{-1}, & T\ge r+2.
 \end{cases}
\end{equation}

If \(T<r\), the exact high-signal limit is

\begin{equation}\label{eq:noiseless-floor-exact}
 \lim_{\rho\to\infty}\mathfrak R_{T,d}(m,r,\rho)
 =\frac{(r-T)(d-r)}{d-T},
 \qquad T<r.
\end{equation}
\end{corollary}

When \(T<r\), noiseless task vectors determine only a
\(T\)-dimensional part of the subspace.  Averaging the unobserved
orthogonal complement gives \eqref{eq:noiseless-floor-exact}; the
posterior-projector rule used in this calculation is standard in Bayesian
subspace estimation \citep{BessonDobigeonTourneret2011}.

\subsection{Failure of an unconditional first-crossing rule}

We compare \(\Lambda\) with the information-curve prediction in two
designs.  The first fixes \(T\), outside the many-task range of
\cref{thm:minimax}.  The second adds increasingly many weak tasks.
These comparisons show that a large task count alone does not ensure
the risk characterization.

\begin{proposition}[Failure of the first-crossing rule with fixed task count]
\label{prop:granularity-converse}
Under the assumptions of \cref{cor:task-rank-hard-edge}, put
\(q=r(d-r)\), and suppose

\begin{equation}\label{eq:profile-crossing-condition}
 T(m-r)>q.
\end{equation}

Let \(x_{\rm prof}(\rho)\) be the crossing in
\eqref{eq:architecture-xstar}, with
\(T\Psi_{m,r,\rho}(x_{\rm prof})=q\) for all sufficiently large \(\rho\).
Then

\begin{equation}\label{eq:profile-crossing-limit}
 \rho x_{\rm prof}(\rho)
 \longrightarrow
 c_T:=\frac{q}{T(m-r)-q}\in(0,\infty).
\end{equation}

Consequently,

\begin{equation}\label{eq:profile-failure-factors}
 \frac{\mathfrak R_{T,d}(m,r,\rho)}{x_{\rm prof}(\rho)}
 \asymp_{d,r,T,m}
 \begin{cases}
  \rho, &T<r,\\
  \rho^{1/2}, &T=r,\\
  \log\rho, &T=r+1,\\
  1, &T\ge r+2.
 \end{cases}
\end{equation}

In particular, no signal-uniform comparison
\(\mathfrak R_{T,d}\asymp x_{\rm prof}\) is possible without an additional
condition in the first three rows.  On the other hand, the last row shows
that the pointwise requirement
\(\max_t\rho_t x_{\mathsf A}\le\ell_0\) is not necessary for the rate itself.
Within this fixed-task submodel, the discrepancy is recorded by the collective
lower tail of \(G_{\mathsf A}\), through \(\Lambda(\mathsf A)\).
\end{proposition}

\begin{proposition}[A counterexample with arbitrarily many weak tasks]
\label{prop:padded-granularity-converse}
Use \eqref{eq:atomic-risk} with its natural extension to arbitrary positive
signals.
Fix \(r\ge1\), put \(d=2r\) and \(q=r^2\), and choose a task size
\(m\ge d+2\).  Fix also a reference threshold for the taskwise signal condition \(\ell_0>0\).
For every large strong signal \(\rho\), form a design
\(\mathsf A_\rho^{\rm pad}\) with

\begin{itemize}
\item \(r\) strong tasks of task size \(m\) and signal \(\rho\);
\item \(N_\rho\) weak tasks of the same task size and signal
      \(\varepsilon_\rho>0\).
\end{itemize}

Assume

\begin{equation}\label{eq:padding-conditions}
 N_\rho\longrightarrow\infty,\qquad
 N_\rho\varepsilon_\rho^2=o(\rho^{-1}).
\end{equation}

For example, \(N_\rho=\lceil\rho\rceil\) and
\(\varepsilon_\rho=\rho^{-2}\) satisfy these conditions.  If

\begin{equation}\label{eq:padded-strong-crossing}
 r(m-r)>q,
 \qquad
 c_{\rm pad}:=\frac{q}{r(m-r)-q}>\ell_0,
\end{equation}

then the following statements hold.

\begin{enumerate}[label=(\alph*)]
\item For every prescribed many-task constant \(a_0>0\),

\[
 \frac{q}{r+N_\rho}\le a_0
\]

for all sufficiently large \(\rho\).

\item The first crossing of the heterogeneous information curve satisfies

\begin{equation}\label{eq:padded-profile-crossing}
 \rho x_{\mathsf A_\rho^{\rm pad}}
 \longrightarrow
 c_{\rm pad}>\ell_0.
\end{equation}

In particular, its strong tasks eventually violate the explicit local
taskwise signal restriction
\(\max_t\rho_t x_{\mathsf A_\rho^{\rm pad}}\le\ell_0\).

\item The weak block is asymptotically decision-theoretically negligible,
and

\begin{equation}\label{eq:padded-risk-rate}
 \mathfrak R_{\rm at}(\mathsf A_\rho^{\rm pad})
 \asymp_{d,r,m}\rho^{-1/2}.
\end{equation}

Consequently,

\begin{equation}\label{eq:padded-profile-gap}
 \frac{\mathfrak R_{\rm at}(\mathsf A_\rho^{\rm pad})}
      {x_{\mathsf A_\rho^{\rm pad}}}
 \asymp_{d,r,m}\rho^{1/2}\longrightarrow\infty.
\end{equation}
\end{enumerate}

Without the taskwise signal condition, \(q/T\) can be arbitrarily small
while the ratio of minimax risk to the information-curve crossing diverges.
\end{proposition}

For example, taking \(m=2r+2\) gives \(c_{\rm pad}=r/2\), so the construction
applies to every prescribed threshold \(0<\ell_0<r/2\).

\section{Discussion}\label{sec:discussion}

We studied estimation of a shared subspace from Gaussian random-effects
regression tasks with known rank and signal strengths. A uniform
Hellinger comparison evaluates the local information coefficient at
\(\rho/(1+\rho x)\) for squared chordal separation \(x\). The resulting
information curve gives matching minimax risk bounds under an explicit
taskwise signal condition and yields four homogeneous high-signal
regimes. It also permits two designs with identical task counts, response
counts and pairwise KL divergences to have opposite minimax orderings at
different common repetition counts. This comparison concerns statistical
information at fixed observation counts; acquisition costs may differ
across signal strengths.

The taskwise condition is sufficient. Outside it, the curve continues to
describe pairwise Hellinger distances, but its first crossing can
underestimate estimation risk. For a fixed number of overdetermined
tasks, the expected trace of the regularized inverse latent-coefficient
Gram matrix gives the relevant risk comparison. The exact positive
high-signal limit when \(T<r\) measures the remaining uncertainty about
subspace directions not spanned by the task coefficients. Adding
arbitrarily many sufficiently weak tasks preserves the failure of the
first-crossing prediction. A characterization for general heterogeneous
designs would therefore need to account jointly for information at
nonzero separation and the lower tail of the latent Gram matrix.

Several limitations remain. The exact information formulas use Gaussian
designs and effects. The heterogeneous minimax constants allow bounded
task sizes and fixed rank, while the fixed-task comparison keeps
\((d,r,T,M)\) fixed and is uniform over signal magnitudes in its stated
range. Unknown signal strengths, anisotropic latent covariances and
growing rank require additional uniform testing and Gram-matrix bounds.
Constructing a computationally efficient procedure with the same risk
guarantees throughout the stated regimes is another question for further
study.

\begin{acks}[Acknowledgements]
Generative AI tools assisted with literature searches, mathematical derivations,
manuscript preparation and numerical code development.
\end{acks}

\begin{supplement}
Supplement A contains complete proofs and auxiliary calculations.
The ancillary files provide the code and numerical values for the
information-curve illustration in Section~\ref{sec:minimax-reversal}.
\end{supplement}

\bibliographystyle{spr-ims-number}
\bibliography{references}

\begin{thebibliography}{29}

\bibitem{Agterberg2026}
\begin{botherref}
\oauthor{\bsnm{Agterberg}, \binits{J.}}
(\byear{2026}).
Statistically and Computationally Optimal Estimation and Inference of Common
  Subspaces.
Preprint.
\url{https://arxiv.org/abs/2606.06483}
\end{botherref}
\endbibitem

\bibitem{AzizyanKrishnamurthySingh2018}
\begin{barticle}
\bauthor{\bsnm{Azizyan}, \binits{M.}},
\bauthor{\bsnm{Krishnamurthy}, \binits{A.}} and
\bauthor{\bsnm{Singh}, \binits{A.}}
(\byear{2018}).
\batitle{Extreme compressive sampling for covariance estimation}.
\bjtitle{IEEE Transactions on Information Theory}
\bvolume{64}
\bfpage{7613}--\blpage{7635}.
\end{barticle}
\endbibitem

\bibitem{BabyDasNagarajNetrapalli2023}
\begin{bchapter}
\bauthor{\bsnm{Baby}, \binits{D.}},
\bauthor{\bsnm{Das}, \binits{A.}},
\bauthor{\bsnm{Nagaraj}, \binits{D. M.}} and
\bauthor{\bsnm{Netrapalli}, \binits{P.}}
(\byear{2023}).
\bctitle{Near optimal heteroscedastic regression with symbiotic learning}.
In \bbtitle{Proceedings of the 36th Conference on Learning Theory}.
\bsertitle{Proceedings of Machine Learning Research}
\bseriesno{195}
\bfpage{3696}--\blpage{3757}.
\end{bchapter}
\endbibitem

\bibitem{BatteyMcCullagh2024}
\begin{barticle}
\bauthor{\bsnm{Battey}, \binits{H. S.}} and
\bauthor{\bsnm{McCullagh}, \binits{P.}}
(\byear{2024}).
\batitle{An Anomaly Arising in the Analysis of Processes with More Than One
  Source of Variability}.
\bjtitle{Biometrika}
\bvolume{111}
\bfpage{677}--\blpage{689}.
\end{barticle}
\endbibitem

\bibitem{BessonDobigeonTourneret2011}
\begin{barticle}
\bauthor{\bsnm{Besson}, \binits{O.}},
\bauthor{\bsnm{Dobigeon}, \binits{N.}} and
\bauthor{\bsnm{Tourneret}, \binits{J. Y.}}
(\byear{2011}).
\batitle{Minimum mean square distance estimation of a subspace}.
\bjtitle{IEEE Transactions on Signal Processing}
\bvolume{59}
\bfpage{5709}--\blpage{5720}.
\url{https://arxiv.org/abs/1101.3462}
\end{barticle}
\endbibitem

\bibitem{Birge2006}
\begin{barticle}
\bauthor{\bsnm{Birg{\'e}}, \binits{L.}}
(\byear{2006}).
\batitle{Model selection via testing: An alternative to (penalized) maximum
  likelihood estimators}.
\bjtitle{Annales de l'Institut Henri Poincar{\'e}, Probabilit{\'e}s et
  Statistiques}
\bvolume{42}
\bfpage{273}--\blpage{325}.
\end{barticle}
\endbibitem

\bibitem{Blackwell1953}
\begin{barticle}
\bauthor{\bsnm{Blackwell}, \binits{D.}}
(\byear{1953}).
\batitle{Equivalent comparisons of experiments}.
\bjtitle{The Annals of Mathematical Statistics}
\bvolume{24}
\bfpage{265}--\blpage{272}.
\end{barticle}
\endbibitem

\bibitem{BoursierKonobeevFlammarion2022}
\begin{bchapter}
\bauthor{\bsnm{Boursier}, \binits{E.}},
\bauthor{\bsnm{Konobeev}, \binits{M.}} and
\bauthor{\bsnm{Flammarion}, \binits{N.}}
(\byear{2022}).
\bctitle{Trace Norm Regularization for Multi-Task Learning with Scarce Data}.
In \bbtitle{Proceedings of the 35th Conference on Learning Theory}.
\bsertitle{Proceedings of Machine Learning Research}
\bseriesno{178}
\bfpage{1303}--\blpage{1327}.
\bpublisher{PMLR}.
\url{https://proceedings.mlr.press/v178/boursier22a.html}
\end{bchapter}
\endbibitem

\bibitem{CaiMaWu2013}
\begin{barticle}
\bauthor{\bsnm{Cai}, \binits{T. T.}},
\bauthor{\bsnm{Ma}, \binits{Z.}} and
\bauthor{\bsnm{Wu}, \binits{Y.}}
(\byear{2013}).
\batitle{Sparse {PCA}: Optimal rates and adaptive estimation}.
\bjtitle{The Annals of Statistics}
\bvolume{41}
\bfpage{3074}--\blpage{3110}.
\end{barticle}
\endbibitem

\bibitem{CaiZhang2015}
\begin{barticle}
\bauthor{\bsnm{Cai}, \binits{T. T.}} and
\bauthor{\bsnm{Zhang}, \binits{A.}}
(\byear{2015}).
\batitle{{ROP}: Matrix recovery via rank-one projections}.
\bjtitle{The Annals of Statistics}
\bvolume{43}
\bfpage{102}--\blpage{138}.
\end{barticle}
\endbibitem

\bibitem{DonohoLiu1991}
\begin{barticle}
\bauthor{\bsnm{Donoho}, \binits{D. L.}} and
\bauthor{\bsnm{Liu}, \binits{R. C.}}
(\byear{1991}).
\batitle{Geometrizing Rates of Convergence, {II}}.
\bjtitle{The Annals of Statistics}
\bvolume{19}
\bfpage{633}--\blpage{667}.
\end{barticle}
\endbibitem

\bibitem{DuchiFeldmanHuTalwar2022}
\begin{bchapter}
\bauthor{\bsnm{Duchi}, \binits{J. C.}},
\bauthor{\bsnm{Feldman}, \binits{V.}},
\bauthor{\bsnm{Hu}, \binits{L.}} and
\bauthor{\bsnm{Talwar}, \binits{K.}}
(\byear{2022}).
\bctitle{Subspace recovery from heterogeneous data with non-isotropic noise}.
In \bbtitle{Advances in Neural Information Processing Systems}
\bseriesno{35}
\bfpage{5854}--\blpage{5866}.
\end{bchapter}
\endbibitem

\bibitem{Edelman1991}
\begin{barticle}
\bauthor{\bsnm{Edelman}, \binits{A.}}
(\byear{1991}).
\batitle{The Distribution and Moments of the Smallest Eigenvalue of a Random
  Matrix of Wishart Type}.
\bjtitle{Linear Algebra and its Applications}
\bvolume{159}
\bfpage{55}--\blpage{80}.
\end{barticle}
\endbibitem

\bibitem{GoelDeGroot1979}
\begin{barticle}
\bauthor{\bsnm{Goel}, \binits{P. K.}} and
\bauthor{\bsnm{DeGroot}, \binits{M. H.}}
(\byear{1979}).
\batitle{Comparison of Experiments and Information Measures}.
\bjtitle{The Annals of Statistics}
\bvolume{7}
\bfpage{1066}--\blpage{1077}.
\end{barticle}
\endbibitem

\bibitem{Guntuboyina2011}
\begin{barticle}
\bauthor{\bsnm{Guntuboyina}, \binits{A.}}
(\byear{2011}).
\batitle{Lower bounds for the minimax risk using $f$-divergences, and
  applications}.
\bjtitle{IEEE Transactions on Information Theory}
\bvolume{57}
\bfpage{2386}--\blpage{2399}.
\end{barticle}
\endbibitem

\bibitem{HuangQiuCalderbank2016}
\begin{barticle}
\bauthor{\bsnm{Huang}, \binits{J.}},
\bauthor{\bsnm{Qiu}, \binits{Q.}} and
\bauthor{\bsnm{Calderbank}, \binits{R.}}
(\byear{2016}).
\batitle{The role of principal angles in subspace classification}.
\bjtitle{IEEE Transactions on Signal Processing}
\bvolume{64}
\bfpage{1933}--\blpage{1945}.
\end{barticle}
\endbibitem

\bibitem{JinBalasubramanianPaul2024}
\begin{botherref}
\oauthor{\bsnm{Jin}, \binits{Y.}},
\oauthor{\bsnm{Balasubramanian}, \binits{K.}} and
\oauthor{\bsnm{Paul}, \binits{D.}}
(\byear{2024}).
Meta-Learning with Generalized Ridge Regression: High-Dimensional Asymptotics,
  Optimality and Hyper-Covariance Estimation.
\textit{arXiv preprint arXiv:2403.19720}.
Accepted for publication in The Annals of Statistics.
\url{https://arxiv.org/abs/2403.19720}
\end{botherref}
\endbibitem

\bibitem{KaganShepp2005}
\begin{barticle}
\bauthor{\bsnm{Kagan}, \binits{A.}} and
\bauthor{\bsnm{Shepp}, \binits{L. A.}}
(\byear{2005}).
\batitle{A Sufficiency Paradox: An Insufficient Statistic Preserving the Fisher
  Information}.
\bjtitle{The American Statistician}
\bvolume{59}
\bfpage{54}--\blpage{56}.
\end{barticle}
\endbibitem

\bibitem{LinMartinYang2019}
\begin{barticle}
\bauthor{\bsnm{Lin}, \binits{Y.}},
\bauthor{\bsnm{Martin}, \binits{R.}} and
\bauthor{\bsnm{Yang}, \binits{M.}}
(\byear{2019}).
\batitle{On Optimal Designs for Nonregular Models}.
\bjtitle{The Annals of Statistics}
\bvolume{47}
\bfpage{3335}--\blpage{3359}.
\end{barticle}
\endbibitem

\bibitem{MaMa2026}
\begin{barticle}
\bauthor{\bsnm{Ma}, \binits{Z.}} and
\bauthor{\bsnm{Ma}, \binits{R.}}
(\byear{2026}).
\batitle{Optimal Estimation of Shared Singular Subspaces across Multiple Noisy
  Matrices}.
\bjtitle{IEEE Transactions on Information Theory}
\bvolume{72}
\bfpage{3277}--\blpage{3300}.
\end{barticle}
\endbibitem

\bibitem{Matsumoto2012}
\begin{barticle}
\bauthor{\bsnm{Matsumoto}, \binits{S.}}
(\byear{2012}).
\batitle{General Moments of the Inverse Real Wishart Distribution and
  Orthogonal Weingarten Functions}.
\bjtitle{Journal of Theoretical Probability}
\bvolume{25}
\bfpage{798}--\blpage{822}.
\end{barticle}
\endbibitem

\bibitem{MuPomattoStrackTamuz2021}
\begin{barticle}
\bauthor{\bsnm{Mu}, \binits{X.}},
\bauthor{\bsnm{Pomatto}, \binits{L.}},
\bauthor{\bsnm{Strack}, \binits{P.}} and
\bauthor{\bsnm{Tamuz}, \binits{O.}}
(\byear{2021}).
\batitle{From Blackwell Dominance in Large Samples to R{\'e}nyi Divergences and
  Back Again}.
\bjtitle{Econometrica}
\bvolume{89}
\bfpage{475}--\blpage{506}.
\end{barticle}
\endbibitem

\bibitem{NiuSuXuYang2025}
\begin{botherref}
\oauthor{\bsnm{Niu}, \binits{X.}},
\oauthor{\bsnm{Su}, \binits{L.}},
\oauthor{\bsnm{Xu}, \binits{J.}} and
\oauthor{\bsnm{Yang}, \binits{P.}}
(\byear{2024}).
Learning with shared representations: Statistical rates and efficient
  algorithms.
\textit{arXiv preprint arXiv:2409.04919}.
\end{botherref}
\endbibitem

\bibitem{Pollard2013}
\begin{bchapter}
\bauthor{\bsnm{Pollard}, \binits{D.}}
(\byear{2013}).
\bctitle{A Note on Insufficiency and the Preservation of Fisher Information}.
In \bbtitle{From Probability to Statistics and Back: High-Dimensional Models
  and Processes---A Festschrift in Honor of Jon A. Wellner}.
\bsertitle{IMS Collections}
\bseriesno{9}
\bfpage{266}--\blpage{275}.
\bpublisher{Institute of Mathematical Statistics}.
\end{bchapter}
\endbibitem

\bibitem{ReidWilliamson2011}
\begin{barticle}
\bauthor{\bsnm{Reid}, \binits{M. D.}} and
\bauthor{\bsnm{Williamson}, \binits{R. C.}}
(\byear{2011}).
\batitle{Information, divergence and risk for binary experiments}.
\bjtitle{Journal of Machine Learning Research}
\bvolume{12}
\bfpage{731}--\blpage{817}.
\url{https://jmlr.org/papers/v12/reid11a.html}
\end{barticle}
\endbibitem

\bibitem{Thekumparampil2021}
\begin{bchapter}
\bauthor{\bsnm{Thekumparampil}, \binits{K. K.}},
\bauthor{\bsnm{Jain}, \binits{P.}},
\bauthor{\bsnm{Netrapalli}, \binits{P.}} and
\bauthor{\bsnm{Oh}, \binits{S.}}
(\byear{2021}).
\bctitle{Statistically and computationally efficient linear meta-representation
  learning}.
In \bbtitle{Advances in Neural Information Processing Systems}
\bseriesno{34}
\bfpage{18487}--\blpage{18500}.
\end{bchapter}
\endbibitem

\bibitem{Tripuraneni2021}
\begin{bchapter}
\bauthor{\bsnm{Tripuraneni}, \binits{N.}},
\bauthor{\bsnm{Jin}, \binits{C.}} and
\bauthor{\bsnm{Jordan}, \binits{M. I.}}
(\byear{2021}).
\bctitle{Provable meta-learning of linear representations}.
In \bbtitle{Proceedings of the 38th International Conference on Machine
  Learning}.
\bsertitle{Proceedings of Machine Learning Research}
\bseriesno{139}
\bfpage{10434}--\blpage{10443}.
\end{bchapter}
\endbibitem

\bibitem{Tripuraneni2020}
\begin{bchapter}
\bauthor{\bsnm{Tripuraneni}, \binits{N.}},
\bauthor{\bsnm{Jordan}, \binits{M. I.}} and
\bauthor{\bsnm{Jin}, \binits{C.}}
(\byear{2020}).
\bctitle{On the theory of transfer learning: The importance of task diversity}.
In \bbtitle{Advances in Neural Information Processing Systems}
\bseriesno{33}
\bfpage{7852}--\blpage{7862}.
\end{bchapter}
\endbibitem

\bibitem{YangBarron1999}
\begin{barticle}
\bauthor{\bsnm{Yang}, \binits{Y.}} and
\bauthor{\bsnm{Barron}, \binits{A.}}
(\byear{1999}).
\batitle{Information-theoretic determination of minimax rates of convergence}.
\bjtitle{The Annals of Statistics}
\bvolume{27}
\bfpage{1564}--\blpage{1599}.
\end{barticle}
\endbibitem

\end{thebibliography}
\clearpage
\setcounter{page}{1}
\setcounter{section}{0}
\setcounter{equation}{0}
\setcounter{figure}{0}
\setcounter{table}{0}
\setcounter{addressref}{0}
\setcounter{emailref}{0}
\renewcommand{\thesection}{S\arabic{section}}
\renewcommand{\thesubsection}{\thesection.\arabic{subsection}}
\makeatletter
\global\authors@list{}
\global\keywords@list{}
\csundef{author@1@ead@marks}
\csundef{author@2@ead@marks}
\makeatother
\begin{frontmatter}
\pdfsubject{Statistics Theory preprint}
\pdftitle{Finite-Resolution Information in Gaussian Covariance Sketches}
\pdfauthor{Kaiyue Yang and Yunan Wu}
\title{Supplement to ``Finite-Resolution Information in Gaussian Covariance Sketches''}
\runtitle{Supplement: covariance sketches}
\begin{aug}
\author[supp-A]{\fnms{Kaiyue}~\snm{Yang}\ead[label=supp-e1]{yangky24@mails.tsinghua.edu.cn}}
\author[supp-B]{\fnms{Yunan}~\snm{Wu}\ead[label=supp-e2]{wuyunan@mail.tsinghua.edu.cn}}
\address[supp-A]{Qiuzhen College, Tsinghua University, Haidian District, Beijing 100084, P. R. China\printead[presep={,\ }]{supp-e1}}
\address[supp-B]{Yau Mathematical Sciences Center, Tsinghua University, Haidian District, Beijing 100084, P. R. China\printead[presep={,\ }]{supp-e2}}
\end{aug}
\begin{abstract}
Complete proofs and auxiliary calculations for the information comparisons,
minimax risk bounds, design comparison and fixed-task risk results.
\end{abstract}
\end{frontmatter}

\section*{Guide to the supplement}
The table gives the proof location for each result of the main paper.
Section~\ref{supp:minimax_tools} provides the auxiliary minimax lemmas.
\begin{center}
\begin{tabular}{@{}p{.72\textwidth}l@{}}
\toprule
Main-paper result & Proof location \\
\midrule
\Cref{thm:exact-KL} & \ref{supp:exact_kl} \\
\Cref{thm:I-asymptotics} & \ref{supp:wishart_information} \\
\Cref{lem:I-global} & \ref{supp:information_envelopes} \\
\Cref{thm:Hellinger} & \ref{supp:hellinger} \\
\Cref{thm:scalar-H} & \ref{supp:scalar_cusp} \\
\Cref{thm:heterogeneous-product-H} & \ref{supp:heterogeneous_product} \\
\Cref{thm:noniid-heterogeneous-minimax} & \ref{supp:noniid_minimax} \\
\Cref{rem:homogeneous-granularity,thm:minimax} & \ref{supp:minimax} \\
\Cref{cor:four-rates} & \ref{supp:four_rates} \\
\Cref{cor:replication-threshold} & \ref{supp:consistency_threshold} \\
\Cref{thm:minimax-architecture-reversal} & \ref{supp:design_reversal} \\
\Cref{thm:latent-frame-minimax,cor:task-rank-hard-edge} & \ref{supp:atomic_task_hard_edge} \\
\Cref{prop:granularity-converse,prop:padded-granularity-converse} & \ref{supp:atomic_task_hard_edge} \\
\bottomrule
\end{tabular}
\end{center}

\section{Exact KL divergence and the information coefficient}
\subsection{Proof of Theorem~\ref{thm:exact-KL}}
\label{supp:exact_kl}
\begin{proof}[Proof of \cref{thm:exact-KL}]
Set the noise scale to one.  Conditional on \(X\), the centered Gaussian
covariances are \(C_P(X)\) and \(C_Q(X)\), so
\begin{align}
 2\KL(\Pp_{P,\rho}\|\Pp_{Q,\rho})
 &=\E\left[\tr\{C_Q^{-1}C_P\}-m
 +\log\frac{\det C_Q}{\det C_P}\right].\label{eq:KL-gaussian}
\end{align}
Under the standard Gaussian design, \(C_P(X)\) and \(C_Q(X)\) have the same
distribution.  Hence
\[
 \E\log\frac{\det C_Q(X)}{\det C_P(X)}
 =\E\log\det C_Q(X)-\E\log\det C_P(X)=0.
\]
Also
\[
 \tr\{C_Q^{-1}C_P\}-m
 =\rho\tr\{C_Q^{-1}X(P-Q)X^\top\}.
\]
It remains to identify
\begin{equation}\label{eq:M-Q}
 M_Q=\E\{X^\top C_Q(X)^{-1}X\}.
\end{equation}

The distribution of \(X\) is invariant under right multiplication by an
orthogonal matrix, and the stabilizer of \(Q\) is \(O(r)\times O(d-r)\).
Consequently Schur's lemma, or a direct block-rotation argument, gives
\begin{equation}\label{eq:M-decomp}
 M_Q=\alpha Q+\beta(I_d-Q)
\end{equation}
for two scalars \(\alpha,\beta\).  Let \(U\) span \(Q\) and put \(Z=XU\).
For a unit vector \(v\perp\operatorname{col}(U)\), \(Xv\sim N_m(0,I_m)\) is
independent of \(Z\).  Thus
\begin{equation}\label{eq:beta}
 \beta=\E\{(Xv)^\top(I_m+\rho ZZ^\top)^{-1}Xv\}
 =\E\tr(I_m+\rho ZZ^\top)^{-1}=b_{m,r}(\rho).
\end{equation}
On the other hand,
\begin{align}
 r\alpha
 &=\E\tr\{Z^\top(I_m+\rho ZZ^\top)^{-1}Z\}\notag\\
 &=\frac1\rho\E\tr\left[I_m-(I_m+\rho ZZ^\top)^{-1}\right]
 =\frac{m-b_{m,r}(\rho)}\rho.\label{eq:alpha}
\end{align}
Using
\begin{align*}
 \tr\{(P-Q)Q\}&=\tr(PQ)-r=-\Delta^2(P,Q),\\
 \tr\{(P-Q)(I-Q)\}&=r-\tr(PQ)=\Delta^2(P,Q),
\end{align*}
we obtain from \eqref{eq:KL-gaussian}--\eqref{eq:M-decomp}
\begin{align*}
 \KL(\Pp_{P,\rho}\|\Pp_{Q,\rho})
 &=\frac\rho2(\beta-\alpha)\Delta^2(P,Q)\\
 &=\frac12\left\{\left(\rho+\frac1r\right)b_{m,r}(\rho)-\frac mr\right\}
 \Delta^2(P,Q).
\end{align*}
This is \eqref{eq:exact-KL}.  Interchanging \(P,Q\) gives the same expression.
Positivity follows because distinct parameters have distinct laws for
\(\rho>0\).  Finally, in an orthonormal tangent chart \(H\),
\(\Delta^2(P_H,P_0)=\|H\|_\F^2+o(\|H\|_\F^2)\).  Comparing the KL expansion with
\(\frac12H^\top JH\) proves \eqref{eq:fisher-matrix}.  \end{proof}

\subsection{Proof of Theorem~\ref{thm:I-asymptotics}}
\label{supp:wishart_information}
\begin{proof}[Proof of \cref{thm:I-asymptotics}]
Write \(W=ZZ^\top\).  The exact resolvent identity
\[
 (I_m+\rho W)^{-1}
 =I_m-\rho W+\rho^2W^2-\rho^3W^3(I_m+\rho W)^{-1}
\]
satisfies
\[
 0\le\E\tr\{\rho^3W^3(I_m+\rho W)^{-1}\}
 \le\rho^3\E\tr(W^3)=O_{m,r}(\rho^3).
\]
The Gaussian second and fourth moments give
\begin{align*}
 b_{m,r}(\rho)
 &=m-\rho\E\tr W+\rho^2\E\tr W^2+O_{m,r}(\rho^3),\\
 \E\tr W&=mr,\qquad
 \E\tr W^2=mr(m+r+1).
\end{align*}
Substitution into \eqref{eq:I-def-intro} gives
\begin{align*}
 \Ical_{m,r}(\rho)
 &=\left(\rho+\frac1r\right)
 \{m-mr\rho+mr(m+r+1)\rho^2+O_{m,r}(\rho^3)\}-\frac mr\\
 &=m(m+1)\rho^2+O_{m,r}(\rho^3).
\end{align*}

If \(m>r\), the positive eigenvalues \(\lambda_1,\ldots,\lambda_r\) of \(W\) satisfy, almost surely,
\begin{align*}
 0\le\tr(I_m+\rho W)^{-1}-(m-r)
 &=\sum_{j=1}^r(1+\rho\lambda_j)^{-1}\le r,\\
 \sum_{j=1}^r(1+\rho\lambda_j)^{-1}&\longrightarrow0.
\end{align*}
Dominated convergence gives
\[
 b_{m,r}(\rho)\longrightarrow m-r,
 \qquad \Ical_{m,r}(\rho)/\rho\longrightarrow m-r.
\]

For \(r\ge m\), write the first row of \(Z\) as \(z\), the remaining rows as
\(Y\in\R^{(m-1)\times r}\), and put \(\nu=r-m+1\).  A block inverse gives
\begin{align}
 \{(I_m+\rho ZZ^\top)^{-1}\}_{11}
 &=\left[1+\rho z(I_r+\rho Y^\top Y)^{-1}z^\top\right]^{-1}\notag\\
 &=\frac1{C_\rho+\rho V_\nu},                         \label{eq:row-schur}
\end{align}
where \(V_\nu\sim\chi^2_\nu\), and \(V_\nu\) is independent of
\[
 C_\rho=1+\sum_{j=1}^{m-1}
             \frac{\rho}{1+\rho\lambda_j}G_j^2.
\]
Here \(\lambda_1,\ldots,\lambda_{m-1}>0\) are the nonzero eigenvalues of
\(Y^\top Y\); conditional on \(Y\), the \(G_j\)'s and the Gaussian vector
whose squared norm is \(V_\nu\) are independent standard coordinates.  In
particular, \(C_\rho\ge1\), \(C_\rho/\rho\to0\) almost surely, and there are
fixed \(C_0<\infty,p_0>0\) such that
\begin{equation}\label{eq:C-small-event}
 \inf_{\rho\ge1}\Pr(C_\rho\le C_0)\ge p_0.
\end{equation}
Indeed,
\[
 C_\rho\le C_\infty
 :=1+\sum_{j=1}^{m-1}\lambda_j^{-1}G_j^2<\infty
 \quad\text{almost surely},
\]
with the empty-sum convention when \(m=1\); take a finite positive-probability
quantile of \(C_\infty\).  Row exchangeability yields
\begin{equation}\label{eq:b-row-schur}
 b_{m,r}(\rho)=m\E(C_\rho+\rho V_\nu)^{-1}.
\end{equation}

If \(r=m\), then \(\nu=1\).  Substituting \(v=(A/\rho)u\) gives
\[
 \E(A+\rho V_1)^{-1}
 =\frac1{\sqrt{2\pi A\rho}}
 \int_0^\infty\frac{u^{-1/2}e^{-Au/(2\rho)}}{1+u}\,du.
\]
Hence
\[
 \E(A+\rho V_1)^{-1}\le C(A\rho)^{-1/2},\qquad A\ge1,
\]
and, by integrating over \(0\le u\le1\), the lower bound
\(c_{C_0}\rho^{-1/2}\) uniformly for \(1\le A\le C_0\), \(\rho\ge1\).
Condition on \(C_\rho\) in \eqref{eq:b-row-schur} and use
\eqref{eq:C-small-event}:
\[
 mp_0c_{C_0}\rho^{-1/2}
 \le m\E(C_\rho+\rho V_1)^{-1}
 \le Cm\rho^{-1/2}.
\]
Therefore
\[
 b_{m,m}(\rho)\asymp_m\rho^{-1/2},
 \qquad \Ical_{m,m}(\rho)\asymp_m\rho^{1/2}.
\]

If \(r=m+1\), then \(V_2\) has density \(e^{-v/2}/2\).  Splitting the
integral at one gives
\[
 \E(A+\rho V_2)^{-1}
 \le\frac C\rho\left\{1+\log\left(1+\frac\rho A\right)\right\},
 \qquad A\ge1,
\]
For \(1\le A\le C_0\) and sufficiently large \(\rho\),
\[
 \E(A+\rho V_2)^{-1}
 \ge\frac{e^{-1/2}}{3\rho}\int_{2A/\rho}^1\frac{dv}{v}
 =\frac{e^{-1/2}}{3\rho}\log\frac{\rho}{2A}
 \ge c_{C_0}\frac{\log\rho}{\rho}.
\]
Conditioning on \(C_\rho\) and using \eqref{eq:C-small-event} gives
\[
 b_{m,m+1}(\rho)\asymp_m\frac{\log\rho}{\rho},
 \qquad \Ical_{m,m+1}(\rho)\asymp_m\log\rho.
\]

Finally suppose \(r\ge m+2\), so \(\nu>2\).  From
\eqref{eq:row-schur},
\[
 \rho\{(I_m+\rho ZZ^\top)^{-1}\}_{11}
 =\frac1{V_\nu+C_\rho/\rho}\longrightarrow V_\nu^{-1},
\]
Moreover,
\[
 0\le\frac1{V_\nu+C_\rho/\rho}\le V_\nu^{-1},
 \qquad
 \E V_\nu^{-1}
 =\frac{\Gamma(\nu/2-1)}{2\Gamma(\nu/2)}
 =\frac1{\nu-2}=\frac1{r-m-1}.
\]
Dominated convergence and row exchangeability yield
\[
 \rho b_{m,r}(\rho)\longrightarrow\frac{m}{r-m-1}.
\]
Substitution in \eqref{eq:I-def-intro} gives
\[
 \Ical_{m,r}(\rho)\longrightarrow
 \frac{m}{r-m-1}-\frac mr
 =\frac{m(m+1)}{r(r-m-1)},
\]
which proves \eqref{eq:I-limit} and completes the proof.
\end{proof}

\subsection{Proof of Lemma~\ref{lem:I-global}}
\label{supp:information_envelopes}
\begin{proof}[Proof of \cref{lem:I-global}]
Positivity follows from \cref{thm:exact-KL}, while continuity follows by
dominated convergence in the resolvent formula \eqref{eq:I-def-intro}.  The
endpoint results \eqref{eq:I-low}--\eqref{eq:I-limit} show that the ratio of
\(\Ical_{m,r}(s)\) to the corresponding expression in
\eqref{eq:I-global-envelopes} is bounded above and away from zero for all
sufficiently small and all sufficiently large \(s\).  Continuity and
positivity handle the intervening compact interval.
\end{proof}

\section{Hellinger distance at finite separation}
\subsection{Proof of Theorem~\ref{thm:Hellinger}}
\label{supp:hellinger}
\begin{prooflemma}[Midpoint form of Gaussian affinity]\label{lem:Gaussian-affinity}
Let \(\Sigma_0,\Sigma_1\) be positive definite and let
\(M=(\Sigma_0+\Sigma_1)/2\), \(D=(\Sigma_0-\Sigma_1)/2\), and
\(A=M^{-1/2}DM^{-1/2}\).  The affinity between
\(N(0,\Sigma_0)\) and \(N(0,\Sigma_1)\) is
\begin{equation}\label{eq:affinity-midpoint}
 \mathcal A(\Sigma_0,\Sigma_1)
 =\det(I-A^2)^{1/4}.
\end{equation}
Moreover, all eigenvalues of \(A\) lie in \((-1,1)\), and there are universal
constants \(c,C>0\) such that
\begin{equation}\label{eq:affinity-quadratic}
 c\{1\wedge\tr(A^2)\}
 \le1-\mathcal A(\Sigma_0,\Sigma_1)
 \le C\{1\wedge\tr(A^2)\}.
\end{equation}
\end{prooflemma}

\begin{proof}
The standard centered-Gaussian formula is
\[
 \mathcal A(\Sigma_0,\Sigma_1)
 =\frac{\det(\Sigma_0)^{1/4}\det(\Sigma_1)^{1/4}}
 {\det\{(\Sigma_0+\Sigma_1)/2\}^{1/2}}.
\]
Since \(\Sigma_0=M^{1/2}(I+A)M^{1/2}\) and
\(\Sigma_1=M^{1/2}(I-A)M^{1/2}\), determinants give
\eqref{eq:affinity-midpoint}.  Positive definiteness gives
\(I\pm A\succ0\), hence \(\|A\|_\op<1\).  If \(a_j\) are the eigenvalues of
\(A\), then
\[
 -\log\mathcal A=-\frac14\sum_j\log(1-a_j^2).
\]
If \(\sum_j a_j^2\le1/2\), then
\begin{gather*}
 \frac14\sum_j a_j^2\le-\log\mathcal A
 \le\frac12\sum_j a_j^2\le\frac14,\\
 1-\mathcal A\asymp-\log\mathcal A\asymp\sum_j a_j^2,
\end{gather*}
using \(1-e^{-u}\asymp u\) on \([0,1]\).  If \(\sum_j a_j^2>1/2\), then
\[
 1-e^{-1/8}\le1-\mathcal A\le1,
 \qquad \frac12\le1\wedge\sum_j a_j^2\le1.
\]
These bounds give \eqref{eq:affinity-quadratic}.
\end{proof}

For \(P,Q\in\Gcal_{r,d}\), set
\begin{align}
 M_X(P,Q)&=I_m+\frac\rho2X(P+Q)X^\top,\label{eq:MX}\\
 D_X(P,Q)&=\frac\rho2X(P-Q)X^\top,\label{eq:DX}\\
 A_X(P,Q)&=M_X(P,Q)^{-1/2}D_X(P,Q)M_X(P,Q)^{-1/2}.
 \label{eq:AX}
\end{align}

Because the design density is common to all parameters, conditional affinity
and Fubini give
\begin{equation}\label{eq:joint-affinity}
 1-h^2(\Pp_{P,\rho},\Pp_{Q,\rho})
 =\E_X\mathcal A\{C_P(X),C_Q(X)\}.
\end{equation}

\begin{prooflemma}[Two-sided congruence comparison]\label{lem:congruence-F}
Let \(H,K\succ0\) and let \(B=B^\top\).  The following one-sided
implications hold:
\begin{align*}
 H\succeq cK&\quad\Longrightarrow\quad
 \|H^{-1/2}BH^{-1/2}\|_\F^2
 \le c^{-2}\|K^{-1/2}BK^{-1/2}\|_\F^2,\\
 H\preceq CK&\quad\Longrightarrow\quad
 \|H^{-1/2}BH^{-1/2}\|_\F^2
 \ge C^{-2}\|K^{-1/2}BK^{-1/2}\|_\F^2.
\end{align*}
In particular, if \(cK\preceq H\preceq CK\), then
\[
 C^{-2}\|K^{-1/2}BK^{-1/2}\|_\F^2
 \le \|H^{-1/2}BH^{-1/2}\|_\F^2
 \le c^{-2}\|K^{-1/2}BK^{-1/2}\|_\F^2 .
\]
All assertions remain valid when \(B\) is indefinite.
\end{prooflemma}

\begin{proof}
Put \(B_K=K^{-1/2}BK^{-1/2}\).  Since
\[
 H^{-1/2}BH^{-1/2}
 =(H^{-1/2}K^{1/2})B_K(H^{-1/2}K^{1/2})^\top
\]
and, for \(H\succeq cK\), the Frobenius norm inequality gives
\[
 \|H^{-1/2}BH^{-1/2}\|_\F
 \le\|H^{-1/2}K^{1/2}\|_\op^2\|B_K\|_\F
 \le c^{-1}\|B_K\|_\F.
\]
Conversely,
\[
 B_K=(K^{-1/2}H^{1/2})(H^{-1/2}BH^{-1/2})
      (K^{-1/2}H^{1/2})^\top .
\]
For \(H\preceq CK\),
\[
 \|B_K\|_\F
 \le\|K^{-1/2}H^{1/2}\|_\op^2\|H^{-1/2}BH^{-1/2}\|_\F
 \le C\|H^{-1/2}BH^{-1/2}\|_\F.
\]
Squaring proves both bounds.
\end{proof}

\begin{prooflemma}[Perturbative Hellinger geometry]\label{lem:local-H}
Fix \(m,r\).  There are \(c_h,c,C>0\), depending only on \((m,r)\),
such that, for every \(d\ge2r\), \(\rho>0\), and
\(P,Q\in\Gcal_{r,d}\), if \(x=\Delta^2(P,Q)\) and \(\rho x\le c_h\), then
\begin{equation}\label{eq:perturbative-H}
 cx\Ical_{m,r}(\rho)
 \le h^2(\Pp_{P,\rho},\Pp_{Q,\rho})
 \le Cx\Ical_{m,r}(\rho).
\end{equation}
\end{prooflemma}

\begin{proof}
The symmetric CS decomposition gives orthonormal
\(E,F\in\R^{d\times r}\), with \(E^\top F=0\), and commuting nonnegative
matrices \(C,S\) such that
\[
 \begin{gathered}
 C^2+S^2=I_r,\qquad S\preceq C,\\
 P=(EC+FS)(EC+FS)^\top,\qquad
 Q=(EC-FS)(EC-FS)^\top.
 \end{gathered}
\]
This form follows algebraically from the spectral decomposition of
\(\bar P=(P+Q)/2\) and the polar decomposition of \(H=(P-Q)/2\) between its
paired spectral subspaces.  Indeed, these operators satisfy
\(\bar P^2+H^2=\bar P\) and \(\bar P H+H\bar P=H\); the partial isometry can
be extended because \(d\ge2r\).  Put \(W=CS\).  If \(Z=XE\) and \(G=XF\),
then \(Z,G\in\R^{m\times r}\) are independent standard Gaussian matrices and
\begin{align}
 M&=I_m+\rho(ZC^2Z^\top+GS^2G^\top),\label{eq:midpoint-M}\\
 D&=\rho(ZWG^\top+GWZ^\top).\label{eq:midpoint-D}
\end{align}
The projector trace identities give
\begin{equation}\label{eq:x-midpoint-local}
 x=4\|W\|_\F^2,
 \qquad \frac{x}{4}\le\tr S^2\le\frac{x}{2}.
\end{equation}

Set
\[
 \begin{gathered}
 M_0=I_m+\rho ZZ^\top,\qquad R=M_0^{-1},\\
 T_M=\|M^{-1/2}DM^{-1/2}\|_\F^2,\qquad
 T_0=\|R^{1/2}DR^{1/2}\|_\F^2.
 \end{gathered}
\]
For deterministic \(A\in\R^{r\times r}\), define
\[
 \mathcal Q(A)=\E\bigl\|R^{1/2}\rho
 (ZAG^\top+GA^\top Z^\top)R^{1/2}\bigr\|_\F^2.
\]
By the centered-Gaussian covariance Fisher formula, \(\mathcal Q(A)/2\) is
the Fisher quadratic form along the Grassmann tangent
\(EAF^\top+FA^\top E^\top\).  Its standard Grassmann squared norm is
\[
 \frac12\|EAF^\top+FA^\top E^\top\|_\F^2=\|A\|_\F^2,
\]
so \cref{thm:exact-KL} gives
\(\mathcal Q(A)=2\Ical_{m,r}(\rho)\|A\|_\F^2\).  Taking \(A=W\) and using
\eqref{eq:x-midpoint-local} yields
\begin{equation}\label{eq:T0-exact}
 \E_{Z,G}T_0=\frac{x}{2}\Ical_{m,r}(\rho).
\end{equation}

Since \(C^2\succeq I_r/2\),
\[
 M\succeq I_m+\frac\rho2ZZ^\top\succeq\frac12M_0.
\]
The upper half of \cref{lem:congruence-F} and \eqref{eq:T0-exact} give
\begin{equation}\label{eq:TM-upper-mean}
 \E T_M\le4\E T_0\le Cx\Ical_{m,r}(\rho).
\end{equation}

For the reverse comparison, let \(E_L=\{\|G\|_\F\le L\}\).  The event is
left- and right-orthogonally invariant, and hence
\[
 \E\{\1_{E_L}g_1g_1^\top\}=\alpha_LI_m,
 \qquad \alpha_L=m^{-1}\E\{\1_{E_L}\|g_1\|^2\}\uparrow1.
\]
Fix \(L=L_{m,r}\) such that \(\alpha_L\ge1/2\).  The same invariance argument,
now with \(\1_{E_L}\), and evaluation at \(e_1e_1^\top\) using the displayed
covariance give
\begin{equation}\label{eq:T0-truncated}
 \E(\1_{E_L}T_0)
 =\frac{\alpha_Lx}{2}\Ical_{m,r}(\rho)
 \ge\frac{x}{4}\Ical_{m,r}(\rho).
\end{equation}
On \(E_L\), \eqref{eq:x-midpoint-local} and \(M_0\succeq I_m\) imply
\[
 M\preceq M_0+\rho GS^2G^\top
 \preceq M_0+\rho L^2\tr(S^2)I_m
 \preceq(1+\rho L^2x/2)M_0.
\]
Choose \(c_h\) so that \(c_hL^2/2\le1\).  Then \(M\preceq2M_0\) on
\(E_L\), and the lower half of \cref{lem:congruence-F} gives
\begin{equation}\label{eq:TM-lower-congruence}
 T_M\ge\frac14T_0\qquad\text{on }E_L.
\end{equation}

Finally, on \(E_L\), put
\[
 B=M^{-1/2}\rho^{1/2}ZC,
 \qquad J=M^{-1/2}\rho^{1/2}GS.
\]
Then \(M^{-1/2}DM^{-1/2}=BJ^\top+JB^\top\).  Since
\(BB^\top\preceq I_m\) and \(M^{-1}\preceq I_m\),
\begin{align}
 T_M
 &\le4\|B\|_\op^2\|J\|_\F^2
 \le4\rho\tr(SG^\top M^{-1}GS)\notag\\
 &\le4\rho\|G\|_\F^2\tr S^2
 \le2\rho L^2x.                                      \label{eq:TM-small}
\end{align}
Decrease \(c_h\), if necessary, so that this is at most \(1/2\).
The midpoint Gaussian-affinity identity now gives, conditionally on \(X\),
\[
 1-\mathcal A\{C_P(X),C_Q(X)\}\asymp1\wedge T_M.
\]
Averaging over \(X\), \eqref{eq:TM-upper-mean} gives
\[
 h^2(\Pp_{P,\rho},\Pp_{Q,\rho})
 \le C\E T_M\le Cx\Ical_{m,r}(\rho).
\]
By \eqref{eq:TM-small}, \eqref{eq:TM-lower-congruence}, and
\eqref{eq:T0-truncated},
\[
 h^2(\Pp_{P,\rho},\Pp_{Q,\rho})
 \ge c\E\{\1_{E_L}T_M\}
 \ge\frac c4\E\{\1_{E_L}T_0\}
 \ge\frac c{16}x\Ical_{m,r}(\rho).
\]
This proves \eqref{eq:perturbative-H}.
\end{proof}

Let
\begin{equation}\label{eq:L-F-def}
 L_{m,r}(s)=\E\log\det(I_m+sZZ^\top),
\end{equation}
and, for \(0\le u<c_0\), define the scalar log-determinant envelope
\begin{align}
 \mathfrak F_{m,r,\rho}(u)
 &=m\log(1+\rho u)+L_{m,r}(\gamma_u)-L_{m,r}(\rho),
 \label{eq:F-envelope}\\
 \gamma_u&=\frac{\rho(1-u/r)}{1+\rho u}.
 \label{eq:gamma-u}
\end{align}

\begin{prooflemma}[Envelope derivative and comparison]\label{lem:F-comparison}
For \(0\le u<c_0\),
\begin{equation}\label{eq:F-envelope-derivative}
 \mathfrak F'_{m,r,\rho}(u)
 =\frac{\Ical_{m,r}(\gamma_u)}{1-u/r}.
\end{equation}
If \(m\le r\), then, uniformly in \(\rho>0\),
\begin{equation}\label{eq:F-envelope-bound}
 \mathfrak F_{m,r,\rho}(u)
 \le Cu\Ical_{m,r}\!\left(\frac{\rho}{1+\rho u}\right).
\end{equation}
If \(m>r\), the same bound holds whenever \(\rho u\le c_h\).
\end{prooflemma}

\begin{proof}
Differentiating \eqref{eq:F-envelope} and using
\(L'_{m,r}(s)=\{m-b_{m,r}(s)\}/s\) gives
\begin{align*}
 \mathfrak F'(u)
 &=\frac{m\rho}{1+\rho u}
   +(m-b_{m,r}(\gamma_u))\frac{\gamma_u'}{\gamma_u}\\
 &=\frac{m\gamma_u-(m-b_{m,r}(\gamma_u))(\gamma_u+1/r)}{1-u/r}
 =\frac{\Ical_{m,r}(\gamma_u)}{1-u/r},
\end{align*}
where \(\gamma_u'/\gamma_u=-(\gamma_u+1/r)/(1-u/r)\) and
\(\rho/(1+\rho u)=\gamma_u/(1-u/r)\).
Since \(\mathfrak F(0)=0\),
\begin{equation}\label{eq:F-integral}
 \mathfrak F(u)=\int_0^u
 \frac{\Ical_{m,r}(\gamma_s)}{1-s/r}\,ds.
\end{equation}

Put \(a=\rho^{-1}\) and \(\eta_u=(a+u)^{-1}\).  For \(0\le s\le u<c_0\),
\[
 \gamma_s=\frac{1-s/r}{a+s},\qquad (1-s/r)^{-1}\asympc1.
\]
If \(a\ge1/2\), or if \(m>r\) and \(u/a=\rho u\le c_h\le1\), then
\(a+s\asympc a+u\).  By \eqref{eq:I-global-envelopes} and
\eqref{eq:F-integral},
\[
 \mathfrak F(u)
 \lesssim\int_0^u\Ical_{m,r}(\eta_u)\,ds
 =u\Ical_{m,r}(\eta_u).
\]
This includes all stated cases with \(m>r\).

It remains that \(a<1/2\) and \(m\le r\).  Now all \(\gamma_s\) are in
the high-signal range, and \eqref{eq:I-global-envelopes} reduces the proof,
in the cases \(m=r\), \(r=m+1\), and \(r\ge m+2\), respectively, to
\begin{align*}
 \int_0^u(a+s)^{-1/2}\,ds
 &=\frac{2u}{\sqrt{a+u}+\sqrt a},\\
 \int_0^u\log\!\left(e+\frac1{a+s}\right)ds
 &\le u\log\!\left(e+\frac1{a+u}\right)+Cu,\\
 \int_0^u1\,ds&=u.
\end{align*}
For the middle inequality, use
\[
 \log\!\left(e+\frac1{a+s}\right)
 \le \log\!\left(e+\frac1{a+u}\right)
      +\log\frac{a+u}{a+s}
\]
and
\[
 \int_0^u\log\frac{a+u}{a+s}\,ds
 =u-a\log\left(1+\frac ua\right)\le u
 \le u\log\left(e+\frac1{a+u}\right).
\]
This proves \eqref{eq:F-envelope-bound}.
\end{proof}

\begin{proof}[Proof of \cref{thm:Hellinger}]
Use the midpoint representation \eqref{eq:midpoint-M}--\eqref{eq:midpoint-D}
and write \(v=\tr S^2\).  By \eqref{eq:x-midpoint-local},
\begin{equation}\label{eq:v-x-comparison}
 x/4\le v\le x/2.
\end{equation}

\emph{Lower bound.}  First suppose \(\rho v\le c_h/4\).  Then
\(\rho x\le c_h\), so \cref{lem:local-H} and
\eqref{eq:I-global-envelopes} give
\[
 h^2(\Pp_{P,\rho},\Pp_{Q,\rho})
 \gtrsim x\Ical_{m,r}(\rho)
 \asympc x\Ical_{m,r}\!\left(\frac\rho{1+\rho x}\right).
\]
If \(\rho v>c_h/4\), put \(\tau=c_h/(8v)<\rho\).  The Markov
kernel
\begin{equation}\label{eq:SNR-kernel}
 (X,y)\longmapsto
 \left(X,\sqrt{\tau/\rho}\,y+\sqrt{1-\tau/\rho}\,\xi\right),
 \qquad \xi\sim N_m(0,I_m),
\end{equation}
maps the signal-\(\rho\) experiment exactly to the signal-\(\tau\) experiment.
Since \(\tau x\le c_h/2\), data processing and \cref{lem:local-H} give
\[
 h^2(\Pp_{P,\rho},\Pp_{Q,\rho})
 \ge h^2(\Pp_{P,\tau},\Pp_{Q,\tau})
 \ge cx\Ical_{m,r}(\tau).
\]
Here \(x\asympc v\) and \(\rho^{-1}<4v/c_h\), so
\(\tau\asympc(\rho^{-1}+x)^{-1}\).  Fixed-factor stability in
\eqref{eq:I-global-envelopes} proves the lower bound.

\emph{Upper bound.}  Set
\(\ell_X=-\log\mathcal A\{C_P(X),C_Q(X)\}\).  By the midpoint formula,
\[
 \ell_X=\frac12\log\det M
 -\frac14\log\det C_P(X)-\frac14\log\det C_Q(X).
\]
Thus \(1-e^{-z}\le z\) and \eqref{eq:joint-affinity} yield
\begin{equation}\label{eq:H-upper-log}
 h^2(\Pp_{P,\rho},\Pp_{Q,\rho})
 \le\E\ell_X=\frac12\{\E\log\det M-L_{m,r}(\rho)\}.
\end{equation}
Conditional Jensen in the weak Gaussian block gives
\[
 \E_G\log\det M
 \le\log\det\{(1+\rho v)I_m+\rho ZC^2Z^\top\}.
\]
After factoring out \(1+\rho v\), take expectation over \(Z\) and apply
concavity and permutation invariance to the weights over the permutation group
\(\mathfrak S_r\):
\[
 \frac1{r!}\sum_{\pi\in\mathfrak S_r}
 (c_{\pi(1)}^2,\ldots,c_{\pi(r)}^2)
 =\frac{\tr C^2}{r}(1,\ldots,1)
 =\left(1-\frac vr\right)(1,\ldots,1).
\]
Thus
\begin{equation}\label{eq:symmetric-Jensen}
 \E\log\det M
 \le m\log(1+\rho v)+L_{m,r}(\gamma_v).
\end{equation}
Combining the last two displays gives \(h^2\le\mathfrak F_{m,r,\rho}(v)/2\).
Also, by \eqref{eq:v-x-comparison} and \eqref{eq:I-global-envelopes},
\[
 v\Ical_{m,r}\!\left(\frac\rho{1+\rho v}\right)
 \asympc\Psi_{m,r,\rho}(x).
\]
This proves the result for \(m\le r\) by \cref{lem:F-comparison}.  If
\(m>r\) and \(\rho v\le c_h/4\), then \(\rho x\le c_h\), and the upper half
of \cref{lem:local-H}, together with \eqref{eq:I-global-envelopes}, gives the
same bound.  It remains that \(m>r\) and \(\rho v>c_h/4\).  Put
\(\eta=\rho/(1+\rho v)\).  Since \(ZZ^\top\) has \(m-r\) zero eigenvalues,
\(\Ical_{m,r}(\eta)\ge(m-r)\eta-1\).  Taking \(c_0\) small enough makes
\(\eta\ge2/(m-r)\).  Moreover,
\(\rho^{-1}/v<4/c_h\), so \(v\eta\ge(1+4/c_h)^{-1}\).  Hence
\[
 v\Ical_{m,r}(\eta)
 \ge\tfrac12(m-r)v\eta\ge c_{m,r,c_h}>0.
\]
The trivial bound \(h^2\le1\) now completes the proof.
\end{proof}

\subsection{Proof of Corollary~\ref{thm:scalar-H}}
\label{supp:scalar_cusp}
\begin{proof}[Proof of \cref{thm:scalar-H}]
Put \(t=\rho^{-1}+x\).  By \cref{thm:Hellinger} and the \(m=r=1\) line of
\eqref{eq:I-global-envelopes},
\[
 h^2(\Pp_{P,\rho},\Pp_{Q,\rho})
 \asymp x\Ical_{1,1}(t^{-1})
 \asymp \frac{x}{\sqrt t\,(1+t)^{3/2}}.
\]
Since \(\rho\ge1\) and \(x\le c_0\),
\[
 1\le1+t\le2+c_0,
 \qquad
 \begin{cases}
 \rho^{-1}\le t\le2\rho^{-1},&x\le\rho^{-1},\\
 x<t<2x,&x>\rho^{-1}.
 \end{cases}
\]
Substitution gives \eqref{eq:scalar-cusp}.
\end{proof}

\section{Minimax risk}
\subsection{Proof of Theorem~\ref{thm:heterogeneous-product-H}}
\label{supp:heterogeneous_product}
\begin{proof}[Proof of \cref{thm:heterogeneous-product-H}]
Additivity of KL and \cref{thm:exact-KL}, applied task by task, give
\eqref{eq:heterogeneous-KL}.  Tensorization of affinity gives
\eqref{eq:heterogeneous-affinity}.

Put
\(u_t=h^2(\Pp^{(m_t)}_{P,\rho_t},\Pp^{(m_t)}_{Q,\rho_t})\).
The constants in \cref{thm:Hellinger} can be chosen uniformly over the
finite set \(m_t\in\{1,\ldots,M\}\), so
\begin{equation}\label{eq:ut-psi}
 c_1\psi_t(x)\le u_t\le C_1\psi_t(x)
\end{equation}
uniformly in \(t,T,\rho_t\).  Since
\[
 (1-e^{-1})\left(1\wedge\sum_tu_t\right)
 \le1-\exp\left(-\sum_tu_t\right)
 \le1-\prod_t(1-u_t)\le1\wedge\sum_tu_t,
\]
\eqref{eq:heterogeneous-affinity} and \eqref{eq:ut-psi} give
\(h^2\asymp_{M,r}1\wedge\Phi_{\Acal}(x)\), proving
\eqref{eq:heterogeneous-H}.

Finally,
\[
 D_{1/2}(\mathbf P_{P,\Acal}\|\mathbf P_{Q,\Acal})
 =-2\sum_{t=1}^T\log(1-u_t).
\]
Choose \(\delta_{M,r}\le(2C_1)^{-1}\).  If
\(\max_t\psi_t(x)\le\delta_{M,r}\), then \(0\le u_t\le1/2\), and
\[
 2c_1\Phi_{\Acal}(x)
 \le2\sum_tu_t
 \le-2\sum_t\log(1-u_t)
 \le4\sum_tu_t
 \le4C_1\Phi_{\Acal}(x).
\]
Here \(u\le-\log(1-u)\le2u\) on \([0,1/2]\), and the outer bounds use
\eqref{eq:ut-psi}.  This proves \eqref{eq:heterogeneous-renyi}.
\end{proof}

\subsection{Auxiliary minimax lemmas}
\label{supp:minimax_tools}
\paragraph{Shared minimax tools}
We collect the entropy, capacity, and testing arguments used by
\cref{thm:noniid-heterogeneous-minimax,thm:minimax}.  For the homogeneous
statements below, write \(a=q/T\), where \(q=r(d-r)\), and let
\(x_\star\) be the capped first crossing in \eqref{eq:xstar}.
The lower bounds use a local Grassmann prior and mutual information;
the estimators use robust tests and a log-residual criterion.
These arguments do not use either minimax conclusion.

\paragraph{Entropy, capacity, and the lower bound}

\begin{prooflemma}[Local Grassmann entropy]\label{lem:Grassmann-entropy}
Let \(q=r(d-r)\) and \(d\ge2r\).  There exist
\(\delta_r,c_r,C_r>0\), depending only on \(r\), such that, for every
chordal ball \(B(P_0,R)\) with \(0<R\le\delta_r\) and every
\(0<\epsilon<R/8\),
\begin{equation}\label{eq:local-entropy}
 \left(\frac{c_rR}{\epsilon}\right)^q
 \le \mathcal K\{\epsilon,B(P_0,R),\Delta\}
 \le \left(\frac{C_rR}{\epsilon}\right)^q,
 \qquad \mathcal K\in\{\mathcal M,\mathcal N\},
\end{equation}
where \(\mathcal M\) and \(\mathcal N\) are packing and covering numbers.
Moreover, the same chart-and-volume argument gives the global bound
\begin{equation}\label{eq:global-Grassmann-entropy}
 \mathcal N\{\epsilon,\Gcal_{r,d},\Delta\}
 \le(C_r/\epsilon)^q,
 \qquad0<\epsilon<\delta_r.
\end{equation}
\end{prooflemma}

\begin{proof}
By rotation it is enough to work at
\(P_0=\operatorname{diag}(I_r,0)\).  Every subspace in a sufficiently small
ball around \(P_0\) is the graph of a unique
\(H\in\R^{(d-r)\times r}\):
\[
 U_H=\binom{I_r}{H}(I_r+H^\top H)^{-1/2},
 \qquad P_H=U_HU_H^\top.
\]
On \(\|H\|_\op\le c\), direct substitution gives
\[
 \Delta^2(P_H,P_0)
 =\tr\{H^\top H(I_r+H^\top H)^{-1}\}\asymp_r\|H\|_\F^2.
\]
Moreover, \(H\mapsto P_H\) is Lipschitz there, and its inverse is
\(H=(P_H)_{21}(P_H)_{11}^{-1}\); the two factors and their first derivatives
are uniformly bounded.  Hence
\[
 c_r\|H-G\|_\F\le \Delta(P_H,P_G)
 \le C_r\|H-G\|_\F
\]
throughout a fixed smaller chart.  The standard Euclidean volume argument in
dimension \(q=(d-r)r\) now gives both local bounds in
\eqref{eq:local-entropy}: an \(\epsilon\)-separated set has disjoint
\(\epsilon/2\)-balls, while a maximal separated set covers the ball.

For the global bound, the Stiefel manifold is contained in the ball of
radius \(\sqrt r\) in \(\R^{dr}\).  Volume comparison gives a fixed-radius
net with at most \(C_r^{dr}\) points.  Since \(U\mapsto UU^\top\) is
Lipschitz, its image is a fixed-radius Grassmann net.  Applying the local
covering bound in each ball and using \(dr\le2q\),
\[
 \mathcal N\{\epsilon,\Gcal_{r,d},\Delta\}
 \le C_r^{dr}(C_r/\epsilon)^q
 \le C_r^{2q}(C_r/\epsilon)^q
 \le(C'_r/\epsilon)^q.
\]
This proves \eqref{eq:global-Grassmann-entropy}.
\end{proof}

The next lemma replaces comparison with the center of a packing, which is too
costly at the hard edge, by the capacity of a locally averaged prior.

\begin{prooflemma}[Local average capacity]\label{lem:local-capacity}
Fix \(m,r\).  For every \(P_0\in\Gcal_{r,d}\), \(d\ge2r\), and
\(0<R^2\le c_0\), there is a prior \(\pi_R\) on \(\Gcal_{r,d}\) such that
\begin{align}
 &cR^2\le\Delta^2(P,P_0)\le CR^2
   &&\text{for every }P\in\operatorname{supp}(\pi_R),
   \label{eq:prior-annulus}\\
 &\sup_{Q\in\Gcal_{r,d}}
   \pi_R\{P:\Delta(P,Q)\le cR\}\le e^{-cq}.
   \label{eq:prior-small-ball}
\end{align}
For one task drawn from the hierarchical experiment with \(P\sim\pi_R\),
\begin{equation}\label{eq:capacity-bound}
 I_{\pi_R}\{P;(X,y)\}
 \le C\Psi_{m,r,\rho}(R^2),
\end{equation}
provided either \(m\le r\), or \(m>r\) and
\(\rho R^2\le c_{\rm cap}\), where \(c_{\rm cap}>0\) depends only on
\((m,r)\).
\end{prooflemma}

\begin{proof}
Write \(P_0=U_0U_0^\top\), complete \(U_0\) by \(U_\perp\), and use the
tangent chart
\[
 U_H=(U_0+U_\perp H)(I_r+H^\top H)^{-1/2},\qquad P_H=U_HU_H^\top.
\]
Let
\(H_{kj}=R\xi_{kj}/\sqrt q\), where the \(q=(d-r)r\) signs are independent
Rademacher variables, and let \(P=P_H\).  For small fixed \(R\), the chart is
bi-Lipschitz and
\[
 \Delta^2(P_H,P_0)
 =\tr\{H^\top H(I_r+H^\top H)^{-1}\}\asympc R^2.
\]
If \(B(Q,cR)\) meets the support, fix \(P_{H'}\) in the intersection.
For any other \(P_H\) there, the triangle inequality and the inverse
Lipschitz bound give
\[
 \frac{4R^2}{q}\#\{(k,j):\xi_{kj}\ne\xi'_{kj}\}
 =\|H-H'\|_\F^2
 \le C\Delta^2(P_H,P_{H'})\le Cc^2R^2.
\]
Thus, for sufficiently small \(c\), the binomial entropy bound yields
\[
 \pi_R\{P:\Delta(P,Q)\le cR\}
 \le2^{-q}\sum_{j=0}^{\lfloor c'q\rfloor}\binom qj
 \le e^{-cq},
\]
which proves \eqref{eq:prior-small-ball}.

Put
\(u=\E_{\pi_R}\Delta^2(P,P_0)\asympc R^2\).
Signed row and column permutations leave the law of \(H\) invariant.  Hence
\begin{equation}\label{eq:mean-projection}
 \overline P:=\E_{\pi_R}P
 =\left(1-\frac ur\right)P_0
  +\frac{u}{d-r}(I_d-P_0).
\end{equation}
Conditional on \(X\), compare the
mixture distribution of \(y\) with the centered Gaussian having covariance
\(\overline C_X=I_m+\rho X\overline PX^\top\).  The variational identity for
mutual information and the Gaussian KL formula give
\begin{align}
 I_{\pi_R}(P;y\mid X=x)
 &\le \E_{\pi_R}\KL\{N(0,C_P(X))\|N(0,\overline C_X)\}\notag\\
 &=\frac12\left[\log\det\overline C_X
       -\E_{\pi_R}\log\det C_P(X)\right].
 \label{eq:MI-reference}
\end{align}
The trace term vanishes:
\[
 \E_{\pi_R}\tr\{\overline C_X^{-1}C_P(X)\}-m
 =\tr\{\overline C_X^{-1}\overline C_X\}-m=0.
\]

Write \(Z=XU_0\) and \(W=XU_\perp\).  They are independent standard Gaussian
blocks.  Rotational invariance makes
\[
 \E_{\pi_R,X}\log\det C_P(X)=L_{m,r}(\rho).
\]
On the other hand, \eqref{eq:mean-projection}, conditional Jensen's inequality over \(W\),
and \(\E_W\{uWW^\top/(d-r)\}=uI_m\) give
\[
 \E_X\log\det\overline C_X
 \le m\log(1+\rho u)+L_{m,r}\!\left(
       \frac{\rho(1-u/r)}{1+\rho u}\right).
\]
Thus averaging \eqref{eq:MI-reference} over \(X\) yields
\begin{equation}\label{eq:capacity-F}
 I_{\pi_R}\{P;(X,y)\}\le\frac12\mathfrak F_{m,r,\rho}(u).
\end{equation}
Since \(u\asympc R^2\), choose \(c_{\rm cap}\) small enough that
\(\rho u\le c_h\) when \(m>r\) and \(\rho R^2\le c_{\rm cap}\).
Then \cref{lem:F-comparison} and fixed-factor stability complete
\eqref{eq:capacity-bound}.
\end{proof}

We also use the small-ball form of generalized Fano: if \(\Theta\sim\pi\),
the data have law \(P_\Theta\), and
\(s_\pi(\epsilon)=\sup_a\pi\{\theta:L(\theta,a)<\epsilon\}<1\), then every
estimator satisfies
\begin{equation}\label{eq:small-ball-Fano}
 \Pr\{L(\Theta,\widehat a)\ge\epsilon\}
 \ge1-\frac{I(\Theta;D)+\log2}{\log\{1/s_\pi(\epsilon)\}}.
\end{equation}
This follows by data processing followed by the usual entropy proof of Fano's
inequality.  For completeness, let \(E=\{L(\Theta,\widehat a)<\epsilon\}\)
and compare the joint law of \((\Theta,D)\) with the product of its marginals.
Under the product law,
\[
 \Pr_{\pi\otimes P_D}(E)
 =\E_D\pi\{\theta:L(\theta,\widehat a(D))<\epsilon\}
 \le s_\pi(\epsilon).
\]
Data processing through the indicator of \(E\) gives
\[
 I(\Theta;D)
 \ge \operatorname{kl}\!\left\{\Pr(E)\middle\|
          \Pr_{\pi\otimes P_D}(E)\right\}
 \ge \Pr(E)\log\{1/s_\pi(\epsilon)\}-\log2.
\]
Solving for \(\Pr(E)\) proves \eqref{eq:small-ball-Fano}.

The following rescaling bounds for \(\Psi\) determine the prior radius
and control the sum of testing errors over distance shells.

\begin{prooflemma}[Scale calculus for the testing modulus]\label{lem:Psi-calculus}
Put \(b=\rho^{-1}\), \(L(u)=\log(e+u^{-1})\), and abbreviate
\(\Psi(x)=\Psi_{m,r,\rho}(x)\).  Uniformly for \(0<x\le c_0\),
\begin{equation}\label{eq:Psi-four-proxies}
 \Psi(x)\asympc
 \begin{cases}
 \displaystyle \frac{x}{(b+x)(1+b+x)},&m>r,\\[5pt]
 \displaystyle \frac{x}{\sqrt{b+x}(1+b+x)^{3/2}},&m=r,\\[5pt]
 \displaystyle \frac{xL(b+x)}{(1+b+x)^2},&r=m+1,\\[5pt]
 \displaystyle \frac{x}{(1+b+x)^2},&r\ge m+2.
 \end{cases}
\end{equation}
Consequently, for every \(0<\eta\le1\),
\begin{align}
 c\eta\Psi(x)&\le \Psi(\eta x)\le C\eta^{1/2}\Psi(x),
 &&m\le r,\label{eq:Psi-any-eta-critical}\\
 \Psi(\eta x)&\asympc \eta\Psi(x),
 &&0<\rho\le1,\label{eq:Psi-any-eta-weak}\\
 \Psi(\eta x)&\asymp_{m,r,\kappa}\eta\Psi(x),
 &&m>r,\quad \rho x\le\kappa.\label{eq:Psi-any-eta-over}
\end{align}
The constants are uniform in \(x,\rho,\eta\).  In particular, if
\(x\le y\le c_0\),
\begin{equation}\label{eq:Psi-growth}
 \frac{\Psi(y)}{\Psi(x)}\ge
 \begin{cases}
 c(y/x)^{1/2},&m\le r,\\
 c(y/x),&\rho\le1,
 \end{cases}
\end{equation}
and, for each fixed \(K\ge1\) and \(Kx\le c_0\),
\begin{equation}\label{eq:Psi-fixed-dilation}
 C_K^{-1}\Psi(x)\le\Psi(Kx)\le C_K\Psi(x).
\end{equation}
\end{prooflemma}

\begin{proof}
Substitution of \(s=(b+x)^{-1}\) in \cref{lem:I-global} gives
\eqref{eq:Psi-four-proxies}.  In the square-root case, the ratio of the
corresponding proxies at \(\eta x\) and \(x\) is
\[
 \eta\left(\frac{b+x}{b+\eta x}\right)^{1/2}
 \left(\frac{1+b+x}{1+b+\eta x}\right)^{3/2}
 \in[c\eta,C\eta^{1/2}].
\]
In the logarithmic case, monotonicity of \(L\) and
\(b+\eta x\ge\eta(b+x)\) give
\[
 1\le\frac{L(b+\eta x)}{L(b+x)}
 \le1+\frac{\log(1/\eta)}{L(b+x)}
 \le1+\log(1/\eta)\le C\eta^{-1/2}.
\]
The remaining factor \((1+b+x)/(1+b+\eta x)\) is between \(1\) and
\(1+c_0\), while the bounded-information case is linear in \(\eta\) up to
the same fixed factor.  This proves \eqref{eq:Psi-any-eta-critical}.  If
\(\rho\le1\), then \(\rho/(1+\rho x)\asympc\rho\le1\), and
\cref{lem:I-global} gives \(\Psi(x)\asympc\rho^2x\), proving
\eqref{eq:Psi-any-eta-weak}.  The first line of
\eqref{eq:Psi-four-proxies} proves \eqref{eq:Psi-any-eta-over} when
\(\rho x\le\kappa\).  Applying these contraction bounds with
\(\eta=x/y\) proves \eqref{eq:Psi-growth}.  Finally, direct ratios in
\eqref{eq:Psi-four-proxies} prove \eqref{eq:Psi-fixed-dilation}; for the only
nonalgebraic factor use
\(L(b+Kx)\ge L\{K(b+x)\}\ge L(b+x)/(1+\log K)\).
\end{proof}

\begin{prooflemma}[Fixed-point regularity, including the cap]
\label{lem:Psi-regularity}
Fix \(m,r\).  For every \(\varepsilon\in(0,1)\), there are
\(\eta=\eta(m,r,\varepsilon)\in(0,1)\) and \(a_0>0\) such that, whenever
\(a\le a_0\),
\begin{equation}\label{eq:Psi-shrink}
 \Psi_{m,r,\rho}(\eta x_\star)\le\varepsilon a.
\end{equation}
If \(m>r\), the constants can also be chosen so that
\(\rho\eta x_\star\le\varepsilon\).
\end{prooflemma}

\begin{proof}
Write \(\Psi=\Psi_{m,r,\rho}\).  For every fixed \(\kappa>0\), sufficiently
small \(a_0\) forces
\begin{equation}\label{eq:overrep-fixedpoint-local}
 m>r\quad\Longrightarrow\quad \rho x_\star\le\kappa.
\end{equation}
Otherwise \(\kappa/\rho<x_\star\le c_0\).  The first-crossing definition
(including the cap) and the first line of \eqref{eq:Psi-four-proxies} imply
\[
 0<c_{m,r,\kappa,c_0}
 \le\Psi(\kappa/\rho)<a\le a_0,
\]
a contradiction for \(a_0<c_{m,r,\kappa,c_0}\).

Continuity and the cap convention give
\[
 \Psi(x_\star)=a\quad(x_\star<c_0),\qquad
 \Psi(x_\star)\le a\quad(x_\star=c_0).
\]
By \eqref{eq:Psi-any-eta-critical}--\eqref{eq:Psi-any-eta-over}, using
\eqref{eq:overrep-fixedpoint-local} in the last case,
\[
 \Psi(\eta x_\star)\le
 \begin{cases}
 C\eta^{1/2}a,&m\le r,\\
 C\eta a,&\rho\le1,\\
 C_\kappa\eta a,&m>r,\ \rho x_\star\le\kappa.
 \end{cases}
\]
Choose \(\eta\) so that each applicable bound is at most \(\varepsilon a\).
For \(m>r\), taking \(\kappa=1\) and \(\eta\le\varepsilon\) also gives
\(\rho\eta x_\star\le\eta\le\varepsilon\).
\end{proof}

\paragraph{Pairwise testing when \(m\le r\) or \(\rho\le1\)}

Robust tests allow the true distribution to differ from the nearest net
point.  We bound their errors on each distance shell using local Hellinger
bounds nearby and fixed-radius separation farther away.  The resulting
estimator also has a ball-restricted version for local refinement.

\begin{prooflemma}[Coarse Hellinger separation]\label{lem:global-H-separation}
Fix \(m,r\) and a constant \(u_0>0\).  There is \(c>0\) such that, for all
\(d\ge2r\), \(\rho>0\), and \(P,Q\in\Gcal_{r,d}\) satisfying
\(\Delta^2(P,Q)\ge u_0\),
\begin{equation}\label{eq:global-H-separation}
 h^2(\Pp_{P,\rho},\Pp_{Q,\rho})\ge c(\rho^2\wedge1).
\end{equation}
In either regime \(m\le r\), or \(m>r\) and \(\rho\le1\), the right side is
within fixed factors of \(\Psi_{m,r,\rho}(u_0)\).
\end{prooflemma}

\begin{proof}
The joint affinity depends on \(P,Q\) only through their \(r\) principal
angles.  The midpoint formula in \cref{lem:Gaussian-affinity}, expanded at
\(\rho=0\), gives uniformly over this compact angle set
\[
 h^2(\Pp_{P,\rho},\Pp_{Q,\rho})
 =\frac{m(m+1)}8\rho^2\Delta^2(P,Q)+O_{m,r}(\rho^3).
\]
Indeed, the determinant remainder is bounded by a cubic Gaussian polynomial,
and only the at-most-\(2r\)-dimensional block on
\(\operatorname{span}(P,Q)\) occurs, so Gaussian moment domination makes the
remainder uniform in \(d\).  The quadratic coefficient follows from
\[
 \E\tr\bigl[\{X(P-Q)X^\top\}^2\bigr]
 =2m(m+1)\Delta^2(P,Q).
\]
Hence the claim holds for \(0<\rho\le\rho_0\), with \(\rho_0\) small.  At
\(\rho_0\), continuity and compactness give a positive minimum over angle
vectors with \(\Delta^2\ge u_0\), because affinity one occurs only at equal
subspaces.  For \(\rho\ge\rho_0\), Blackwell degradation
\eqref{eq:SNR-kernel} transfers this minimum.  Finally,
\eqref{eq:I-global-envelopes} identifies \(\rho^2\wedge1\) with
\(\Psi_{m,r,\rho}(u_0)\) in the stated regimes.
\end{proof}

\begin{prooflemma}[Deterministic bound for pairwise selection]\label{lem:defeat-radius}
Let \(\Theta\) be a finite subset of a metric space \((\mathcal X,d)\),
equipped with binary comparisons whose ties are broken deterministically, and put
\[
 D(Q)=\sup\{d(Q,Q'):Q'\text{ is selected over }Q\},\qquad\sup\varnothing=0.
\]
Let \(P\in\mathcal X\), and let \(\widehat Q\) minimize \(D\).  If
\(d(P,Q_0)\le u\le v\) and no \(Q\) with \(d(P,Q)>v\) is selected over \(Q_0\), then
\(d(P,\widehat Q)\le3v\).
\end{prooflemma}

\begin{proof}
The hypothesis and the triangle inequality give
\[
 D(\widehat Q)\le D(Q_0)\le u+v\le2v.
\]
If \(d(P,\widehat Q)>3v\), then
\[
 d(Q_0,\widehat Q)\ge d(P,\widehat Q)-d(P,Q_0)>2v.
\]
Selecting \(\widehat Q\) over \(Q_0\) contradicts the hypothesis;
selecting \(Q_0\) over \(\widehat Q\) gives
\(D(\widehat Q)\ge d(Q_0,\widehat Q)>2v\), also a contradiction.
\end{proof}

\begin{prooflemma}[A robust Hellinger test]\label{lem:robust-H-test}
Let \(P,Q\) be dominated probability laws and write
\(H=h(P,Q)>0\).  There are universal constants \(\eta_{\rm H},c>0\) and a test
\(\phi_{P,Q}\) based on \(T\) iid observations such that
\begin{align*}
 \sup_{R:h(R,P)\le\eta_{\rm H} H}R^T(\phi_{P,Q}=Q)
 &\le e^{-cTH^2},\\
 \sup_{R:h(R,Q)\le\eta_{\rm H} H}R^T(\phi_{P,Q}=P)
 &\le e^{-cTH^2}.
\end{align*}
\end{prooflemma}

\begin{proof}
Let \(p,q\) be densities and put
\[
 t=\frac{\sqrt q-\sqrt p}{\sqrt q+\sqrt p}.
\]
Set \(t=0\) where the denominator vanishes, and choose \(Q\) when the
sample average of \(t\) exceeds \((Pt+Qt)/2\).  Since
\[
 Qt-Pt=\int(\sqrt q-\sqrt p)^2=2H^2,
\]
the threshold is \(H^2\) above \(Pt\) and \(H^2\) below \(Qt\).

Suppose \(h(R,P)=u\le\eta_{\rm H} H\), and let \(r\) be a density of \(R\).
Cauchy--Schwarz and \(|t|\le1\) give
\begin{align*}
 |Rt-Pt|
 &\le \|\sqrt r-\sqrt p\|_2
       \|t(\sqrt r+\sqrt p)\|_2\\
 &\le \sqrt2u\{\sqrt2u+2\sqrt2H\}
 \le (2\eta_{\rm H}^2+4\eta_{\rm H})H^2.
\end{align*}
Here
\(\|\sqrt p\,t\|_2^2\le
\int(\sqrt q-\sqrt p)^2=2H^2\).
Choose \(\eta_{\rm H}\) so that the last display is at most \(H^2/2\).
The same calculation also gives
\[
 \operatorname{Var}_R(t)\le Rt^2
 \le 2(H+u)^2\le C H^2.
\]
Since \(|t-Rt|\le2\), bounded Bernstein gives
\[
 R^T(\phi_{P,Q}=Q)
 \le\exp\left\{-\frac{T(H^2/2)^2}{CH^2+CH^2}\right\}
 \le e^{-cTH^2}.
\]
Interchanging \(P\) and \(Q\) proves the second bound.
\end{proof}

\begin{prooflemma}[Robust testing estimator]\label{lem:robust-T}
Fix \(m,r\).  There are constants \(a_0,c,C>0\), depending only on
\((m,r)\), with the following property.  Suppose either \(m\le r\), or
\(m>r\) and \(0<\rho\le1\).  If
\(d\ge2r\) and \(a=q/T\le a_0\), there is an estimator
\(\widehat P_{\rm T}\) satisfying
\begin{equation}\label{eq:robust-T-risk}
 \sup_{P\in\Gcal_{r,d}}\E_{P,\rho}\Delta^2(\widehat P_{\rm T},P)
 \le Cx_\star.
\end{equation}
Independently of the preceding regime restriction, suppose \(d\ge2r\), the
parameter is known to lie in a chordal ball \(\mathcal B\) of squared radius
\(B^2\), and, for every \(Q,Q'\in\mathcal B\),
\(h^2(\Pp_{Q,\rho},\Pp_{Q',\rho})\asympc
\Ical_{m,r}(\rho)\Delta^2(Q,Q')\), with constants uniform on the ball.  A
ball-restricted estimator has risk at
most
\begin{equation}\label{eq:robust-T-ball-risk}
 C\left\{\frac{q}{T\Ical_{m,r}(\rho)}\wedge B^2\right\}.
\end{equation}
\end{prooflemma}

\begin{proof}
\emph{Global estimator and nearby shells.}
Write \(h(P,Q)=h(\Pp_{P,\rho},\Pp_{Q,\rho})\).  Fix a small
\(\bar x<c_0\).  If \(x_\star\ge\bar x\), any fixed projection has risk at
most \(r\le(r/\bar x)x_\star\).  Otherwise the fixed point is uncapped and
\(\Psi(x_\star)=a\), where \(\Psi=\Psi_{m,r,\rho}\).  Set
\(\epsilon^2=\eta x_\star\), take a maximal \(\epsilon\)-separated net
\(\Ncal_\epsilon\), and robustly test every pair as in
\cref{lem:robust-H-test}.  Define
\[
 D(Q)=\sup\{\Delta(Q,Q'):Q'\in\Ncal_\epsilon
       \text{ is selected over }Q\},\qquad \sup\varnothing=0,
\]
and let \(\widehat P_{\rm T}\) minimize \(D\).

Fix the truth \(P\), and choose \(Q_0\in\Ncal_\epsilon\) with
\(\Delta(P,Q_0)\le\epsilon\).  For \(y_j=KM^jx_\star\), let
\[
 \mathcal A_j=\{Q\in\Ncal_\epsilon:
 y_j\le\Delta^2(P,Q)<My_j\}.
\]
For every local shell \(CMy_j\le c_0\),
\cref{thm:Hellinger,lem:Psi-calculus} and the triangle inequality give
\begin{align}
 h^2(Q_0,Q)&\ge c\Psi(y_j),                                      \notag\\
 \frac{h^2(P,Q_0)}{h^2(Q_0,Q)}
 &\le
 \begin{cases}
 C\{\eta/(KM^j)\}^{1/2},&m\le r,\\
 C\eta/(KM^j),&\rho\le1,
 \end{cases}                                                   \label{eq:truth-in-test-ball}\\
 \log|\mathcal A_j|
 &\le Cq\{1+\log(K/\eta)+j\log M\}.                           \notag
\end{align}
The last line follows from \eqref{eq:local-entropy}:
\[
 \log|\mathcal A_j|
 \le q\log\!\left(\frac{C\sqrt{My_j}}{\epsilon}\right)
 =q\log\!\left(C\sqrt{\frac{KM^{j+1}}{\eta}}\right).
\]
Choose \(\eta\) small and \(K\) large so that
\(h(P,Q_0)\le\eta_{\rm H}h(Q_0,Q)\).
Then \cref{lem:robust-H-test} bounds each comparison error by
\(e^{-cT\Psi(y_j)}\).

Put \(\alpha=1\) if \(\rho\le1\), and \(\alpha=1/2\) otherwise; in the
latter branch the lemma's hypothesis forces \(m\le r\).  By
\eqref{eq:Psi-growth},
\[
 T\Psi(y_j)=\frac q a\Psi(y_j)
 \ge cq(KM^j)^\alpha.
\]
Taking \(M\) large, the test bound and a union bound therefore give
\begin{equation}\label{eq:local-shell-union}
 \Pp_{P,\rho}^T\{\text{some }Q\in\mathcal A_j
                     \text{ is selected over }Q_0\}
 \le\exp\{-cq(KM^j)^\alpha\}.
\end{equation}

\emph{Far alternatives.}
The remaining shells begin at a fixed squared radius \(u_0>0\).  For
sufficiently small \(\bar x,\eta,a_0\),
\cref{lem:global-H-separation} gives
\[
 h^2(Q_0,Q)\ge c(\rho^2\wedge1),
 \qquad h(P,Q_0)\le\eta_{\rm H}h(Q_0,Q).
\]
Indeed, bound \(h^2(P,Q_0)\) by \(C\rho^2\epsilon^2\) when \(\rho\le1\)
and by \(C\eta^{1/2}a\) otherwise.  The proxies also give
\[
 \frac{\rho^2\wedge1}{a}\ge
 \begin{cases}
  c x_\star^{-1},&\rho\le1,\\
  c x_\star^{-1/2},&\rho>1\quad(m\le r).
 \end{cases}
\]
The two lines use \(a\asympc\rho^2x_\star\) and
\(a\le C\sqrt{x_\star}\), respectively.  Decreasing \(\bar x\) gives
\[
 cT(\rho^2\wedge1)\ge c'q x_\star^{-\alpha}
 \ge2Cq\log(C/\epsilon)\ge2\log|\Ncal_\epsilon|.
\]
A global union bound yields
\begin{equation}\label{eq:far-shell-union}
 \Pp_{P,\rho}^T\{\text{some far }Q\text{ is selected over }Q_0\}
 \le\exp\{-cT(\rho^2\wedge1)\}.
\end{equation}

\emph{Tail integration.}
By \cref{lem:defeat-radius}, no selection over \(Q_0\) of a point beyond radius
\(\sqrt{y_j}\) implies
\(\Delta^2(P,\widehat P_{\rm T})\le9y_j\).  Summing the resulting tail
bound at the geometric radii gives
\begin{align*}
 \E_{P,\rho}\Delta^2(P,\widehat P_{\rm T})
 &\le CKx_\star
 +C\sum_{j\ge0}KM^{j+1}x_\star
       e^{-cq(KM^j)^\alpha}
 +Cr e^{-cq x_\star^{-\alpha}}\\
 &\le Cx_\star.
\end{align*}
The last inequality uses \(q\ge1\) and fixed \(K,M\).  This proves
\eqref{eq:robust-T-risk}.

\emph{Ball-restricted estimator.}
For the ball version, put \(u=q/\{T\Ical_{m,r}(\rho)\}\).
Choose large fixed \(C_0,K\) and small \(c<(KC_0^2)^{-1}\).  If
\(u\ge cB^2\), the center has the asserted risk.  Otherwise take a maximal
\(\epsilon\)-net of \(\mathcal B\), where \(\epsilon^2=Ku\), and use the
same pairwise comparisons.  For the closest point \(Q_0\) and shells
\[
 \mathcal A_j=\{Q:C_02^j\epsilon\le\Delta(P,Q)
                    <C_02^{j+1}\epsilon\},
\]
metric equivalence gives \(h(P,Q_0)\le h(Q_0,Q)/4\).  Each test error is at
most
\[
 \exp\{-cT\Ical_{m,r}(\rho)(C_02^j\epsilon)^2\}
 \le \exp(-cKq4^j),
\]
whereas local entropy (and the global bound after leaving the local chart)
gives \(\log|\mathcal A_j|\le Cq(j+1)\).  A union bound,
\cref{lem:defeat-radius}, and geometric tail summation give risk
\(C\epsilon^2=Cu\).  The center branch gives \(CB^2\), proving
\eqref{eq:robust-T-ball-risk}.
\end{proof}

\paragraph{Localization and testing for \(m>r\) at high signal}

Now suppose \(k=m-r>0\).  For \(Q=VV^\top\), define the orthogonal
projection onto the random image of \(Q\) by
\begin{equation}\label{eq:profile-projector}
 \Pi_X(Q)=XV(V^\top X^\top XV)^\dagger V^\top X^\top,
 \qquad B_X(Q)=I_m-\Pi_X(Q),
\end{equation}
where \({}^\dagger\) denotes the Moore--Penrose inverse.  The definition is
basis independent and remains valid on rank-deficient designs.  Every net used
below is deterministic and finite; hence \(XV\) has rank \(r\) simultaneously
at all its points with probability one.

The raw residual has an unstable noise component at the codimension-one hard
edge.  A logarithm preserves its population separation while making its
centered tails uniform.  Define
\begin{equation}\label{eq:log-profile-loss}
 g_Q(X,y)=\log\{1+y^\top B_X(Q)y\}.
\end{equation}

\begin{prooflemma}[Log-residual separation and tails]\label{lem:log-profile-geometry}
Let \(m>r\), \(k=m-r\), \(P,Q\in\Gcal_{r,d}\), and
\(x=\Delta^2(P,Q)\).  If
\(s_j=\sin\theta_j(P,Q)\), then, under the law indexed by \(P\),
\begin{equation}\label{eq:exact-profile-law}
 y^\top B_X(Q)y
 \overset{d}=\left(1+\rho\sum_{j=1}^rs_j^2G_j^2\right)V_k,
\end{equation}
where \(G_1,\ldots,G_r\) are iid \(N(0,1)\),
\(V_k\sim\chi_k^2\), and the two collections are independent.  Consequently,
\begin{equation}\label{eq:log-profile-curvature}
 c\log(1+\rho x)
 \le J_\rho(P,Q):=\E_{P,\rho}(g_Q-g_P)
 \le C\log(1+\rho x).
\end{equation}
Moreover,
\begin{equation}\label{eq:log-profile-psi1}
 \bigl\|(g_Q-g_P)-\E_{P,\rho}(g_Q-g_P)\bigr\|_{\psi_1}\le C,
\end{equation}
uniformly in \(\rho\).
\end{prooflemma}

\begin{proof}
\emph{Exact residual law.}
Use rectangular principal-angle coordinates.  For a basis \(V\) of \(Q\),
choose \(V_\perp\in\R^{d\times r}\) with orthonormal columns orthogonal to
\(V\), so that
\[
 U=VC+V_\perp S,\qquad C=\diag(\cos\theta_j),\qquad
 S=\diag(s_j),\qquad x=\sum_js_j^2.
\]
Put \(Z=XV\) and \(W=XV_\perp\).  Let \(B_Z\in\R^{m\times k}\) have orthonormal columns
spanning \(\operatorname{col}(Z)^\perp\).  Conditional on \((Z,G)\),
\(B_Z^\top W\) is standard Gaussian and independent of
\(B_Z^\top\epsilon\sim N_k(0,I_k)\).  Since \(XU=ZC+WS\), projecting gives
\[
 B_Z^\top y\sim N_k\{0,(1+\rho\|SG\|^2)I_k\}.
\]
This proves \eqref{eq:exact-profile-law}.  The residual at \(Q=P\) has law \(V_k\).  Using one common \(V_k\), independent of \(G\), to couple
these two marginal expectations gives
\begin{equation}\label{eq:J-exact}
 J_\rho(P,Q)=\E\log\left\{1+\rho H\frac{V_k}{1+V_k}\right\},
 \qquad H=\sum_js_j^2G_j^2.
\end{equation}
For \(x=0\), both bounds are zero.  For \(x>0\), Jensen and
Paley--Zygmund give
\[
 \begin{aligned}
 &\E H=x,\qquad \E H^2\le3x^2,\qquad
 J_\rho(P,Q)\le\log(1+\rho x),\\
 &\Pr(H\ge x/2)\ge\frac{x^2}{4\E H^2}\ge\frac1{12}.
 \end{aligned}
\]
Choose constants \(v_k,p_k>0\) such that
\(\Pr\{V_k/(1+V_k)\ge v_k\}\ge p_k\).
Independence in \eqref{eq:J-exact} then gives
\[
 J_\rho(P,Q)\ge\frac{p_k}{12}\log(1+\rho xv_k/2)
 \ge c\log(1+\rho x).
\]

\emph{Uniform centered tails.}
For the tail claim, when \(x>0\) write
\(H=x\widetilde H\), where
\(\widetilde H=\sum_j\lambda_jG_j^2\), \(\lambda_j\ge0\), and
\(\sum_j\lambda_j=1\).  If \(\lambda_{j_*}\ge1/r\), then
\[
 r^{-1}G_{j_*}^2\le\widetilde H\le\sum_{j=1}^rG_j^2.
\]
The lower and upper \(\chi^2\)-tail bounds therefore show that both
\(\log\widetilde H\) and \(\log V_k\) have uniformly exponential two-sided
tails.  The elementary bounds
\[
 \left|\log\frac{1+bv}{1+b}\right|\le|\log v|,
 \qquad
 \left|\log\frac{2+z\widetilde h}{1+z}\right|
 \le\log2+|\log\widetilde h|
\]
give, for every \(z\ge0\),
\begin{align*}
 &\left|\log\{1+(1+z\widetilde H)V_k\}-\log(1+z)\right|\\
 &\hspace{2em}\le |\log V_k|+\log2+|\log\widetilde H|.
\end{align*}
Apply this with \(z=\rho x\); for \(g_P\), use the first bound with
\(b=1\).  Consequently,
\[
 \|g_Q-\log(1+\rho x)\|_{\psi_1}+\|g_P\|_{\psi_1}\le C,
\]
and centering and the triangle inequality give
\eqref{eq:log-profile-psi1}.
\end{proof}

For \(0<\delta<1\), let \(\Ncal_\delta\) be a deterministic maximal
\(\delta\)-separated subset of \(\Gcal_{r,d}\), and define the finite-net
selector
\begin{equation}\label{eq:log-profile-selector}
 \widehat P_{\log,\delta}
 \in\arg\min_{Q\in\Ncal_\delta}
 \frac1T\sum_{t=1}^T g_Q(X_t,y_t).
\end{equation}

\begin{prooflemma}[Log-residual localization]\label{lem:log-profile-rate}
Fix \(m>r\).  There are constants \(a_0,\kappa,c,C>0\), depending only
on \((m,r)\), such that the following holds.  If \(d\ge2r\), \(\rho\ge1\),
\(a=q/T\le a_0\), and
\(\widetilde P=\widehat P_{\log,\delta_0}\) with
\(\delta_0^2=\kappa/\rho\), then
\begin{align}
 \sup_P\Pp_{P,\rho}^T\left\{
  \Delta^2(\widetilde P,P)>\frac{C\kappa}{\rho}\right\}
 &\le Ce^{-cT},                                      \label{eq:coarse-profile-prob}\\
 \sup_P\E_{P,\rho}\left[
  \Delta^2(\widetilde P,P)
  \1\left\{\Delta^2(\widetilde P,P)>
                    \frac{C\kappa}{\rho}\right\}\right]
 &\le \frac C\rho e^{-cT}.                           \label{eq:coarse-profile-weighted}
\end{align}
\end{prooflemma}

\begin{proof}
\emph{Population margin and concentration.}
Fix the truth \(P\), and choose \(Q_0\in\Ncal_{\delta_0}\) with
\(\Delta(P,Q_0)\le\delta_0\).  Take a large fixed \(C_0\), a small fixed
\(c_*>0\), and put \(\kappa=c_*/C_0^2\).  For
\[
 R_j=C_02^j\delta_0,
 \qquad s_j=\rho R_j^2=c_*4^j,
\]
consider a net point in the shell
\(R_j\le\Delta(P,Q)<2R_j\).  By
\cref{lem:log-profile-geometry}, after increasing \(C_0\),
\begin{align*}
 \E_{P,\rho}(g_Q-g_{Q_0})
 &=J_\rho(P,Q)-J_\rho(P,Q_0)\\
 &\ge c\log(1+\rho R_j^2)-C\log(1+\rho\delta_0^2)
 \ge c'\log(1+s_j).
\end{align*}
Moreover,
\(g_Q-g_{Q_0}=(g_Q-g_P)-(g_{Q_0}-g_P)\), so
\eqref{eq:log-profile-psi1} bounds its centered \(\psi_1\)-norm by \(2C\).
The subexponential Bernstein inequality therefore gives, for each shell
point,
\[
 \Pp_{P,\rho}^T\{Q\text{ is selected over }Q_0\}
 \le \exp\{-cT\log(1+s_j)\}.
\]
Indeed, with \(v=\log(1+s_j)\ge\log(1+c_*)\),
\[
 T\min(v^2,v)=Tv\min(v,1)
 \ge Tv\min\{\log(1+c_*),1\}.
\]

\emph{Entropy union bound.}
If \(2R_j\le\delta_r\), the local Grassmann packing bound gives
\[
 \log|\Ncal_{\delta_0}\cap B(P,2R_j)|
 \le Cq(j+1).
\]
If \(2R_j>\delta_r\), then
\[
 \delta_0^{-1}<\frac{2C_0}{\delta_r}2^j,
 \qquad
 \log|\Ncal_{\delta_0}|\le Cq\log(C/\delta_0)\le C'q(j+1).
\]
In both cases, \(q=aT\),
\(\log(1+c_*4^j)\ge c_{c_*}(j+1)\), and sufficiently small \(a_0\) give
\[
 Cq(j+1)-cT\log(1+s_j)\le-c'T\log(1+s_j).
\]
The union bound therefore yields
\begin{equation}\label{eq:coarse-shell-prob}
 \Pp_{P,\rho}^T
 \{\text{some shell-\(j\) point is selected over }Q_0\}
 \le (1+s_j)^{-cT}.
\end{equation}
A selected point farther than \(C_0\delta_0\) lies in one of these shells
and necessarily is selected over \(Q_0\).  Summing
\eqref{eq:coarse-shell-prob} proves \eqref{eq:coarse-profile-prob}.

\emph{Weighted tail bound.}
Moreover, on shell \(j\) the squared loss is at most \(4R_j^2=4s_j/\rho\).
Thus
\[
 \E_{P,\rho}\!\left[
  \Delta^2(\widetilde P,P)
  \1\{\Delta(P,\widetilde P)>C_0\delta_0\}\right]
 \le \frac C\rho\sum_{j\ge0}s_j(1+s_j)^{-cT}
 \le \frac C\rho e^{-c'T},
\]
where the last sum is a geometric comparison and \(T\ge1/a_0\).
Relabeling fixed constants proves \eqref{eq:coarse-profile-weighted}.
\end{proof}

\subsection{Proof of Theorem~\ref{thm:noniid-heterogeneous-minimax}}
\label{supp:noniid_minimax}
\begin{prooflemma}[A non-iid Hellinger score]\label{lem:noniid-H-score}
Let \((P_t,Q_t,S_t)_{t\le T}\) be dominated laws on independent coordinates.
For densities \(p_t,q_t\), put
\[
 f_t=\frac{\sqrt{q_t}-\sqrt{p_t}}{\sqrt{q_t}+\sqrt{p_t}},
 \qquad
 Z_t=f_t-\frac12(P_tf_t+Q_tf_t),
\]
with \(f_t=0\) when its denominator vanishes.  Then
\begin{align}
 P_tZ_t&=-h^2(P_t,Q_t),\qquad
 Q_tZ_t= h^2(P_t,Q_t),                              \label{eq:H-score-means}\\
 |S_tZ_t-P_tZ_t|
 &\le2h^2(S_t,P_t)+4h(S_t,P_t)h(P_t,Q_t),           \label{eq:H-score-bias}\\
 \operatorname{Var}_{S_t}(Z_t)
 &\le4h^2(S_t,P_t)+4h^2(P_t,Q_t).                   \label{eq:H-score-var}
\end{align}
Consequently, for a sufficiently small universal \(\eta_{\rm H}>0\), if
\(\sum_t h^2(S_t,P_t)\le\eta_{\rm H}^2\sum_t h^2(P_t,Q_t)\), the test that
chooses \((Q_t)_t\) when \(\sum_tZ_t\ge0\) has, under
\(\bigotimes_tS_t\), error at most
\[
 \exp\{-c\sum_t h^2(P_t,Q_t)\}.
\]
The symmetric assertion holds near
\((Q_t)_t\).
\end{prooflemma}

\begin{proof}
For one coordinate, let \(p,q,s\) be the densities of \(P,Q,S\).  Then
\[
 Qf-Pf
 =\int(q-p)\frac{\sqrt q-\sqrt p}{\sqrt q+\sqrt p}
 =\int(\sqrt q-\sqrt p)^2=2h^2(P,Q),
\]
which gives \eqref{eq:H-score-means} after centering.  Moreover,
\(pf^2\le(\sqrt q-\sqrt p)^2\), so Cauchy--Schwarz yields
\[
 |Sf-Pf|
 \le \int(\sqrt s-\sqrt p)^2
      +2\int\sqrt p\,|\sqrt s-\sqrt p|\,|f|
 \le2h^2(S,P)+4h(S,P)h(P,Q).
\]
Finally, centering does not change variance and
\[
 \operatorname{Var}_S(Z)=\operatorname{Var}_S(f)\le Sf^2
 \le2\int(\sqrt s-\sqrt p)^2+2\int pf^2
 \le4h^2(S,P)+4h^2(P,Q),
\]
which proves \eqref{eq:H-score-bias}--\eqref{eq:H-score-var}.

For the product test, summing the preceding bounds, applying
Cauchy--Schwarz to the bias terms, and using the hypothesis give
\[
 \E_S\sum_tZ_t
 \le-\{1-2\eta_{\rm H}^2-4\eta_{\rm H}\}
       \sum_th^2(P_t,Q_t)
 \le-\frac12\sum_th^2(P_t,Q_t),
\]
after decreasing \(\eta_{\rm H}\) if necessary, and
\[
 \operatorname{Var}_S\!\left(\sum_tZ_t\right)
 \le C\sum_th^2(P_t,Q_t).
\]
Since every centered summand is bounded by four, Bernstein's inequality gives
\(\Pr_S(\sum_tZ_t\ge0)\le
\exp\{-c\sum_th^2(P_t,Q_t)\}\).  Interchanging \(P_t,Q_t\) proves the
symmetric assertion.
\end{proof}

\begin{proof}[Proof of \cref{thm:noniid-heterogeneous-minimax}]
Write \(c_0=c_{0,M,r}\), \(\ell_0=\ell_{0,M,r}\), and
\(x_*=x_{\Acal}\), and use \(\psi_t\) from
\eqref{eq:architecture-profile}.  The lower bound uses a local prior at
scale \(x_*\).  The upper bound uses pairwise tests: a bounded Hellinger
score for unsaturated tasks and a log-residual score for tasks with
\(m_t>r\) and \(\rho_t\Delta^2(A,B)\ge1\).
Continuity and \(\Phi_{\Acal}(0+)=0\) give
\[
 \begin{aligned}
 \Phi_{\Acal}(x_*)&=q&&\text{if the defining set is nonempty},\\
 \Phi_{\Acal}(x_*)&=\Phi_{\Acal}(c_0)<q&&\text{otherwise}.
 \end{aligned}
\]

\emph{Lower bound.}
For \(0<\eta<1\), \cref{lem:Psi-calculus,lem:Psi-regularity} and
\eqref{eq:architecture-granularity} give
\begin{equation}\label{eq:noniid-profile-contraction}
 \sum_t\psi_t(\eta x_*)
 \le C\eta^{1/2}\sum_{m_t\le r}\psi_t(x_*)
    +C\eta\sum_{m_t>r}\psi_t(x_*)
 \le C\eta^{1/2}q.
\end{equation}
Choose \(\eta\) so that the right side is at most
\(\varepsilon_0q\), with \(\varepsilon_0\) sufficiently small.  Fix this
\(\eta\) from now on; below we also take
\(\ell_0\le c_{\rm cap}/\eta\).  For \(R^2=\eta x_*\), use the common
Rademacher Grassmann prior \(\pi_R\) from \cref{lem:local-capacity}.  For \(m_t>r\), its capacity bound applies since
\[
 \rho_tR^2=\eta\rho_tx_*\le\eta\ell_0\le c_{\rm cap}.
\]
Conditional independence and the product-reference bound give
\[
 I_{\pi_R}(P;D_1,\ldots,D_T)
 \le\sum_t I_{\pi_R}(P;D_t)
 \le C\sum_t\psi_t(R^2)\le C\varepsilon_0q.
\]
For large \(q\), \eqref{eq:small-ball-Fano} and the prior small-ball bound
give risk at least \(cR^2\).  For the finitely many smaller \(q\), take \(P_0,P_1\) with
\(\Delta^2(P_0,P_1)\asymp R^2\).  Fixed-factor stability of the information
curve, \eqref{eq:noniid-profile-contraction}, and affinity tensorization give
\[
 \begin{aligned}
 h^2(\mathbf P_{P_0,\Acal},\mathbf P_{P_1,\Acal})
 &\le C\varepsilon_0q,\\
 \|\mathbf P_{P_0,\Acal}-\mathbf P_{P_1,\Acal}\|_{\rm TV}
 &\le\sqrt{2}\,h(\mathbf P_{P_0,\Acal},\mathbf P_{P_1,\Acal})<\frac12
 \end{aligned}
\]
for sufficiently small \(\varepsilon_0\).  Le Cam's bound gives
\(cR^2\asymp x_*\).

\emph{The all-task test.}
If \(x_*\ge\bar x\), with fixed \(0<\bar x<c_0\), any rank-\(r\)
projector has risk at most \(r\le(r/\bar x)x_*\).  Hence assume
\(x_*<\bar x\), so \(\sum_t\psi_t(x_*)=q\).  For candidates \(A,B\), put
\(x=\Delta^2(A,B)\) and
\(L=L(A,B)=\{t:m_t>r,\ \rho_tx\ge1\}\).
For \(t\notin L\), let \(Z_t^{A,B}\) be the score in
\cref{lem:noniid-H-score}, with its \(P_t\)-endpoint indexed by \(A\) and
its \(Q_t\)-endpoint indexed by \(B\).  For \(t\in L\), use
\(g_A(X_t,y_t)-g_B(X_t,y_t)\), where \(g\) is defined in
\eqref{eq:log-profile-loss}.  Define
\[
 \mathcal T(A,B)
 =\sum_{t\notin L}Z_t^{A,B}
  +\sum_{t\in L}(g_A-g_B)(X_t,y_t),
\]
The comparison selects \(B\) over \(A\) when \(\mathcal T(A,B)\ge0\).
Both scores change sign under interchange, so
\[
 \mathcal T(B,A)=-\mathcal T(A,B).
\]
Define the pairwise information
\begin{equation}\label{eq:enhanced-architecture-information}
 \mathcal E_{\Acal}(A,B)
 =\sum_{t\notin L(A,B)}h_t^2(A,B)
  +\sum_{t\in L(A,B)}\log(1+\rho_tx).
\end{equation}

Suppose \(\Delta^2(P,A)\le\epsilon^2:=\eta x_*\) and \(x\ge Kx_*\), with
\(K\ge4\eta\).  The triangle inequality gives
\(\Delta(P,B)\ge\sqrt{x}-\sqrt{\eta x_*}\ge\sqrt{x}/2\).
By \cref{lem:noniid-H-score} and Young's inequality, the mean of the
Hellinger part is at most
\[
 -\frac12\sum_{t\notin L}h_t^2(A,B)
 +C\sum_{t\notin L}h_t^2(P,A).
\]
For \(t\in L\), write the log-score mean as
\(J_{\rho_t}(P,A)-J_{\rho_t}(P,B)\).  The same separation and
\cref{lem:log-profile-geometry} give
\[
 \E_{P,\rho_t}(g_A-g_B)
 \le C\log(1+\rho_t\epsilon^2)-c\log(1+\rho_tx).
\]
By the Hellinger comparison and \eqref{eq:noniid-profile-contraction},
\[
 \sum_th_t^2(P,A)\le C\eta^{1/2}q.
\]
For \(t\in L\), the information bound for \(m_t>r\) gives
\[
 \begin{gathered}
 \rho_t\ge1/r,\qquad \rho_tx_*\le\ell_0,
 \qquad \psi_t(x_*)\asymp\rho_tx_*,\\
 \log(1+\rho_t\epsilon^2)
 \le\rho_t\epsilon^2=\eta\rho_tx_*\le C\eta\psi_t(x_*).
 \end{gathered}
\]
Summing gives
\begin{equation}\label{eq:hybrid-score-mean}
 \E_{P,\Acal}\mathcal T(A,B)
 \le-c\mathcal E_{\Acal}(A,B)+C\eta^{1/2}q.
\end{equation}

The Hellinger score satisfies
\[
 \operatorname{Var}_{P,\Acal}\!\left(\sum_{t\notin L}Z_t^{A,B}\right)
 \le C\left\{\sum_{t\notin L}h_t^2(A,B)+\eta^{1/2}q\right\}.
\]
For \(t\in L\), write \(g_A-g_B=(g_A-g_P)-(g_B-g_P)\).
By \eqref{eq:log-profile-psi1},
\[
 \left\|(g_A-g_B)-\E_{P,\rho_t}(g_A-g_B)\right\|_{\psi_1}\le C,
 \qquad |L|\log2\le\mathcal E_{\Acal}(A,B).
\]
Independence, Bernstein's mgf bound for bounded and subexponential
variables, and \eqref{eq:hybrid-score-mean} give
\begin{equation}\label{eq:hybrid-test-error}
 \Pp_{P,\Acal}\{B\text{ selected over }A\}
 \le\exp\{-c\mathcal E_{\Acal}(A,B)\}
\end{equation}
whenever \(\mathcal E_{\Acal}(A,B)\ge C\eta^{1/2}q\).

\emph{Covering-number bound.}
For any fixed \(A_*>0\), first choose \(K\) large and then
\(\ell_0\) small so that, for all \(x\ge Kx_*\),
\begin{equation}\label{eq:architecture-entropy-escape}
 \mathcal E_{\Acal}(A,B)
 \ge A_*q\log\left(e+\frac{x}{x_*}\right).
\end{equation}
Indeed, put \(R=x/x_*\).  For \(x\le c_0\), the Hellinger comparison and
the information bounds give, for each task,
\[
 \frac{\text{pairwise contribution at }x}{\psi_t(x_*)}
 \ge c\begin{cases}
 R^{1/2},&m_t\le r,\\
 R,&m_t>r,\ \rho_tx<1,\\
 \log(1+R\ell_0)/\ell_0,&m_t>r,\ \rho_tx\ge1.
 \end{cases}
\]
The last line uses the decrease of \(s\mapsto\log(1+Rs)/s\) and
\(s=\rho_tx_*\le\ell_0\).  For \(x>c_0\), stop the Hellinger comparison at
a fixed \(u_0<c_0\) and use \cref{lem:global-H-separation}; the scale
calculus from \(x_*\) to \(u_0\) gives the same lower bound.  Since \(x\le r\),
this stopping loses only a constant depending on \(r,u_0\), while the log
bound remains valid up to \(x=r\).  Thus, in both cases, summing over tasks
and using \(\sum_t\psi_t(x_*)=q\) gives
\[
 \mathcal E_{\Acal}(A,B)
 \ge cq\min\left\{R^{1/2},
       \frac{\log(1+R\ell_0)}{\ell_0}\right\}.
\]
Choose \(K\) so that \(R^{1/2}\ge CA_*\log(e+R)\) for \(R\ge K\), and then
\(\ell_0\) so small that
\(\ell_0^{-1}\log(1+R\ell_0)\ge CA_*\log(e+R)\) on the same range.  (For
the latter, split at \(R\ell_0=1\).)  This proves
\eqref{eq:architecture-entropy-escape}.

\emph{Pairwise test estimator and risk.}
Take a maximal \(\epsilon\)-separated Grassmann net, where
\(\epsilon^2=\eta x_*\), and minimize the comparison radius from
\cref{lem:defeat-radius}.  If \(Q_0\) is nearest to \(P\), use the shells
\[
 y_j=K4^jx_*,\qquad
 \mathcal S_j=\{Q:y_j\le\Delta^2(P,Q)<4y_j\}.
\]
Local entropy gives, more precisely,
\[
 \log|\mathcal S_j|
 \le C_rq\{j+1+\log(K/\eta)\}.
\]
Fixing the preceding value of \(\eta\), choose \(C_{\rm sel}\) sufficiently
large, then choose \(A_*\) sufficiently large and set
\[
 K=\left\lceil
 C_{\rm sel}\{A_*\log(e+A_*/\eta)\}^4
 \right\rceil.
\]
These choices satisfy
\[
 A_*\ge C_r\{1+\log(K/\eta)\},\qquad
 K^{1/2}\ge C A_*\log(e+K),\qquad K\ge4\eta.
\]
Finally choose \(\ell_0\) sufficiently small for
\eqref{eq:architecture-entropy-escape} and for
\(\eta\ell_0\le c_{\rm cap}\).  All constants are therefore chosen in order and depend only on \((M,r)\).  A union
bound using \eqref{eq:hybrid-test-error} and
\eqref{eq:architecture-entropy-escape} gives
\[
 \Pp_{P,\Acal}\{\text{some }Q\in\mathcal S_j
                 \text{ selected over }Q_0\}
 \le e^{-cA_*q(j+1)}.
\]
The global net outside the local chart has log-cardinality
\(O\{q\log(C/x_*)\}\); the adjustable factor \(A_*\) in
\eqref{eq:architecture-entropy-escape} leaves probability at most
\(Cx_*^{cA_*q}\).  Summing the shell bounds geometrically,
\cref{lem:defeat-radius} and tail integration yield
\[
 \sup_P\E_{P,\Acal}\Delta^2(\widehat P,P)
 \le CKx_*+C\sum_{j\ge0}4^{j+1}Kx_*e^{-cA_*q(j+1)}
       +Crx_*^{cA_*q}
 \le Cx_*.
\]
This proves the upper bound.
\end{proof}

\subsection{Homogeneous tasks: the signal condition and minimax risk}
\label{supp:minimax}
\paragraph{Verification of \cref{rem:homogeneous-granularity}}
\begin{proof}
Indeed, write \(a=q/T\), \(\delta=c_{0,m,r}\), and
\(\Psi=\Psi_{m,r,\rho}\).  The global envelopes in \cref{lem:I-global} give
\[
 \Psi(x)\ge
 \begin{cases}
  c\rho^2x,&0<\rho\le1,\\
  c\rho x/(1+\rho x),&\rho\ge1,
 \end{cases}
 \qquad 0<x\le\delta.
\]
Evaluating these bounds at the two candidate crossing points and using
 the cap when a point exceeds \(\delta\) yields
\[
 x_{\Acal}\le
 \begin{cases}
  \min\{\delta,a/(c\rho^2)\},&0<\rho\le1,\\
  \min\{\delta,2a/(c\rho)\},&\rho\ge1,
 \end{cases}
 \qquad a\le c/2.
\]
Multiplying by \(\rho\) gives
\[
 \rho x_{\Acal}\le
 \begin{cases}
  \sqrt{\delta a/c},&0<\rho\le1,\\
  2a/c,&\rho\ge1,
 \end{cases}
 \qquad a\le c/2.
\]
Taking \(a_0\) sufficiently small proves the claim.  With a common cap,
\(x_{\Acal}=x_\star\); with the two stated caps, the first crossings are
comparable by constants depending only on \((m,r)\).  More explicitly, if
\(\delta\le c_0\), then \(x_{\Acal}=\min\{x_\star,\delta\}\) and
\((\delta/c_0)x_\star\le x_{\Acal}\le x_\star\); interchange the caps
when \(c_0<\delta\).  Thus \cref{thm:noniid-heterogeneous-minimax}
implies \cref{thm:minimax}.
\end{proof}

\paragraph{Direct proof of the homogeneous corollary}
The common minimax theorem and \cref{rem:homogeneous-granularity} already
imply \cref{thm:minimax}.  We retain the original direct lower and upper
bounds, using the shared tools above, to make the homogeneous construction
explicit.

\begin{proof}[Lower bound in \cref{thm:minimax}]
\emph{Choice of scale.}
Choose \(q_0=q_0(m,r)\) so that the \(\log2\) term in
\eqref{eq:small-ball-Fano} is absorbed by the exponent in
\eqref{eq:prior-small-ball}.  Invoke \cref{lem:Psi-regularity} with
\(\varepsilon<c_{\rm cap}\) and \(\eta\) chosen sufficiently small that the
fixed multiples of \(R^2:=\eta x_\star\) used below remain below \(c_0\).
The additional conclusion for \(m>r\) makes
\cref{lem:local-capacity} applicable, and conditional independence gives
\[
 I_{\pi_R}\{P;(X_1,y_1),\ldots,(X_T,y_T)\}
 \le CT\Psi_{m,r,\rho}(R^2)
 \le C\varepsilon Ta=C\varepsilon q.
\]
By \eqref{eq:prior-small-ball} and small-ball Fano, for sufficiently small
\(\varepsilon\) and \(q\ge q_0\),
\[
 \inf_{\widehat P}\Pr_{\pi_R}\{\Delta(\widehat P,P)\ge cR\}
 \ge1-\frac{C\varepsilon q+\log2}{cq}\ge\frac12.
\]
Thus the Bayes risk, and hence the minimax risk, is at least \(cR^2\).

\emph{The finitely many smaller dimensions.}
For the finitely many \(q<q_0\), take two symmetric points \(P_+,P_-\) in
the same tangent cube, with
\(\Delta^2(P_+,P_-)\asympc R^2\).  By
\cref{thm:Hellinger} and \eqref{eq:Psi-fixed-dilation},
\[
 h^2(\Pp_{P_+,\rho},\Pp_{P_-,\rho})
 \le C\Psi_{m,r,\rho}(R^2)\le C\varepsilon a.
\]
Affinity tensorization gives
\[
 h^2(\Pp_{P_+,\rho}^{T},\Pp_{P_-,\rho}^{T})
 \le CT\Psi_{m,r,\rho}(R^2)
 \le C\varepsilon q_0.
\]
Choose \(\varepsilon\) so that
\[
 h^2(\Pp_{P_+,\rho}^{T},\Pp_{P_-,\rho}^{T})\le\frac18,
 \qquad
 \|\Pp_{P_+,\rho}^{T}-\Pp_{P_-,\rho}^{T}\|_{\rm TV}<\frac12.
\]
Le Cam's two-point bound is then
\(c\Delta^2(P_+,P_-)\asympc R^2=\eta x_\star\).
Since \(\eta\) is fixed, both cases give the required lower bound.
\end{proof}

\paragraph{Local refinement after coarse localization}

For \(m>r\), \(\rho\ge1\), split the tasks into independent groups of
sizes \(T_1\) and \(T_2\), each comparable to \(T\).  Decrease the corollary's
\(a_0\), if necessary, so that \(q/T_1\) is below the threshold in
\cref{lem:log-profile-rate}, and use the first group to construct
\(\widetilde P\).  On the second group use the ball estimator in
\cref{lem:robust-T}, restricted to
\[
 \mathcal B(\widetilde P)
 =\left\{Q:\Delta^2(Q,\widetilde P)\le B^2\right\},
 \qquad B^2=\frac{C\kappa}{\rho},
\]
where \(C\) is the localization constant.  Choose \(\kappa\) so small that
any two points in this ball satisfy the locality condition in
\cref{lem:local-H}.  Denote the resulting estimator by
\(\widehat P_{\rm two}\).

On \(P\in\mathcal B(\widetilde P)\), independence of the two groups,
\cref{lem:local-H,lem:robust-T}, and \(\Ical_{m,r}(\rho)\asympc\rho\) give
\[
 \E_{P,\rho}\{\Delta^2(\widehat P_{\rm two},P)\mid\widetilde P\}
 \le\frac{Cq}{T_2\Ical_{m,r}(\rho)}
 \le\frac{Cq}{T_2\rho}\le\frac{Ca}{\rho}.
\]
On the complementary event, \(\widehat P_{\rm two}\) still belongs to the
ball, so the triangle inequality gives
\[
 \Delta^2(\widehat P_{\rm two},P)
 \le C\{B^2+\Delta^2(\widetilde P,P)\}.
\]
By \eqref{eq:coarse-profile-prob} and \eqref{eq:coarse-profile-weighted},
\begin{align*}
 &\E_{P,\rho}\!\left[\Delta^2(\widehat P_{\rm two},P)
       \1\{P\notin\mathcal B(\widetilde P)\}\right]\\
 &\quad\le CB^2\Pp_{P,\rho}^{T_1}\{P\notin\mathcal B(\widetilde P)\}\\
 &\qquad+C\E_{P,\rho}\!\left[\Delta^2(\widetilde P,P)
       \1\{P\notin\mathcal B(\widetilde P)\}\right]\\
 &\quad\le\frac C\rho e^{-cT_1}\le\frac{Ca}\rho,
\end{align*}
where the last step uses \(q\ge1\) and \(T_1\ge c/a\).
Combining the two events gives
\begin{equation}\label{eq:two-stage-profile-rate}
 \sup_{P\in\Gcal_{r,d}}
 \E_{P,\rho}\Delta^2(\widehat P_{\rm two},P)
 \le C\frac a\rho.
\end{equation}

\paragraph{Completion of the upper bound}

\begin{proof}[Upper bound in \cref{thm:minimax}]
Use \cref{lem:robust-T} when \(m\le r\) or \(\rho\le1\).  If \(m>r\) and
\(\rho>1\), use \(\widehat P_{\rm two}\).  By
\eqref{eq:two-stage-profile-rate}, its risk is \(Ca/\rho\).

It remains to compare that rate with the fixed point.  For \(\rho>1\), the
first line of \eqref{eq:Psi-four-proxies} gives, for every fixed
\(\kappa\in(0,c_0)\),
\[
 \inf_{s\ge1}\Psi_{m,r,s}(c_0)>0,
 \qquad
 \inf_{s\ge1}\Psi_{m,r,s}(\kappa/s)>0.
\]
Taking \(a_0\) below these two bounds gives
\[
 x_\star<c_0,\qquad x_\star\le\kappa/\rho,\qquad
 a=\Psi_{m,r,\rho}(x_\star)\asympc\rho x_\star,
 \qquad x_\star\asympc a/\rho.
\]
In the remaining regimes, the robust testing estimator has risk
\(Cx_\star\).  Taking \(a_0\) to be the minimum of the thresholds used in
the lower bound, pairwise testing, and log-residual estimation proves
\eqref{eq:minimax-fixed}.
\end{proof}

\subsection{Proof of Corollary~\ref{cor:four-rates}}
\label{supp:four_rates}
\begin{proof}[Proof of \cref{cor:four-rates}]
Write \(\Psi(x)=\Psi_{m,r,\rho}(x)\) and \(a=q/T\).
By \cref{thm:minimax,lem:Psi-calculus}, it suffices to solve
\(\Psi(x)\asymp a\), retaining the fixed cap.  If \(0<\rho\le1\),
\eqref{eq:I-global-envelopes} gives
\[
 \frac{\rho}{1+\rho x}\asympc\rho,
 \qquad \Psi(x)\asympc\rho^2x\quad(0<x\le c_0),
 \qquad x_\star\asympc(a/\rho^2)\wedge1.
\]
This proves \eqref{eq:minimax-weak}.

For high signal \(\rho\ge1\), since \(\rho^{-1}+x\le1+c_0\), the four
global envelopes reduce to
\[
 \Psi(x)\asympc
 \begin{cases}
 (m-r)x/(\rho^{-1}+x),&m>r,\\
 x/\sqrt{\rho^{-1}+x},&m=r,\\
 x\log\{e+(\rho^{-1}+x)^{-1}\},&r=m+1,\\
 x,&r\ge m+2.
 \end{cases}
\]
After decreasing \(a_0\) if needed, the \(m>r\) comparison equation has solution
\[
 x=\frac{a\rho^{-1}}{m-r-a}\asympc\frac{a}{(m-r)\rho},
\]
so \(x_\star\asympc a/\{(m-r)\rho\}\); the case \(r\ge m+2\) immediately
gives \(x_\star\asympc a\).  For \(m=r\), the positive solution of
\(x^2=a^2(\rho^{-1}+x)\) is
\[
 \frac{a^2+\sqrt{a^4+4a^2/\rho}}2
 \asymp \frac a{\sqrt\rho}+a^2.
\]
For \(r=m+1\), put
\(\ell=\log\{e+(\rho^{-1}+a)^{-1}\}\) and evaluate the comparison function at
\(x=a/\ell\).  Since \(\ell\ge1\),
\[
 \frac{\rho^{-1}+a}{\ell}
 \le \rho^{-1}+\frac a\ell
 \le \rho^{-1}+a.
\]
Therefore
\[
 \ell\le
 \log\!\left\{e+\left(\rho^{-1}+\frac a\ell\right)^{-1}\right\}
 \le \ell+\log\ell\le2\ell.
\]
Thus
\[
 a\le\frac a\ell\log\!\left\{e+
       \left(\rho^{-1}+\frac a\ell\right)^{-1}\right\}\le2a.
\]
The four solutions and \cref{thm:minimax} give \eqref{eq:four-rates}.
\end{proof}

\subsection{Proof of Corollary~\ref{cor:replication-threshold}}
\label{supp:consistency_threshold}
\begin{proof}[Proof of \cref{cor:replication-threshold}]
Gaussian degradation makes the minimax risk nonincreasing in \(\rho\),
so its high-signal limit exists.  By \cref{cor:four-rates},
\[
 m>r:\qquad
 \mathfrak R_{T,d}(m,r,\rho)\asympc\frac a\rho
 \longrightarrow0.
\]
In the other three cases the limit has order
\[
 a^2,\qquad \frac{a}{\log(e/a)},\qquad a,
\]
each strictly positive for fixed \(a>0\).  The comparison constants in
\cref{cor:four-rates} are uniform over the stated admissible pairs, which
also proves the uniform assertion.
\end{proof}

\section{Minimax reversal with identical KL divergences}
\subsection{Proof of Theorem~\ref{thm:minimax-architecture-reversal}}
\label{supp:design_reversal}
\begin{proof}[Proof of \cref{thm:minimax-architecture-reversal}]
\emph{Fisher matching.}
For \((m,r)=(1,2)\), \(\|Z\|_2^2\sim\chi_2^2\).  Direct integration in
the resolvent formula, with \(z=(2s)^{-1}\), gives
\begin{equation}\label{eq:I12-exact}
 I(s)=\frac12(1+z)e^zE_1(z)-\frac12,
 \qquad
 E_1(z)=\int_z^\infty\frac{e^{-u}}u\,du.
\end{equation}
Since \(E_1(z)=-\gamma-\log z+o(1)\) as \(z\downarrow0\),
\eqref{eq:I12-log-expansion} follows.  The right side of
\eqref{eq:amplified-Fisher-match} equals
\[
 \frac12\left(L-1+\frac1N\right)\log R+O(1)\longrightarrow\infty.
\]
Continuity, \(I(0+)=0\), and unboundedness give a solution to
\eqref{eq:amplified-Fisher-match}.  Since its right side diverges, every
solution also diverges; substituting the expansion of \(I\) on both sides
gives \eqref{eq:rho-tilde-exponent}.

\emph{Ordering the information curves.}
If \(\rho=R^a\), \(x=R^{-\beta}\), and \(a,\beta>0\) are fixed, then
\[
 \frac{\rho}{1+\rho x}=R^{\min(a,\beta)+o(1)}.
\]
Substitution proves \eqref{eq:log-truncation-rule}.  More generally, for any
of the finite signal lists below, with limiting exponents \(a_i\ge0\),
\[
 \Phi(R^{-\beta})
 =\frac12R^{-\beta}\log R\sum_{a_i>0}(a_i\wedge\beta)\{1+o(1)\};
\]
signals of exponent zero contribute only \(O(R^{-\beta})\).  At
\(x_c=R^{-1/(2N)}\), the truncated-exponent sums for \(A\) and \(B\) are,
respectively,
\[
 L\frac1{2N}=\frac1{2L},
 \qquad
 (N-1)\frac1{2N}+\frac1{2N}=\frac12.
\]
At \(x_f=R^{-1/2}\), they are
\[
 \frac L2,
 \qquad
 \frac{N-1}{N}+\frac12=\frac32-\frac1N.
\]
Here the last signal of design \(B\) has exponent
\(L-1+1/N>1/2\) by \eqref{eq:rho-tilde-exponent}.  These calculations prove
\eqref{eq:coarse-profile-amplified}--\eqref{eq:fine-profile-amplified}.

\emph{Repetition counts and fixed points.}
For \(j\in\{c,f\}\), set
\begin{equation}\label{eq:eta-geometric-mean}
 \eta_j=\{\Phi_A(x_j)\Phi_B(x_j)\}^{1/2}
\end{equation}
and choose an integer \(K_j\) such that
\(q/K_j\sim\eta_j\), where \(q=2(d-2)\).  Then
\[
 \eta_c,\eta_f\longrightarrow0,
 \qquad K_c,K_f\longrightarrow\infty,
 \qquad \frac{K_c}{K_f}\sim\frac{\eta_f}{\eta_c}\longrightarrow0.
\]
Thus \(K_c<K_f\) for large \(R\).

For \(C\in\{A,B\}\), \(j\in\{c,f\}\), and every fixed \(b>0\), the same
calculation gives
\begin{equation}\label{eq:profile-local-regular-variation}
 \frac{\Phi_C(bx_j)}{\Phi_C(x_j)}\longrightarrow b.
\end{equation}
Let \(x_C(\eta)=\inf\{x:\Phi_C(x)\ge\eta\}\).  Local regular variation
implies the inverse relation
\[
 \frac{x_C(\eta_j)}{x_j}
 \sim\frac{\eta_j}{\Phi_C(x_j)}.
\]
To exclude an earlier crossing, write
\(s_i(x)=\rho_i/(1+\rho_i x)\).  For every growing signal and fixed
\(b>0\), \(\inf_{0<x\le bx_j}s_i(x)\to\infty\), and
\[
 \frac{d}{dx}\{x\log s_i(x)\}
 =\log s_i(x)-\frac{\rho_i x}{1+\rho_i x}>0
 \qquad(0<x\le bx_j)
\]
for large \(R\).  The uniform large-signal expansion of \(I\), and the
\(O(x_j)\) contribution of bounded signals, therefore give
\[
 \sup_{0<x\le bx_j}\Phi_C(x)
 \le\Phi_C(bx_j)+O(x_j)
 =\Phi_C(bx_j)+o\{\Phi_C(x_j)\}.
\]
The ratio \(\eta_j/\Phi_C(x_j)\) converges to a positive constant.
Equation \eqref{eq:profile-local-regular-variation} and the last bound
bracket the first crossing at any slightly smaller and larger constants,
proving the inverse relation.  Thus
\begin{align}
 \frac{x_A(\eta_c)}{x_B(\eta_c)}&\longrightarrow L,
 \label{eq:fixedpoint-ratio-coarse}\\
 \frac{x_B(\eta_f)}{x_A(\eta_f)}&\longrightarrow
 \frac{L}{3-2/N}.
 \label{eq:fixedpoint-ratio-fine}
\end{align}
The same limits hold with \(\eta_j\) replaced by \(q/K_j\), because
\(q/K_j\sim\eta_j\).

\emph{Strict experiment and minimax reversals.}
All repeated tasks have \(m=1<r=2\), so
\eqref{eq:architecture-granularity} holds automatically.  Let
\(c_*,C_*\) be the minimax constants and \(c_H,C_H\) the product-Hellinger
constants for \((M,r)=(1,2)\); none depends on \(L,R,K_j\).  Choose \(L\)
so large that
\[
 \min\left\{L,\frac{L}{3-2/L^2}\right\}
 >\max\left\{\frac{C_*}{c_*},\frac{C_H}{c_H}\right\}.
\]
Because both information curves at \(x_c,x_f\) vanish, their limiting ratios and
\cref{thm:heterogeneous-product-H} give the two strict Hellinger orderings
for large \(R\).  The Fisher match and the exact KL identity give equal
pairwise KL for every \(P,Q\).  Since Hellinger distance contracts under a
Markov kernel, the opposite Hellinger orderings exclude Blackwell dominance
in either direction.

For \(K\) repetitions, the fixed point is \(x_C(q/K)\).
By \eqref{eq:fixedpoint-ratio-coarse}--\eqref{eq:fixedpoint-ratio-fine}
and the choice of \(L\),
\[
 \begin{aligned}
 \mathfrak R_A^*(K_c)&\ge c_*x_A(q/K_c)
 >C_*x_B(q/K_c)\ge\mathfrak R_B^*(K_c),\\
 \mathfrak R_B^*(K_f)&\ge c_*x_B(q/K_f)
 >C_*x_A(q/K_f)\ge\mathfrak R_A^*(K_f).
 \end{aligned}
\]
\end{proof}

\section{Fixed task counts and the taskwise signal condition}
\subsection{Risk comparison, high-signal limit and counterexamples}
\label{supp:atomic_task_hard_edge}
\begin{prooflemma}[Exact regression reduction]
\label{lem:atomic-regression-reduction}
For \(m_t\ge d\), put

\[
 S_t=(X_t^\top X_t)^{-1}X_t^\top y_t,
 \qquad V_t=(X_t^\top X_t)^{-1}.
\]

Jointly, \((X_t,y_t)\) is Blackwell equivalent, for inference on \(P\), to
\((X_t,S_t)\), where conditional on \(X_t\),

\begin{equation}\label{eq:atomic-regression-statistic}
 S_t=\sqrt{\rho_t}\,Uz_t+\eta_t,
 \qquad \eta_t\mid X_t\sim N_d(0,V_t).
\end{equation}

Moreover, if \(X\) is \(m\times d\) standard Gaussian and \(m\ge d+2\),

\begin{equation}\label{eq:inverse-wishart-first-moment}
 \E\tr(X^\top X)^{-1}=\frac d{m-d-1}.
\end{equation}
\end{prooflemma}

\begin{proof}
Almost surely \(X_t\) has full column rank.  With
\(H_t=X_t(X_t^\top X_t)^{-1}X_t^\top\), decompose

\[
 y_t\longleftrightarrow
 \left\{(X_t^\top X_t)^{-1}X_t^\top y_t,
              (I_{m_t}-H_t)y_t\right\}.
\]

The inverse map and the conditional noise covariance are
\[
 \begin{gathered}
 y_t=X_tS_t+(I_{m_t}-H_t)y_t,\\
 \operatorname{Cov}\!\left(\eta_t,(I_{m_t}-H_t)\varepsilon_t\mid X_t\right)
 =V_tX_t^\top(I_{m_t}-H_t)=0.
 \end{gathered}
\]
By \eqref{eq:atomic-latent-model}, the residual is
\((I_{m_t}-H_t)\varepsilon_t\), independent of \(S_t\) conditional on
\(X_t\), with conditional law
\[
 (I_{m_t}-H_t)y_t\mid X_t\sim N_{m_t}(0,I_{m_t}-H_t).
\]
This law is free of \(U\), so the residual can be discarded or generated
independently given \(X_t\).

Finally, \(X^\top X\sim W_d(m,I_d)\), so the standard inverse-Wishart
moment identity gives
\[
 \E(X^\top X)^{-1}=\frac{I_d}{m-d-1}.
\]
Taking traces proves \eqref{eq:inverse-wishart-first-moment}.
\end{proof}

\begin{proof}[Proof of \cref{thm:latent-frame-minimax}]
\emph{Lower bound.}
Give \(U\) Haar measure on the Stiefel manifold, independently of all
latent coefficients, designs, and noises.  If \(T<r\), observing
\(Uz_1,\ldots,Uz_T\) dominates the original experiment: generate the designs
and noises in \eqref{eq:atomic-latent-model} independently of
\((U,z_1,\ldots,z_T)\).  By \cref{lem:noiseless-rank-floor} and
\(\tr(I_r+G_{\mathsf A})^{-1}\le r\),
\[
 \mathfrak R_{\rm at}(\mathsf A)
 \ge \frac{(r-T)(d-r)}{d-T}
 \ge \frac{(r-T)(d-r)}{r(d-T)}\Lambda(\mathsf A).
\]

Now let \(T\ge r\) and reveal
\[
 A=(\sqrt{\rho_1}z_1,\ldots,\sqrt{\rho_T}z_T),
 \qquad AA^\top=G_{\mathsf A}.
\]
By \cref{lem:atomic-regression-reduction},
\[
 \mathcal L\bigl((S_t)_{t=1}^T\mid U,A,X_1,\ldots,X_T\bigr)
 =\bigotimes_{t=1}^T N_d(Ua_t,V_t).
\]
Here \(U\), \(A\), and \((X_t)_{t=1}^T\) are independent.  Choose
\(K_X=K_X(d,T,M)\) so that
\[
 \mathcal E_X=\bigcap_{t=1}^T\{X_t^\top X_t\le K_XI_d\}
\]
has probability at least \(p_X>0\), uniformly over the permitted task sizes.
On \(\mathcal E_X\), \(V_t\ge K_X^{-1}I_d\).  Consider
\[
 B_t=Ua_t+K_X^{-1/2}\epsilon_t,
 \qquad \epsilon_t\sim N_d(0,I_d),
\]
where the \(\epsilon_t\) are iid and independent of
\((U,A,X_1,\ldots,X_T)\).  For each design realization in \(\mathcal E_X\),
generate
\[
 \begin{gathered}
 \xi_t\mid X_1,\ldots,X_T
 \stackrel{\rm ind}{\sim}N_d(0,V_t-K_X^{-1}I_d),\\
 (\xi_t)_{t=1}^T\perp(U,A,\epsilon_1,\ldots,\epsilon_T)
 \mid(X_1,\ldots,X_T).
 \end{gathered}
\]
Then
\[
 \mathcal L\bigl((B_t+\xi_t)_{t=1}^T\mid U,A,X_1,\ldots,X_T\bigr)
 =\bigotimes_{t=1}^T N_d(Ua_t,V_t).
\]
Thus, conditional on \(A\) and any design in \(\mathcal E_X\), the Bayes
risk based on \((S_t)\) is at least that based on \((B_t)\).  Since
\(A\) is independent of \(\mathcal E_X\), integrating over this event
contributes the factor \(p_X\).

Condition on \(A\) and write
\[
 A=O[\diag(s_1,\ldots,s_r)\ \ 0]R^\top,
 \qquad s_r^2=\lambda_{\min}(AA^\top).
\]
Conditional on \(A\), right multiplication of \((B_1,\ldots,B_T)\) by
\(R\) preserves the iid Gaussian noise, and \(UO\) is Haar.  Reveal its first
\(r-1\) columns.  Columns \(r+1,\ldots,T\) are parameter-free noise;
columns \(1,\ldots,r-1\) now have known means.  The only remaining
informative coordinate is
\[
 Y_r=s_ru_r+K_X^{-1/2}\epsilon_r,
\]
where \(u_r\) is uniform on the unit sphere in a space of dimension
\(d-r+1\ge2\).  In this line-estimation problem take two directions at angle
\(\theta=\min\{\pi/2,(4\sqrt{K_X}s_r)^{-1}\}\).  For these directions \(u,v\),
\[
 \begin{gathered}
 \KL\bigl(N_d(s_ru,K_X^{-1}I_d)\|N_d(s_rv,K_X^{-1}I_d)\bigr)
 =K_Xs_r^2(1-\cos\theta),\\
 K_Xs_r^2(1-\cos\theta)\le\tfrac12K_Xs_r^2\theta^2\le\tfrac1{32},
 \qquad
 \Delta^2(uu^\top,vv^\top)=\sin^2\theta\ge\frac c{1+s_r^2}.
 \end{gathered}
\]
Pinsker's inequality and the two-point bound give minimax risk at least
\(c/(1+s_r^2)\).  The experiment and line loss are orthogonally invariant.
Orthogonal averaging preserves the spherical Bayes risk and makes the risk
constant; the uniform spherical prior is therefore least favorable and
obeys the same bound.

To compare the losses, let \(K_0\) project onto the revealed columns and
let \(Q\) be any reported rank-\(r\) projector.  With
\[
 \delta=r-1-\tr(QK_0),\qquad B_0=(I-K_0)Q(I-K_0),
\]
we have \(\delta\ge0\) and \(\tr B_0=1+\delta\).  The spectral decomposition
of \(B_0/(1+\delta)\) defines a random unit vector \(v\perp K_0\) satisfying
\(\E(vv^\top\mid Q)=B_0/(1+\delta)\), and
\[
 \E\{1-(v^\top u_r)^2\mid Q\}
 =1-\frac{u_r^\top Qu_r}{1+\delta}
 \le1+\delta-u_r^\top Qu_r
 =\Delta^2(Q,K_0+u_ru_r^\top).
\]
Thus every projector rule induces a randomized line rule whose loss is no
larger.  The preceding line-estimation bound shows that the conditional Bayes
risk is at least \(c/(1+\lambda_{\min}(G_{\mathsf A}))\).  Since
\[
 \frac1{1+\lambda_{\min}(G)}
 \le\tr(I_r+G)^{-1}
 \le\frac r{1+\lambda_{\min}(G)},
\]
averaging over \(A\) gives
\[
 \mathfrak R_{\rm at}(\mathsf A)
 \ge cp_X\E\frac1{1+\lambda_{\min}(G_{\mathsf A})}
 \ge\frac{cp_X}{r}\Lambda(\mathsf A).
\]

\emph{Upper bound.}
The exact regression statistics form the data matrix
\[
 B=(S_1,\ldots,S_T)=UA+E,
 \qquad AA^\top=G_{\mathsf A}.
\]

Here \(E\) is independent of \(A\), and
\eqref{eq:inverse-wishart-first-moment} gives

\[
 \E\|E\|_\F^2
 =\sum_{t=1}^T\frac d{m_t-d-1}\le Td.
\]

If \(T\ge r\), let \(\widehat P\) project onto a leading \(r\)-dimensional
left singular subspace of \(B\); if \(T<r\), take any measurable rank-\(r\)
extension of \(\operatorname{col}(B)\).  The best-rank approximation property
in the first case (and \((I-\widehat P)B=0\) in the second) gives
\[
 \|(I-\widehat P)B\|_\F\le\|(I-UU^\top)B\|_\F\le\|E\|_\F,
\]
and hence
\[
 \|(I-\widehat P)UA\|_\F
 \le\|(I-\widehat P)B\|_\F+\|(I-\widehat P)E\|_\F
 \le2\|E\|_\F.
\]
For
\(C=U^\top(I-\widehat P)U\), we have \(0\le C\le I_r\) and
\[
 \tr C=\Delta^2(\widehat P,UU^\top),\qquad
 \tr(CG_{\mathsf A})=\|(I-\widehat P)UA\|_\F^2
 \ge\lambda_{\min}(G_{\mathsf A})\tr C.
\]
Thus
\(\Delta^2(\widehat P,UU^\top)\le
r\wedge4\|E\|_\F^2/\lambda_{\min}(G_{\mathsf A})\), with the fraction
interpreted as \(+\infty\) when \(\lambda_{\min}=0\).  Since
\(u\mapsto r\wedge4u/\lambda_{\min}(G_{\mathsf A})\) is concave,
conditional Jensen yields

\[
 \E\{\Delta^2(\widehat P,P)\mid A\}
 \le r\wedge\frac{4Td}{\lambda_{\min}(G_{\mathsf A})}
 \le \frac{C_{d,r,T}}{1+\lambda_{\min}(G_{\mathsf A})}
 \le C_{d,r,T}\tr(I_r+G_{\mathsf A})^{-1}.
\]

The displayed bound is uniform in \(U\), and hence in \(P\).  Averaging over
\(A\) proves the uniform upper bound.
\end{proof}

\begin{prooflemma}[The real-Wishart lower tail]
\label{lem:real-wishart-lower-tail}
Let \(Z\) be \(r\times T\) standard Gaussian and \(T\ge r\).  Put
\(L=\lambda_{\min}(ZZ^\top)\) and

\[
 \alpha=\frac{T-r+1}{2}.
\]

There are constants \(0<c<C<\infty\), depending only on \((r,T)\), such
that for \(0<u\le1\),

\begin{equation}\label{eq:wishart-lambda-tail}
 cu^\alpha\le\Pr(L\le u)\le Cu^\alpha.
\end{equation}

Consequently, as \(\rho\to\infty\),

\begin{equation}\label{eq:wishart-resolvent-phases}
 \E\tr(I_r+\rho ZZ^\top)^{-1}\asymp_{r,T}
 \begin{cases}
  \rho^{-1/2},&T=r,\\
  (\log\rho)/\rho,&T=r+1,\\
  \rho^{-1},&T\ge r+2.
 \end{cases}
\end{equation}
\end{prooflemma}

\begin{proof}
Write \(0<\lambda_1<\cdots<\lambda_r\) for the ordered eigenvalues of
\(ZZ^\top\).  Their joint density is

\begin{equation}\label{eq:wishart-eigenvalue-density}
 C_{r,T}e^{-\sum_i\lambda_i/2}
 \prod_{i=1}^r\lambda_i^{(T-r-1)/2}
 \prod_{1\le i<j\le r}(\lambda_j-\lambda_i)
\end{equation}

on the ordered cone.  Since the power of \(\lambda_i\) is \(\alpha-1>-1\), if
\(0<\lambda_1\le u\), then
\[
 \prod_{j=2}^r(\lambda_j-\lambda_1)
 \le\prod_{j=2}^r\lambda_j.
\]
After this bound, the integral in \(\lambda_2,\ldots,\lambda_r\) is finite,
so
\[
 \Pr(\lambda_1\le u)
 \le C\int_0^u v^{\alpha-1}\,dv=Cu^\alpha.
\]
Conversely, restrict \(\lambda_j\), \(j\ge2\), to disjoint small intervals
about \(3j\) and \(0<\lambda_1\le u\le1\).  All density factors except
\(\lambda_1^{\alpha-1}\) are bounded below on this set, so
\[
 \Pr(\lambda_1\le u)\ge c\int_0^u v^{\alpha-1}\,dv=cu^\alpha.
\]
This proves \eqref{eq:wishart-lambda-tail}.

The trace resolvent lies between \((1+\rho L)^{-1}\) and
\(r(1+\rho L)^{-1}\).  Integration by parts gives

\begin{equation}\label{eq:wishart-resolvent-integral}
 \E(1+\rho L)^{-1}
 =\int_0^\infty\frac{\rho\Pr(L\le u)}{(1+\rho u)^2}\,du.
\end{equation}

Using \eqref{eq:wishart-lambda-tail} on \((0,1]\) and setting
\(v=\rho u\), this contribution is, up to constants,

\[
 \rho^{-\alpha}\int_0^\rho\frac{v^\alpha}{(1+v)^2}\,dv.
\]

For \(\rho\ge2\),
\[
 \begin{gathered}
 \int_0^\rho\frac{v^\alpha}{(1+v)^2}\,dv
 \asymp 1+\int_1^\rho v^{\alpha-2}\,dv
 \asymp
 \begin{cases}
  1,&\alpha<1,\\
  \log\rho,&\alpha=1,\\
  \rho^{\alpha-1},&\alpha>1,
 \end{cases}\\
 \int_1^\infty\frac{\rho\Pr(L\le u)}{(1+\rho u)^2}\,du
 \le\frac1{1+\rho}.
 \end{gathered}
\]
Substitute \(\alpha=(T-r+1)/2\) to obtain
\eqref{eq:wishart-resolvent-phases}.
\end{proof}

\begin{prooflemma}[Exact rank-deficient noiseless value]
\label{lem:noiseless-rank-floor}
Suppose \(T<r\) and one observes \(T\) iid \(N_d(0,P)\) vectors with
\(P\in\Gcal_{r,d}\).  Under squared chordal loss the randomized minimax risk
is exactly

\begin{equation}\label{eq:noiseless-minimax-value}
 R_0=\frac{(r-T)(d-r)}{d-T}.
\end{equation}
\end{prooflemma}

\begin{proof}
Almost surely the observations span a \(T\)-plane \(S\subset P\); their
coordinates within \(S\) are ancillary.  Under the Haar prior, conditionally
on \(S\),
\[
 P=P_S+P_R,
 \qquad R\sim\text{Haar on }\Gr(r-T,S^\perp).
\]
Thus
\[
 \E(P\mid S)=P_S+\frac{r-T}{d-T}(I-P_S).
\]
The top \(r\) eigenspace of this posterior mean consists of \(S\) and any
\(r-T\) directions in \(S^\perp\), and its conditional Bayes risk is
\[
 r-\left\{T+\frac{(r-T)^2}{d-T}\right\}
 =\frac{(r-T)(d-r)}{d-T}.
\]
Choosing the extra directions uniformly makes the rule orthogonally
equivariant with this same constant risk.  Since minimax risk dominates Haar
Bayes risk, equality follows.
\end{proof}

\begin{proof}[Proof of \cref{cor:task-rank-hard-edge}]
\emph{The full-rank cases \(T\ge r\).}
If \(T\ge r\), \cref{thm:latent-frame-minimax} reduces the risk to the
functional with \(G_{\mathsf A}=\rho ZZ^\top\), and
\cref{lem:real-wishart-lower-tail} gives the last three rows.

\emph{The rank-deficient case \(T<r\).}
The matrix \((I_r+G_{\mathsf A})^{-1}\) in
\eqref{eq:latent-frame-functional} has \(r-T\) unit eigenvalues for every
\(\rho\), so \cref{thm:latent-frame-minimax} already gives the constant
order.  For the exact limit, observing \(Uz_1,\ldots,Uz_T\)
Blackwell-dominates the noisy experiment: generate the designs independently
of \((U,z_1,\ldots,z_T)\), then generate the conditionally independent
Gaussian noises in \eqref{eq:atomic-regression-statistic}, independently of
\((U,z_1,\ldots,z_T)\) given the designs.  Hence

\[
 \mathfrak R_{T,d}(m,r,\rho)\ge R_0
\]

for every \(\rho\), where \(R_0\) is given by
\cref{lem:noiseless-rank-floor}.  Conversely, on a common probability space,

\[
 \rho^{-1/2}S_t=Uz_t+\rho^{-1/2}\eta_t
 \longrightarrow Uz_t
 \quad\text{almost surely}.
\]

The limit columns have rank \(T\) almost surely.  Put
\[
 \widehat S=\operatorname{span}(S_1,\ldots,S_T),\qquad
 S=\operatorname{span}(Uz_1,\ldots,Uz_T).
\]
Then
\[
 P_{\widehat S}\longrightarrow P_S\quad\text{a.s.}
\]
Complete \(\widehat S\) by \(r-T\) uniformly random orthogonal directions.
For each fixed \(P\),
\[
 \begin{aligned}
 \E_P\{\Delta^2(\widehat P,P)\mid\widehat S\}
 &=r-\tr(P_{\widehat S}P)
   -\frac{r-T}{d-T}\{r-\tr(P_{\widehat S}P)\}\\
 &=\frac{d-r}{d-T}\{r-\tr(P_{\widehat S}P)\}
 \longrightarrow\frac{(r-T)(d-r)}{d-T}=R_0.
 \end{aligned}
\]
This conditional loss is bounded by \(r\).  Dominated convergence, together
with the constant risk of this orthogonally equivariant rule, gives the
upper limit \(R_0\), proving the first row and
\eqref{eq:noiseless-floor-exact}.
\end{proof}

\begin{proof}[Proof of \cref{prop:granularity-converse}]
By \cref{thm:I-asymptotics},
\(\Ical_{m,r}(s)/s\to m-r\).  Hence, for \(x=c/\rho\),
\begin{equation}\label{eq:scaled-profile-limit-proof}
 T\Psi_{m,r,\rho}(c/\rho)
 =\frac{Tc}{\rho}\,
   \Ical_{m,r}\!\left(\frac{\rho}{1+c}\right)
 \longrightarrow \frac{T(m-r)c}{1+c}.
\end{equation}
The convergence in \eqref{eq:scaled-profile-limit-proof} is uniform on
compact \(c\)-intervals: it is uniform away from zero, while the global
information envelope bounds both sides by \(Cc\) near zero.  The limit
\[
 c\longmapsto\frac{T(m-r)c}{1+c}
\]
increases strictly from zero to \(T(m-r)\) and, under
\eqref{eq:profile-crossing-condition}, crosses \(q\) uniquely at
\[
 c_T=\frac q{T(m-r)-q}.
\]
For every \(0<\delta<c_T\), uniform convergence gives
\[
 \sup_{0<c\le c_T-\delta}
 T\Psi_{m,r,\rho}(c/\rho)
 <q<
 T\Psi_{m,r,\rho}\bigl((c_T+\delta)/\rho\bigr)
\]
for all large \(\rho\).
The first-crossing definition gives
\[
 c_T-\delta\le\rho x_{\rm prof}(\rho)\le c_T+\delta.
\]
Let \(\delta\downarrow0\) to obtain \eqref{eq:profile-crossing-limit}.  Thus
\(x_{\rm prof}\asymp\rho^{-1}\), and dividing
\eqref{eq:task-rank-four-phases} by this scale gives
\eqref{eq:profile-failure-factors}.
\end{proof}

\begin{proof}[Proof of \cref{prop:padded-granularity-converse}]
Part (a) follows immediately from \(N_\rho\to\infty\).

For part (b), at \(x=c/\rho\) the information curve is
\[
 r\Psi_{m,r,\rho}(c/\rho)
 +N_\rho\Psi_{m,r,\varepsilon_\rho}(c/\rho).
\]
Uniformly for \(c\) in compact intervals, its first term satisfies
\[
 r\Psi_{m,r,\rho}(c/\rho)
 \longrightarrow\frac{r(m-r)c}{1+c}.
\]
Also \(\varepsilon_\rho\to0\), so \eqref{eq:I-low} yields, uniformly on the
same sets,
\[
 0\le
 N_\rho\Psi_{m,r,\varepsilon_\rho}(c/\rho)
 \le C_{m,r}\frac c\rho N_\rho\varepsilon_\rho^2
 =o(1).
\]
The limit increases strictly and crosses \(q\) uniquely at \(c_{\rm pad}\).
The first-crossing argument from \cref{prop:granularity-converse} proves
\eqref{eq:padded-profile-crossing}.

For part (c), let \(Q_{P,\varepsilon}\) be one weak-task law and \(Q_0\) its
signal-zero, parameter-free version.  Conditional on \(X\), put
\(H=XPX^\top\).  The Gaussian KL formula and
\(u-\log(1+u)\le u^2/2\) give
\begin{align*}
 \KL(Q_{P,\varepsilon}\|Q_0)
 &=\frac12\E_X\{\varepsilon\tr H-
                   \log\det(I_m+\varepsilon H)\}\\
 &\le\frac{\varepsilon^2}{4}\E_X\tr(H^2)
 \le C_{m,r}\varepsilon^2,
\end{align*}
uniformly in \(P\).  Tensorization and Pinsker's inequality yield
\begin{equation}\label{eq:padded-TV-bound}
 \sup_P
 \left\|Q_{P,\varepsilon_\rho}^{\otimes N_\rho}
             -Q_0^{\otimes N_\rho}\right\|_{\rm TV}
 \le C_{m,r}\sqrt{N_\rho}\,\varepsilon_\rho
 =o(\rho^{-1/2}).
\end{equation}
The last equality is \eqref{eq:padding-conditions}.  Replacing the weak block
by \(Q_0^{\otimes N_\rho}\) leaves the \(r\)-task strong experiment plus an
ancillary variable.  Since the loss is at most \(r\),
\[
 \mathfrak R_{r,d}(m,r,\rho)
    -r\,o(\rho^{-1/2})
 \le \mathfrak R_{\rm at}(\mathsf A_\rho^{\rm pad})
 \le \mathfrak R_{r,d}(m,r,\rho).
\]
The upper bound ignores the weak data.  The \(T=r\) row of
\cref{cor:task-rank-hard-edge} proves \eqref{eq:padded-risk-rate}, and
\eqref{eq:padded-profile-crossing} then gives \eqref{eq:padded-profile-gap}.
\end{proof}

\end{document}